\documentclass{article}
\usepackage[T1]{fontenc}
\usepackage{microtype}
\usepackage{graphicx}
\usepackage{subcaption}
\usepackage{booktabs}
\usepackage{longtable}
\usepackage{comment}
\usepackage{placeins}
\usepackage{hyperref}

\usepackage[preprint]{icml2027}
\ifdefined\ispreprint
  \hypersetup{pdfsubject={Research preprint}}
\fi
\usepackage{etoolbox}
\makeatletter
\patchcmd{\printAffiliationsAndNotice}
  {{\bf AUTHORERR: Missing \textbackslash{}icmlcorrespondingauthor.}}
  {}{}{\PackageError{preprint}{Could not make correspondence optional}{}}
\makeatother
\usepackage{amsmath}
\usepackage{amssymb}
\usepackage{mathtools}
\usepackage[capitalize,noabbrev]{cleveref}

\icmltitlerunning{Physics Shaped by Loss}

\begin{document}
\twocolumn[
  \icmltitle{Physics Shaped by Loss: Learning and Using Physical Representations\texorpdfstring{\\}{ }under Flow Matching and Noise Prediction}
  \begin{icmlauthorlist}
    \icmlauthor{Aaron Shah}{mcgill,tisc}
    \icmlauthor{Asad Khan}{toronto,tisc}
    \icmlauthor{Rohan Kanti}{mcgill,tisc}\ificmlshowauthors\\\fi
    \icmlauthor{Anoop Rehman}{toronto,tisc}
    \icmlauthor{Arpan Bhattacharya}{tisc}
    \icmlauthor{Mahbod Sabbaghi}{waterloo,tisc}
  \end{icmlauthorlist}
  \icmlaffiliation{mcgill}{McGill University}
  \icmlaffiliation{toronto}{University of Toronto}
  \icmlaffiliation{tisc}{The Intelligent Search Company (TISC)}
  \icmlaffiliation{waterloo}{University of Waterloo}
  \icmlkeywords{video generation, interpretability, flow matching, diffusion, physical representations}
  \vskip 0.3in
]
\printAffiliationsAndNotice{}

\begin{abstract}
Video generators learn internal representations of the physical world without explicit supervision on physical quantities, yet how training signals influence the acquisition and downstream use of this physical knowledge remains poorly understood. We present, to our
knowledge, the first controlled interpretability study comparing how
noise-prediction diffusion and linear flow matching shape physical scene
representations and their use in video generation. Across tested settings
and readouts, flow matching learns more faithful scene history, supporting
more accurate position and motion estimates.
We identify the prediction target and its interaction with loss weighting as causes of this advantage. Flow matching generates more accurate trajectories and improves more consistently with training by learning better scene representations and using them more effectively. Under linear flow matching, causal interventions show that transformers benefit more from better scene representations and U-Nets from learning to use them more effectively.

\end{abstract}

\section{Introduction}
\label{sec:introduction}
Recent advancements in video generation have demonstrated the potential of video generators as world models \citep{kong2025hunyuanvideosystematicframeworklarge,wan2025wanopenadvancedlargescale}, with growing success in physical prediction, simulation, and robotics \citep{yang2024learninginteractiverealworldsimulators,nvidia2025cosmosworldfoundationmodel}. These emerging capabilities have created interest in how video models encode physical information, with recent work characterizing the accuracy, accessibility, and organization of physical information within pretrained video models \citep{joseph2026interpretingphysicsvideoworld,esmati2026invisiblehandphysicsvideo}. While these studies reveal considerable detail about the quality and accessibility of physical representations, much less is understood about how they are learned. Notably, despite receiving no explicit supervision on physical quantities, video generators can represent motion more accurately than they reproduce it in their completed videos. We are moved by a more fundamental question: How do generative training objectives shape the physical information a model learns, and how does that information become useful during generation? Understanding this is vital for explaining the physical capabilities and failures of video-based world models.

Training objectives shape both learned representations and downstream outputs \citep{huang2026nanoworldmodelsminimalist}. Diffusion \citep{ho2022videodiffusionmodels,blattmann2023alignlatentshighresolutionvideo,nvidia2025cosmosworldfoundationmodel} and flow matching \citep{kong2025hunyuanvideosystematicframeworklarge,wan2025wanopenadvancedlargescale} dominate modern video generation, and researchers continue to investigate which approach yields more stable training and higher-quality videos. This discussion naturally extends to how these objectives influence the development and use of physical representations. However, existing comparisons of physical representations across pretrained video models are complicated by differences in architecture, training data, and scale \citep{punzo2026probe4physics}, motivating a controlled comparison.

We present, to our knowledge, the first controlled study comparing physical representations learned by video generators trained with noise-prediction diffusion and linear flow matching, along with a detailed exploration of how that physical information becomes useful during generation. Under matched architecture, data, and training conditions, we find that linear flow matching develops more accurate representations of position, motion, and scene history, allowing for better accessibility of physical features. This advantage persists across environments, model configurations, training recipes, and readouts, and withstands targeted controls. We characterize this advantage through a more faithful and usable representation of scene history, supporting more accurate estimates of current and future position and motion. We identify the prediction target and its interaction with loss weighting as causes of this representational difference. 

We further examine how this scene information contributes to the accuracy of generated trajectories. Continued training improves trajectory accuracy more consistently under linear flow matching than under noise-prediction diffusion, driven by improvements in both scene representations and their generative use. The same interaction between prediction target and loss weighting improves generated trajectories by enabling better use of motion histories. While representation quality and generative use develop as distinct but coupled properties, their relative contributions to generation depend on model architecture. Under flow matching, transformer gains are driven primarily by improved scene representations, whereas U-Net gains depend more strongly on learning to use those representations effectively.

Together, these findings explain how training objectives shape the accuracy of both physical scene representations and generated trajectories. Our main
contributions are:

\begingroup
\setlength{\parskip}{0pt}
\begin{list}{\labelitemi}{%
  \setlength{\topsep}{3pt}%
  \setlength{\partopsep}{0pt}%
  \setlength{\itemsep}{1pt}%
  \setlength{\parsep}{0pt}%
}
\item \textbf{Physical representations.} Linear flow matching encodes
object position, motion, and scene history more accurately than
noise-prediction diffusion.
\item \textbf{Training objectives.} Flow matching's prediction target and
loss weighting jointly drive this advantage and improve how generators
use motion history.
\item \textbf{Trajectory accuracy.} Flow matching generates more accurate
trajectories. Gains from continued training come mainly from better
representations in transformers and more effective decoding in U-Nets.
\item \textbf{Motion control.} We identify a transformer attention pathway
that encodes motion history and lets us steer generated trajectories.
\end{list}
\endgroup

\section{Related Work}
\label{sec:related-work}
\paragraph{Physical representations in video models.}
Recent interpretability studies have examined the accessibility of physically relevant signals within latent generator representations \citep{tang2026seekingphysicsdiffusionnoise,esmati2026invisiblehandphysicsvideo,kneifl2026doesphysicsliveactivations}. Related work characterizes how physical information is organized across depth \citep{joseph2026interpretingphysicsvideoworld,punzo2026probe4physics}. These studies establish that video representations contain measurable physical information, but do not explore how training creates these learned representations. Our matched comparison identifies how noise-prediction diffusion and linear flow matching develop these learned representations and their impacts on downstream generation quality.

\paragraph{Diffusion and flow matching comparisons.}
Controlled studies have linked the choice of training objective to
image quality and sampling efficiency
\citep{esser2024scalingrectifiedflowtransformers,
ma2024sitexploringflowdiffusionbased} and, more recently, to video
prediction accuracy \citep{huang2026nanoworldmodelsminimalist}.
Other comparisons ask whether the same objective performs best across
model architectures and training set sizes
\citep{li2026basicsletdenoisinggenerative,gagneux2026trainingflowmatchingrole}.
We extend these comparisons to learned physical representations and downstream physical accuracy.

\paragraph{Physics-guided generation.}
Aligning a generator's internal features with representations from video
encoders is a prominent approach to improving physical plausibility
\citep{zhang2025videorepalearningphysicsvideo}.
Yet even after alignment, generators may not fully use the physical
information they encode
\citep{yuan2026inferencetimephysicsalignmentvideo,
hassan2026propriolatentselfscoringinferencetime}.
Recent work distinguishes the availability of physical information from
its causal influence on generation
\citep{esmati2026invisiblehandphysicsvideo,wang2026chosenfuture}.
By separating the contributions of representation quality and use to
trajectory accuracy, we identify distinct alignment targets for
transformers and U-Nets. We show that intervening on one such target,
the transformer attention pathway that carries motion history, steers
generated motion.

\section{Experimental Framework}
\label{sec:framework}
This section defines the two training objectives and the matched
experimental setup. We describe the models, physical environments, and
measurements used to compare internal scene representations and generated
trajectories.

\subsection{Training Objectives}
\label{sec:training-objectives}

\paragraph{\textbf{Noise-prediction diffusion.}}
Noise-prediction diffusion learns to estimate the noise added to a video.
A prescribed schedule controls how much scene information remains at each
noise level, and training penalizes errors in predicting the added noise
\citep{ho2020denoisingdiffusionprobabilisticmodels,song2021scorebasedgenerativemodelingstochastic}.
Let $x\in\mathbb{R}^{d}$ denote the clean future video and $c$ the observed
frames supplied as conditioning. We independently sample
$\epsilon\sim\mathcal{N}(0,I)$ and $s\sim\mathcal{U}[10^{-5},1]$.
The variance-preserving (VP) input and objective are
\begin{equation}
\begin{aligned}
 z^{\mathrm{VP}}_s &= \alpha_s x+\sigma_s\epsilon,\\
 \mathcal{L}_{\mathrm{noise}}
   &=\mathbb{E}\!\left[\frac{1}{d}
     \|\epsilon_\theta(z^{\mathrm{VP}}_s,s,c)-\epsilon\|_2^2\right].
\end{aligned}
\label{eq:noise-objective}
\end{equation}
Here, $\alpha_s$ and $\sigma_s$ set the signal and noise levels:
$\alpha_s=\exp[-\tfrac12\int_0^s\beta(r)\,\mathrm{d}r]$ and
$\sigma_s=\sqrt{1-\alpha_s^2}$, with fixed schedule $\beta(s)=0.1+19.9s$.
The loss averages over training videos, noise samples, and levels $s$.
Generation starts from Gaussian noise and iteratively denoises using the
model's predictions.

\paragraph{\textbf{Linear flow matching.}}
Linear flow matching constructs intermediate inputs by linearly mixing
video and noise. The model learns the direction and magnitude of change
along this interpolation, with target
$u=\mathrm{d}z^{\mathrm{lin}}_t/\mathrm{d}t=\epsilon-x$
\citep{lipman2023flowmatchinggenerativemodeling}:
\begin{equation}
\begin{aligned}
 z^{\mathrm{lin}}_t &= (1-t)x+t\epsilon,\\
 \mathcal{L}_{\mathrm{flow}}
   &=\mathbb{E}\!\left[\frac{1}{d}
     \|u_\theta(z^{\mathrm{lin}}_t,s,c)-(\epsilon-x)\|_2^2\right].
\end{aligned}
\label{eq:flow-objective}
\end{equation}
This velocity describes how video values change with the noise level,
rather than how objects move between frames. Generation starts from
noise and uses the predicted velocity to move toward clean video as $t$
decreases. 

Both objectives use mean squared error on their respective
targets, with no extra weighting by noise level.

\paragraph{\textbf{Comparison alignment.}}
Following the controlled-comparison approach of
\citet{ma2024sitexploringflowdiffusionbased}, we match architecture, data,
conditioning, initialization, optimization settings, and update budget to meaningfully distinguish the effects of the training objective.
We also match the relative amounts of video signal and noise presented
during training. Both networks receive the same coordinate $s$; we map
it to the linear interpolation coordinate using a common signal-to-noise
ratio (SNR) parameterization
\citep{esser2024scalingrectifiedflowtransformers}:
\begin{equation}
 t(s)=\frac{\sigma_s}{\alpha_s+\sigma_s},
 \qquad \frac{(1-t)^2}{t^2}=\frac{\alpha_s^2}{\sigma_s^2}.
\label{eq:snr-alignment}
\end{equation}
Both models therefore see the same videos and noise realizations at
matched signal-to-noise ratios. This gives them the same training
exposure to each noise level, preventing one model from receiving more
practice on cleaner or noisier inputs. The mapping determines $t$ from
$s$, so $t$ matches the noise level scaling of $s$ for a fair comparison while maintaining native prediction targets and input scale.
\subsection{Models and Matched Training}
\label{sec:models-training}

We pre-train generators from scratch on RGB videos. To control for model capacity and architecture, we evaluate 9.9M- and 156M-parameter transformers as well as a 9.5M-parameter spatiotemporal U-Net. We use AdamW \citep{loshchilov2019decoupledweightdecayregularization},
consistent with prior diffusion--flow comparisons
\citep{ma2024sitexploringflowdiffusionbased,esser2024scalingrectifiedflowtransformers},
and match its settings across objectives to control for optimizer choice.
Weight decay is set to zero. Training uses a batch size of 32 and budgets from
40{,}000 to 80{,}000 updates. To assess sensitivity to the
optimization recipe, we compare a constant learning rate of $10^{-4}$ with cosine decay starting at $10^{-4}$ or $3\times10^{-4}$.

The most detailed analyses use the 9.9M transformer in the 2D environment
with the constant learning rate and six paired training seeds.
Comparisons varying model size, backbone, environment, or learning-rate
recipe use three paired seeds. We vary the training budget with 40k, 60k, and 80k
updates to follow development during continued training. The primary
comparisons across configurations and training budgets use direct model
weights.

\subsection{Physical Environments and Evaluation}
\label{sec:physical-environments}

We construct two custom datasets with known physical states, following the
controlled video-prediction approach of
\citet{kang2025farvideogenerationworld}. The 2D environment contains two
colored disks undergoing constant-velocity motion, uniform downward
acceleration, or elastic collisions. The 3D environment uses PyBullet
\citep{coumans2021} to simulate spheres rolling on an incline, sliding
with friction, or colliding off-axis with vertical motion. Each environment
supplies 60{,}000 training scenes as 21-frame RGB clips at $64\times64$
resolution and 16 frames per second. The generator receives five observed
frames and predicts the remaining sixteen; physical states provide
evaluation labels, not generator inputs.

Independent scene seeds separate generator training, reader fitting,
validation, and testing. We evaluate held-out scenes from the training
distribution and separate shifts in motion parameters, object appearance,
and starting layouts. Within each environment, we compare the two objectives
using image-plane positions and velocities. Rendering details, evaluation split sizes, and
additional 3D readouts are described in
Appendix~\ref{app:physical-environments}.

\subsection{Representation and Generation Quantities}
\label{sec:representation-generation-measures}

\paragraph{\textbf{Internal representations.}}
We freeze each generator and probe hidden activations along the native
generation trajectory. To minimize relevant pooling loss observed by \citet{joseph2026interpretingphysicsvideoworld}, we pool future-frame activations into three temporal bins and a $4\times4$ spatial grid. Separate
linear ridge probes are fitted at each measurement site. Targets include
position and velocity at the last observed frame, earlier observed
positions as a measure of scene history, and future positions and
velocities. Readers are trained on separate scenes for feature and target normalization and selected based on performance on validation scenes. We additionally incorporate nonlinear kernel readers to control for sensitivity to reader family. Scores across
configurations use the final hidden block halfway through denoising.
Layer and sampling-step results are provided in Appendix~\ref{app:readout-sites}. Readout
accuracy is measured by root mean squared error (RMSE) on held-out scenes.

\paragraph{\textbf{Generated trajectories.}}
We generate continuations with 100 Euler steps under a matched sampling
protocol (Appendix~\ref{app:sampling-protocol}). A fixed object-template tracker locates each object by matching a disk-shaped template to its color-separated image. We compare
tracked positions with ground truth and derive velocities from changes
in position between consecutive future frames, using the same calculation
for predicted and true trajectories. Position and velocity RMSEs are reported in
meters and meters per second, respectively. We validate measurement error by additionally evaluating the tracker on ground-truth renders.

For each comparison, we calculate the difference between matched training
runs and average these differences across seeds. Individual-seed results
are reported with the corresponding analyses in
Appendices~\ref{app:representation-advantage}--\ref{app:generative-use}.

\section{Representation Advantage}
\label{sec:representation-advantage}
\subsection{Accessibility Observation}
\label{sec:physical-scene-information}

We first compare how well physical quantities can be recovered from model activations across both matched objectives. Following Section~\ref{sec:representation-generation-measures}, we fit linear ridge probes to recover position and velocity at the last observed frame,
earlier observed positions (scene history), and future positions and
velocities. We evaluate held-out scenes from each training distribution
at 40k, 60k, and 80k updates, reading the final hidden block halfway
through sampling.

Linear flow matching achieves lower readout error for all five physical
quantities in all 21 matched training pairs at every evaluated checkpoint.
Table~\ref{tab:representation-advantage-architectures} shows the 80k
comparisons across architectures and model sizes under the same 2D
environment and learning-rate recipe. Across the five quantities, mean paired error reductions range from 53--81\% in the 9.9M transformer and 18--27\% in the 156M transformer. The advantage persists in 3D and under cosine learning-rate schedules. Appendix~\ref{app:representation-advantage} reports individual-seed results at all three budgets.

\begin{table*}[t]
\centering
\small
\setlength{\tabcolsep}{3pt}
\caption{\textbf{Physical-scene readout accuracy across architectures and sizes.}
Mean linear-probe RMSE in 2D at 80k updates; lower is better.
Position errors are in meters, velocity errors in meters per second.
Full results in Appendix~\ref{app:representation-advantage}.}
\label{tab:representation-advantage-architectures}
\begin{tabular}{@{}lrlrrrrr@{}}
\toprule
Backbone & Params & Objective & \shortstack{Current\\position}
& \shortstack{Current\\velocity} & History
& \shortstack{Future\\position} & \shortstack{Future\\velocity} \\
\midrule
Transformer & 9.9M & Noise-prediction diffusion & 1.236 & 0.663 & 1.264 & 1.093 & 0.954 \\
 &  & Linear flow matching & \textbf{0.235} & \textbf{0.310} & \textbf{0.266} & \textbf{0.224} & \textbf{0.417} \\
\midrule
Transformer & 156M & Noise-prediction diffusion & 0.357 & 0.468 & 0.411 & 0.324 & 0.536 \\
 &  & Linear flow matching & \textbf{0.261} & \textbf{0.358} & \textbf{0.301} & \textbf{0.241} & \textbf{0.440} \\
\midrule
U-Net & 9.5M & Noise-prediction diffusion & 0.282 & 0.409 & 0.312 & 0.312 & 0.538 \\
 &  & Linear flow matching & \textbf{0.133} & \textbf{0.157} & \textbf{0.150} & \textbf{0.107} & \textbf{0.337} \\
\bottomrule
\end{tabular}
\end{table*}

\subsection{Locating the Representation Advantage}
\label{sec:representation-advantage-sites}

To control for sensitivity to the measured site, we examine whether the advantage extends beyond the fixed reporting site, comparing linear readouts from an intermediate and final hidden
block at the beginning, midpoint, and end of sampling. Across the 9.9M
transformer configurations and the U-Net, linear flow matching yields
lower mean error for all five quantities at every measured site at all tested training budgets: 40k, 60k, and 80k training updates. This shows the
advantage is prominent and distributed across multiple layers and sampling stages.
Full profiles are reported in Appendix~\ref{app:readout-sites}.

The 156M transformer variant also shows a prevalent linear flow matching
advantage, but with a different depth profile. Linear flow matching consistently achieves lower mean error at the final block at all three sampling stages, yet noise-prediction diffusion achieves lower mean error at intermediate blocks at some sampling stages. 

Across all configurations, the final-block advantage is already present
on the first call, when both models receive the same observations and
initial noise. It thus precedes any difference in the videos produced
during sampling.

\section{Characterizing Differences}
\label{sec:representation-characterization}

Next we examine what characterizes the difference in scene representations learned by the two objectives. The observed advantage could reflect several, potentially overlapping factors such as greater preservation of physically relevant information, more accessible organization of that information, richer internal physical computation, or sensitivity to the probing methodology. We therefore examine these possibilities to clarify what the advantage represents.

\subsection{Separating Advantage from Probing Structure}
\label{sec:reader-robustness}

The observed gap between these two objectives may represent a difference in the encoded scene information or could represent a better organization of features that favors linear reading. To distinguish between better encoded scenes and encodings simply biasing linear readings, we extend our testing to nonlinear readers. We fit nonlinear kernel-ridge readers to the same hidden activations. These readers can recover nonlinear relationships between
features and physical quantities. Both objectives use matched measurement
sites and the same reader-selection procedure.

At the fixed reporting site, linear flow matching retains similarly lower test
error with nonlinear readers across all five physical quantities, tested
configurations, and training budgets. Full quantitative results are provided in
Appendix~\ref{app:nonlinear-readouts}. Therefore, the advantage persists
beyond the linear probing procedure used in
Section~\ref{sec:representation-advantage}. This establishes a robust difference in recoverable scene information, independent of our linear probing strategy.

\subsection{Effect of Scene History}
\label{sec:scene-history}

So far, we have established a substantial advantage in recovering physical scene information from generators trained with linear flow matching. We now assess what characterizes this advantage. We find that linear flow matching encodes a more faithful representation of scene history than noise-prediction diffusion. This more accurate account of
objects' trajectories supports better estimates of their
current and future position and motion.

Motivated by the physical information available in objects' trajectories, we test whether differences in scene-history representations explain the observed advantage. First, we disrupt internal model updates (Appendix~\ref{app:history-repair}) and restore the feature directions used to recover all five observed positions, including the last. For flow matching, this removes 77\% of the induced error in current position and 64\% in velocity for independently fitted nonlinear readers (Figure~\ref{fig:history-reconstruction-repair}). These estimates thus draw on features shared with the observed trajectory. Second, we decode observed object positions from each model's hidden state and use those recovered trajectories to predict future position and velocity. This route reproduces the flow-matching advantage across all paired
seeds, showing that its representation of recent trajectories supplies
enough information to recover flow matching's forecasting advantage.

We next examine which kinds of physical predictions benefit from this representational advantage. Using the full hidden representations, we reuse frozen readers from Section~\ref{sec:representation-advantage} to predict motion changes after changes in collisions, gravity, or horizontal direction. When we reverse horizontal motion while holding the final image fixed, the earlier frames alone distinguish the histories. Readers recover the resulting velocity change more accurately under linear flow matching in all six seed pairs, both at constant velocity and under gravity. This advantage does not extend to predicting velocity changes under altered collision or gravity conditions. Gravity strength and contact-time estimates also show no consistent advantage
(Appendix~\ref{app:physical-responses}). 

Together, we find linear flow matching's more faithful representation of scene history supports more accurate estimates of current and future position and motion, without conferring generally better predictions of how physical interactions shape those trajectories.

\section{Training Ingredients}
\label{sec:training-ingredients}
This section examines why these training objectives produce the observed representational discrepancy.

\begin{figure*}[!t]
  \centering
  \includegraphics[width=\textwidth]{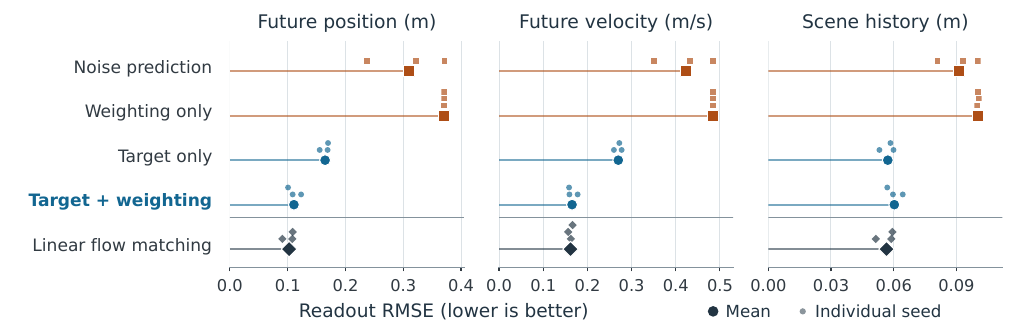}
  \caption{Target--weighting interaction in 3D at 80k updates (direct
  weights). The first four rows retain diffusion input scaling. Large
  markers show mean readout RMSE across three paired seeds, and small
  markers show individual seeds.}
  \label{fig:training-ingredients}
\end{figure*}

The advantage could reflect the prediction task, the relative penalty on
clean-video errors at different noise levels, or the overall scale of the
noisy input. To distinguish these possibilities and their interactions,
we test all eight combinations of prediction target, effective loss
weighting, and input scaling under matched training conditions, using
six paired training seeds. We express both losses in terms of clean-video
reconstruction error and adjust the loss multiplier so that changing the
prediction target alone preserves the effective weighting. This allows
us to separate each ingredient's effects from its interactions with the
others (Appendix~\ref{app:ingredient-formulations}).

In 3D at 80k updates, the transport target alone improves forecasts,
while flow-matching weighting alone worsens them. Together they recover
94\% of flow matching's advantage in future position and 98\% in future
velocity with diffusion's input scaling held fixed
(Figure~\ref{fig:training-ingredients}). The six-seed 2D factorial
supports the same target--weighting interaction at all three evaluated
endpoints; full results and the paired-seed recovery calculation appear
in Appendix~\ref{app:ingredient-results}. The interaction persists when
we give the models the same corrupted videos or intermediate samples
from a common generator (Appendix~\ref{app:common-ingredient-inputs}).

At high noise, a substantial clean-video reconstruction error corresponds
to only a small noise-prediction error, contributing little to the
noise-prediction loss. Linear flow matching predicts the difference
between noise and clean video, so the same reconstruction mistake remains
substantial in its prediction error and loss. Its target--weighting
combination thus maintains stronger pressure to recover scene information
when little video signal remains. Retaining diffusion's weighting weakens
this pressure even with the transport target, while reweighting noise
prediction retains a noise-to-video conversion that amplifies small
prediction errors. Combining the transport target with flow-matching
weighting preserves the reconstruction penalty without this amplification.
The resulting lower high-noise reconstruction errors
(Appendix~\ref{app:ingredient-denoising}) support this explanation for
the more accurate scene representations learned by linear flow matching.

\section{Generative Use}
\label{sec:generative-use}
Having examined how accessible physical quantities are within hidden activations, we now ask how completed videos compare under the two objectives. Through this comparison, we explore when and how better latent representations of physical scenes yield more accurate generated trajectories during training.

\subsection{Generation Accuracy with Continued Training}
\label{sec:generation-training-budgets}

\begin{figure*}[!t]
  \centering
  \includegraphics[width=\textwidth]{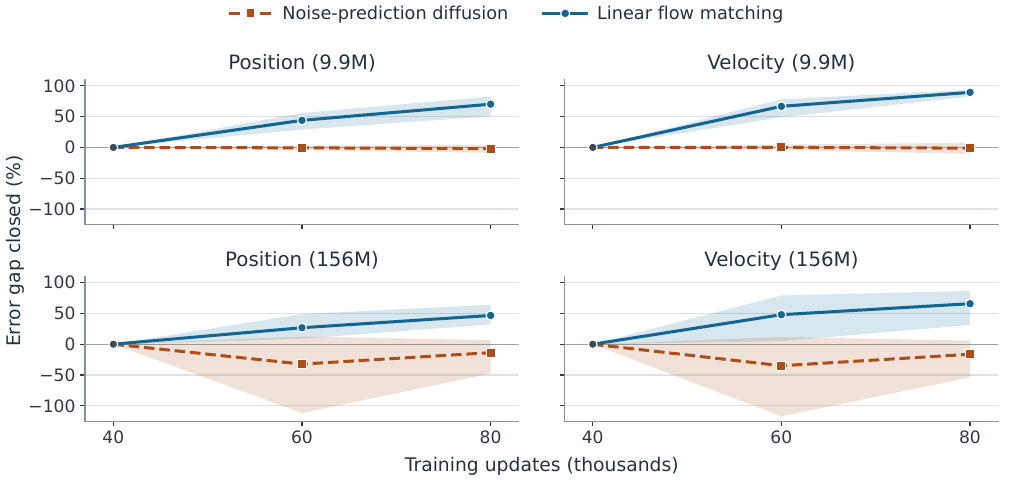}
  \caption{Percentage of each model's trajectory-error gap to the
  ground-truth tracking reference closed since 40k updates. Shading shows
  approximate pointwise 95\% bootstrap intervals over paired seeds and scenes.}
  \label{fig:generation-training-progress}
\end{figure*}

\begin{table*}[!t]
\centering
\small
\begin{tabular}{llrrrrrr}
\toprule
& & \multicolumn{3}{c}{Position RMSE (m) $\downarrow$}
  & \multicolumn{3}{c}{Velocity RMSE (m/s) $\downarrow$} \\
\cmidrule(lr){3-5}\cmidrule(lr){6-8}
Transformer & Training objective & 40k & 60k & 80k & 40k & 60k & 80k \\
\midrule
9.9M & Noise prediction & 2.4114 & 2.4279 & 2.4471 & 45.640 & 45.611 & 45.826 \\
 & Linear flow matching & \textbf{0.1666} & \textbf{0.1087} & \textbf{0.0723} & \textbf{2.299} & \textbf{1.296} & \textbf{0.955} \\
\midrule
156M & Noise prediction & 1.5748 & 1.7596 & 1.6484 & 31.720 & 35.884 & 33.679 \\
 & Linear flow matching & \textbf{0.0471} & \textbf{0.0437} & \textbf{0.0417} & \textbf{0.861} & \textbf{0.831} & \textbf{0.827} \\
\bottomrule
\end{tabular}
\caption{Finished-video trajectory errors across training budgets (direct weights). Entries average six paired seeds for 9.9M and three for 156M on 192 scenes; bold marks lower error within each objective pair.}
\label{tab:generation-training-budgets}
\end{table*}

We now shift our focus to the physical correctness of completed videos generated under the two objectives. We compare finished videos from the 9.9M and
156M transformers at 40k, 60k, and 80k updates, using direct model weights
and the same held-out 2D scenes and initial noise across checkpoints. Object-template tracking measures generated position and velocity under the matched sampling protocol in Appendix~\ref{app:sampling-protocol}. Table~\ref{tab:generation-training-budgets} reports absolute RMSE, while Figure~\ref{fig:generation-training-progress} shows the percentage of each model's initial error gap to the tracking reference closed since 40k updates.

Linear flow matching achieves lower position and velocity error at every
evaluated budget and improves further at both model sizes
(Table~\ref{tab:generation-training-budgets}). Both errors decrease at
every successive checkpoint in all nine flow-matching runs, compared
with only one of nine noise-prediction runs
(Appendix~\ref{app:generation-training-budgets}).
Over the same training period, the 9.9M flow-matching transformer also
develops more accurate representations of all five physical quantities
measured in Section~\ref{sec:physical-scene-information}
(Appendix~\ref{app:representation-advantage}).
A second tracker, direct image comparisons, and alternative samplers confirm the gap.

\subsection{Use of Motion History Through Training}
\label{sec:ingredient-history}

Following the protocol in Section~\ref{sec:generation-training-budgets},
we evaluate generated trajectories across the 3D training formulations
from Section~\ref{sec:training-ingredients}. The same prediction target
and loss weighting that explain flow matching's representational
advantage also recover nearly its entire generation advantage
(Appendix~\ref{app:generation-robustness}).

Section~\ref{sec:scene-history} identifies a more faithful representation
of scene history as a central feature of the representational advantage.
Given that the same training ingredients explain both advantages, we
investigate whether they also enable the generator to use motion history
more effectively.
In 128 pairs of 2D scenes, we reverse both objects' horizontal motion
while keeping the last observed frame and initial noise identical.
Only the earlier frames reveal which way the objects were moving.
We measure how much of the simulated trajectory change appears in
position readouts before the first sampling update and in the
completed videos (Table~\ref{tab:ingredient-history-summary}).

\begin{table}[!htb]
\centering
\small
\caption{\textbf{Effect of loss weighting on motion history use.}
Percentages show the simulated motion change captured in the initial
readout and video. RMSE measures trajectory change error. Values
average six paired seeds with fixed transport target and input scaling.}
\label{tab:ingredient-history-summary}
\setlength{\tabcolsep}{3pt}
\begin{tabular*}{\columnwidth}{@{\extracolsep{\fill}}llrrr@{}}
\toprule
Updates & Weighting & Readout & Video & RMSE (m) \\
\midrule
40k & Diffusion     & 1.0\% & 0.9\% & 0.431 \\
    & Flow matching & \textbf{55.3\%} & \textbf{93.0\%} & \textbf{0.151} \\
\midrule
80k & Diffusion     & 20.3\% & 16.9\% & 0.434 \\
    & Flow matching & \textbf{53.6\%} & \textbf{97.6\%} & \textbf{0.062} \\
\bottomrule
\end{tabular*}
\end{table}

At 80k updates, adding flow-matching weighting to the transport target
raises the generated motion response from 16.9\% to 97.6\%, on par with
linear flow matching. The same weighting change under noise prediction
yields an increase of only 0.24 percentage points. Disk fitting and
direct pixel comparisons confirm the gain under transport prediction
in all six seeds (Appendix~\ref{app:ingredient-history}).
With both ingredients, the initial readout response changes little
from 40k to 80k, while RMSE in the generated trajectory change falls by 59\%.
The same combination that improves scene representations thus enables
more effective use of motion history during generation.

\subsection{Causal Use of Latent Representations}
\label{sec:causal-generative-use}

Flow matching's more faithful representation of scene history supports
more accurate position and motion estimates (Section~\ref{sec:scene-history}). We now investigate whether the generator itself relies on this information to produce accurate trajectories. To disrupt position-dependent computation, we suppress an attention head
identified by its sensitivity to changes in object position (Appendix~\ref{app:scene-information-removal}). To remove
motion history, we replace the preceding observations with repetitions
of the final observed frame. In the 9.9M flow-matching transformer at
80k updates, either intervention degrades trajectory accuracy. Combining
both increases position and velocity error approximately eightfold and
ninefold, respectively, across all six seeds
(Appendix~\ref{app:scene-information-removal}). These results establish
a causal role for position- and history-dependent computation in
generating accurate trajectories.

We next examine whether this contribution of position and scene history to trajectory accuracy strengthens with continued training. We evaluate videos from both models after exchanging the position- and history-dependent contributions to the sampling predictions between
40k and 80k checkpoints. Transferring the later model's joint contribution into the
earlier model reduces mean position and velocity RMSE by 31.8\% and
48.7\%, respectively, whereas the reverse exchange increases both
errors (Table~\ref{tab:joint-contribution-transfer-summary}). These effects hold in all six seeds against both the unmodified
models and matched scrambled controls
(Appendix~\ref{app:contribution-transfers},
Figure~\ref{fig:contribution-transfers}). Continued flow-matching training thus develops more effective computation that causally improves generated trajectories.

\begin{table*}[t]
\centering
\small
\setlength{\tabcolsep}{5pt}
\caption{Joint position/history transfers in 9.9M transformers: mean object-template
RMSE changes relative to unmodified recipients (six paired seeds, 48 scenes;
negative is better). Arrows denote donor $\rightarrow$ recipient checkpoints.
See Appendix~\ref{app:contribution-transfers} for per-seed results and controls.}
\label{tab:joint-contribution-transfer-summary}
\begin{tabular}{@{}lcrr@{}}
\toprule
Training objective & Contribution transferred
& \shortstack{Position error\\change (\%)}
& \shortstack{Velocity error\\change (\%)} \\
\midrule
Linear flow matching & 80k $\rightarrow$ 40k & $\mathbf{-31.8}$ & $\mathbf{-48.7}$ \\
Noise-prediction diffusion & 80k $\rightarrow$ 40k & $+1.0$ & $+1.2$ \\
\midrule
Linear flow matching & 40k $\rightarrow$ 80k & $\mathbf{+346.9}$ & $\mathbf{+502.3}$ \\
Noise-prediction diffusion & 40k $\rightarrow$ 80k & $-2.4$ & $-3.7$ \\
\bottomrule
\end{tabular}
\end{table*}

Across the 156M transformer, U-Net, and higher learning-rate setting,
transferring the later history contribution improves position accuracy
in all three flow-matching seeds, while reversing the transfer worsens
it. Forward transfer at the lower learning rate is mixed, and velocity
effects are less consistent. Under noise prediction, the later joint
contribution yields no average improvement in the 9.9M transformer,
although the larger transformer and U-Net develop useful history
contributions (Appendix~\ref{app:generative-use-configurations}).
Both objectives therefore develop useful scene-dependent computation.
Under flow matching, continued training more effectively translates
this computation into accurate generated trajectories, helping explain
the sustained improvements observed in
Section~\ref{sec:generation-training-budgets}.

\subsection{Representation and Use Across Architectures}
\label{sec:representation-use-architectures}

\begin{table*}[t]
\centering
\small
\setlength{\tabcolsep}{5pt}
\caption{Flow-matching representation--decoder exchanges. Mean finished-video object-template RMSE (lower is better) over six transformer and three U-Net seeds, with 96 scenes and noise paired within each backbone. See Appendix~\ref{app:representation-decoder} for per-seed and earlier-layer results.}
\label{tab:representation-decoder}
\begin{tabular}{@{}ccrrrr@{}}
\toprule
Representation & Decoder & \multicolumn{2}{c}{9.9M transformer} & \multicolumn{2}{c}{9.5M U-Net} \\
\cmidrule(lr){3-4}\cmidrule(lr){5-6}
checkpoint & checkpoint & Position (m) & Velocity (m/s) & Position (m) & Velocity (m/s) \\
\midrule
40k & 40k & 0.188 & 2.883 & 0.068 & 0.879 \\
40k & 80k & 0.191 & 2.879 & 0.063 & 0.844 \\
80k & 40k & 0.097 & 1.623 & 0.100 & 1.748 \\
80k & 80k & \textbf{0.070} & \textbf{0.948} & \textbf{0.053} & \textbf{0.840} \\
\bottomrule
\end{tabular}
\end{table*}

To distinguish improvements in representations from improvements in
their downstream use, we combine the representation-producing layers
and final decoder from frozen 40k and 80k flow-matching checkpoints.
The decoder converts the final hidden representation into the model's
sampling prediction; all four combinations are evaluated on paired
scenes and initial noise (Table~\ref{tab:representation-decoder}).
With the 40k decoder held fixed, switching to the 80k representations reduces
position and velocity errors in all six transformer runs but increases
both in all three U-Net runs. Updating only the decoder reduces both
errors in every U-Net run while leaving mean transformer errors nearly
unchanged. Both architectures achieve their lowest mean errors with
both components from 80k.

The transformer thus benefits primarily from better final representations,
whereas the U-Net relies more on learning how to decode them.
Checks that pass exactly the same hidden tensor to both
decoders also identify changes in accuracy attributable to downstream
computation. Earlier-layer exchanges locate useful U-Net representation
changes upstream of this final decoding dependence
(Appendix~\ref{app:representation-decoder}). These results distinguish
the contributions of representations and their use while showing how
their compatibility develops through training.

We test how the flow-matching transformer uses motion history to
generate trajectories. In the final three blocks, learned changes in
attention selection and message construction improve position and
history readouts, and reverting either operation reduces trajectory
accuracy (Appendix~\ref{app:attention-development}). At 80k, we swap
one head's message between histories with identical final frames but
opposite horizontal motion. Tracked trajectories shift toward the
donor's path in all six seeds, averaging 11.8\% of the simulated
trajectory difference (Table~\ref{tab:history-motion-steering}).
We can thus steer generated motion through the same attention pathway
that training refines to represent scene history.

\begin{table}[t]
\centering\small
\setlength{\tabcolsep}{3pt}
\caption{Directional motion response at 80k (\% of physical contrast) across six transformer seeds. The first three rows use flow matching. See Appendix~\ref{app:directional-history-interventions}.}
\label{tab:history-motion-steering}
\begin{tabular}{@{}lrr@{}}
\toprule
Intervention & Mean & Range \\
\midrule
Selected head & 11.77 & $[0.04, 44.45]$ \\
Shuffled history & 7.31 & $[-0.16, 22.82]$ \\
Neighboring head & 3.76 & $[-1.40, 15.95]$ \\
\midrule
Noise-prediction head & 0.65 & $[-0.84, 2.66]$ \\
\bottomrule
\end{tabular}
\end{table}

\section{Discussion and Limitations}
\label{sec:discussion}
\label{sec:limitations}
\paragraph{What the objective comparison explains.}
Comparisons of diffusion and flow matching have shown that prediction
parameterization and loss weighting affect learning and generation
quality \citep{esser2024scalingrectifiedflowtransformers,
li2026basicsletdenoisinggenerative}. Our findings explore these differences through physical understanding. Under matched conditions,
linear flow matching learns more accurate, usable information about
position, motion, and scene history. Its joint prediction target and
weighting maintain stronger supervision of clean-scene errors at high
noise, and transferring this combination reproduces the representational
advantage while retaining diffusion input scaling. Our findings favor linear flow matching over noise-prediction diffusion for physically accurate video generation. More generally, they suggest that the prediction target and loss weighting should be chosen jointly to maintain a strong penalty for scene reconstruction errors at high noise levels.

\paragraph{Why the representation findings matter.}
Linear flow matching develops a more faithful and usable internal account
of scene history, position, and motion. The fidelity of these representations matters because video generators
intended to serve as world models must track how an environment evolves
as well as generate accurate videos. This places the objective comparison within the
broader question of how learning to generate visual experience produces
knowledge of the physical world. Our results show that this knowledge
can become stronger through better construction and retention of scene
state, without a corresponding general improvement in representing
physical laws. Looking beyond generated outputs reveals that flow matching's advantage in physical understanding lies in its more faithful representation of how the physical state of a scene evolves over time.

\paragraph{Why the generation findings matter.}
Our findings establish the learned use of scene information as a causal
contributor to physically accurate generation. Representation-alignment
methods have shown that aligning internal features can improve generation
\citep{zhang2025videorepalearningphysicsvideo}; our evidence identifies
computation through which training makes scene information more useful. This makes the connection between latent representations and generated motion a concrete target for improvement.  Flow matching more consistently develops scene-dependent contributions whose
benefits reach the finished trajectories, while noise-prediction models
can acquire useful history contributions without corresponding gains in
overall generation. The formulations thus differ in how successfully
additional training converts internal capabilities into accurate physical
behavior. This supplies a functional account of what improves inside the
generator when its physical accuracy increases, giving objective
comparisons explanatory value alongside their performance rankings.

\paragraph{Implications for representation alignment.}
Representation alignment has improved video physical plausibility by
transferring information from pretrained video encoders
\citep{zhang2025videorepalearningphysicsvideo}, with the goal of turning
better scene information into more accurate generated trajectories. Our findings identify representation quality and its learned generative use as distinct
contributors to physical accuracy, with architecture-specific alignment. Under flow matching, trajectory gains depend more on decoder adaptation
in the U-Net than in the transformer. These results motivate prioritizing
more accurate scene representations in transformer alignment and more
effective generative use of those representations in U-Net alignment. The transformer's learned attention pathway for scene history provides a causal route for steering generated motion. To improve trajectory accuracy, transformer alignment should target attention selection
and message construction alongside scene features.

\paragraph{Transfer to realistic video models.}
Our controlled environments isolate how training objectives shape
physical scene representations. An important open question is how these
effects develop with increasing visual complexity. Prior work demonstrates
that rendering quality and visual diversity influence the transfer of
physical behavior in video generators
\citep{zhao2025syntheticvideoenhancesphysicalfidelity}. Richer visual environments may provide additional cues for learning physical relationships which may impact the two objectives differently. Our findings motivate further investigation of how
representational and generation advantages develop as demands for
visual fidelity vary.

\paragraph{Object tracking error.}
When objects deform or disappear, tracking errors can inflate measured
trajectory errors. Independent localization and direct image comparisons
corroborate the generation gap (Appendix~\ref{app:generation-robustness}).

\section{Conclusion}
\label{sec:conclusion}
We presented the first controlled comparison of how linear flow matching and
noise-prediction diffusion shape physical scene representations and their
use in video generation. Across the tested configurations, flow matching
learns more accurate and usable position, motion, and scene-history
information. The advantage is characterized by a more faithful account
of recent trajectories and is explained by the interaction of prediction
target and loss weighting. Causal interventions further show that
continued flow-matching training develops position- and history-dependent
computation that improves generated trajectories. Noise-prediction models
can also learn useful scene-dependent computation, but its benefits for
generation are less consistent.

Together, these results support an account of physical generation in
which the training objective shapes both the internal scene model and
the computation that makes it useful. The connection between scene
knowledge and generated behavior is itself learned, with linear flow
matching providing a stronger foundation for its development in our
comparisons. This makes the use of accurate scene information a
concrete target for improving physical generation. Representation
alignment and guidance can build on this account by aiming to make
better internal scene estimates produce corresponding improvements in
the generated motion.

\FloatBarrier
\section*{Acknowledgments}
The authors used OpenAI Codex to assist with experimental design and
implementation, evaluation, analysis, figure preparation, and manuscript
drafting and revision.

\bibliography{references}

\begin{thebibliography}{28}
\providecommand{\natexlab}[1]{#1}
\providecommand{\url}[1]{\texttt{#1}}
\expandafter\ifx\csname urlstyle\endcsname\relax
  \providecommand{\doi}[1]{doi: #1}\else
  \providecommand{\doi}{doi: \begingroup \urlstyle{rm}\Url}\fi

\bibitem[Blattmann et~al.(2023)Blattmann, Rombach, Ling, Dockhorn, Kim, Fidler,
  and Kreis]{blattmann2023alignlatentshighresolutionvideo}
Blattmann, A., Rombach, R., Ling, H., Dockhorn, T., Kim, S.~W., Fidler, S., and
  Kreis, K.
\newblock Align your latents: High-resolution video synthesis with latent
  diffusion models, 2023.
\newblock URL \url{https://arxiv.org/abs/2304.08818}.

\bibitem[Coumans \& Bai(2016--2021)Coumans and Bai]{coumans2021}
Coumans, E. and Bai, Y.
\newblock {PyBullet}, a {Python} module for physics simulation for games,
  robotics and machine learning.
\newblock \url{http://pybullet.org}, 2016--2021.

\bibitem[Esmati et~al.(2026)Esmati, Nath, Hofmann, Nowrouzezahrai, Kahou, and
  Mirmehdi]{esmati2026invisiblehandphysicsvideo}
Esmati, P., Nath, S., Hofmann, K., Nowrouzezahrai, D., Kahou, S.~E., and
  Mirmehdi, M.
\newblock The invisible hand of physics: When video diffusion models know more
  than they show, 2026.
\newblock URL \url{https://arxiv.org/abs/2606.05328}.

\bibitem[Esser et~al.(2024)Esser, Kulal, Blattmann, Entezari, M{\"u}ller,
  Saini, Levi, Lorenz, Sauer, Boesel, Podell, Dockhorn, English, Lacey,
  Goodwin, Marek, and Rombach]{esser2024scalingrectifiedflowtransformers}
Esser, P., Kulal, S., Blattmann, A., Entezari, R., M{\"u}ller, J., Saini, H.,
  Levi, Y., Lorenz, D., Sauer, A., Boesel, F., Podell, D., Dockhorn, T.,
  English, Z., Lacey, K., Goodwin, A., Marek, Y., and Rombach, R.
\newblock {Scaling Rectified Flow Transformers for High-Resolution Image
  Synthesis}, 2024.
\newblock URL \url{https://arxiv.org/abs/2403.03206}.

\bibitem[Gagneux et~al.(2026)Gagneux, Martin, Gribonval, and
  Massias]{gagneux2026trainingflowmatchingrole}
Gagneux, A., Martin, S., Gribonval, R., and Massias, M.
\newblock Training flow matching: The role of weighting and parameterization,
  2026.
\newblock URL \url{https://arxiv.org/abs/2603.06454}.

\bibitem[Hassan et~al.(2026)Hassan, Messaoud, Li, and
  Alahi]{hassan2026propriolatentselfscoringinferencetime}
Hassan, M., Messaoud, K., Li, W., and Alahi, A.
\newblock Proprio: Latent self-scoring and inference-time refinement for
  physically plausible video generation, 2026.
\newblock URL \url{https://arxiv.org/abs/2605.28230}.

\bibitem[Ho et~al.(2020)Ho, Jain, and
  Abbeel]{ho2020denoisingdiffusionprobabilisticmodels}
Ho, J., Jain, A., and Abbeel, P.
\newblock {Denoising Diffusion Probabilistic Models}, 2020.
\newblock URL \url{https://arxiv.org/abs/2006.11239}.

\bibitem[Ho et~al.(2022)Ho, Salimans, Gritsenko, Chan, Norouzi, and
  Fleet]{ho2022videodiffusionmodels}
Ho, J., Salimans, T., Gritsenko, A., Chan, W., Norouzi, M., and Fleet, D.~J.
\newblock Video diffusion models, 2022.
\newblock URL \url{https://arxiv.org/abs/2204.03458}.

\bibitem[Huang et~al.(2026)Huang, Kaushik, Chen, Pan, Geng, Chehab,
  Moreno-Pino, and Simchowitz]{huang2026nanoworldmodelsminimalist}
Huang, S., Kaushik, P., Chen, M., Pan, H., Geng, K., Chehab, O., Moreno-Pino,
  F., and Simchowitz, M.
\newblock Nano world models: A minimalist implementation of future video
  prediction, 2026.
\newblock URL \url{https://arxiv.org/abs/2605.23993}.

\bibitem[Joseph et~al.(2026)Joseph, Garrido, Balestriero, Kowal, Fel,
  Bakhtiari, Richards, and Rabbat]{joseph2026interpretingphysicsvideoworld}
Joseph, S., Garrido, Q., Balestriero, R., Kowal, M., Fel, T., Bakhtiari, S.,
  Richards, B., and Rabbat, M.
\newblock Interpreting physics in video world models, 2026.
\newblock URL \url{https://arxiv.org/abs/2602.07050}.

\bibitem[Kang et~al.(2025)Kang, Yue, Lu, Lin, Zhao, Wang, Huang, and
  Feng]{kang2025farvideogenerationworld}
Kang, B., Yue, Y., Lu, R., Lin, Z., Zhao, Y., Wang, K., Huang, G., and Feng, J.
\newblock How far is video generation from world model: A physical law
  perspective, 2025.
\newblock URL \url{https://arxiv.org/abs/2411.02385}.

\bibitem[Kneifl et~al.(2026)Kneifl, Skalski, Twardowski, and
  Deja]{kneifl2026doesphysicsliveactivations}
Kneifl, J., Skalski, J., Twardowski, B., and Deja, K.
\newblock Does physics live in the activations? localizing physical quantities
  in video diffusion models, 2026.
\newblock URL \url{https://arxiv.org/abs/2610.03154}.

\bibitem[Kong et~al.(2025)Kong, Tian, Zhang, Min, Dai, Zhou, Xiong, Li, Wu,
  Zhang, Wu, Lin, Yuan, Long, Wang, Wang, Li, Huang, Yang, Tan, Wang, Song,
  Bai, Wu, Xue, Wang, Wang, Liu, Li, Li, Wang, Yu, Deng, Li, Chen, Cui, Peng,
  Yu, He, Xu, Zhou, Xu, Tao, Lu, Liu, Zhou, Wang, Yang, Wang, Liu, Jiang, and
  Zhong]{kong2025hunyuanvideosystematicframeworklarge}
Kong, W., Tian, Q., Zhang, Z., Min, R., Dai, Z., Zhou, J., Xiong, J., Li, X.,
  Wu, B., Zhang, J., Wu, K., Lin, Q., Yuan, J., Long, Y., Wang, A., Wang, A.,
  Li, C., Huang, D., Yang, F., Tan, H., Wang, H., Song, J., Bai, J., Wu, J.,
  Xue, J., Wang, J., Wang, K., Liu, M., Li, P., Li, S., Wang, W., Yu, W., Deng,
  X., Li, Y., Chen, Y., Cui, Y., Peng, Y., Yu, Z., He, Z., Xu, Z., Zhou, Z.,
  Xu, Z., Tao, Y., Lu, Q., Liu, S., Zhou, D., Wang, H., Yang, Y., Wang, D.,
  Liu, Y., Jiang, J., and Zhong, C.
\newblock {HunyuanVideo}: A systematic framework for large video generative
  models, 2025.
\newblock URL \url{https://arxiv.org/abs/2412.03603}.

\bibitem[Li \& He(2026)Li and He]{li2026basicsletdenoisinggenerative}
Li, T. and He, K.
\newblock Back to basics: Let denoising generative models denoise, 2026.
\newblock URL \url{https://arxiv.org/abs/2511.13720}.

\bibitem[Lipman et~al.(2023)Lipman, Chen, Ben-Hamu, Nickel, and
  Le]{lipman2023flowmatchinggenerativemodeling}
Lipman, Y., Chen, R. T.~Q., Ben-Hamu, H., Nickel, M., and Le, M.
\newblock {Flow Matching for Generative Modeling}, 2023.
\newblock URL \url{https://arxiv.org/abs/2210.02747}.

\bibitem[Loshchilov \& Hutter(2019)Loshchilov and
  Hutter]{loshchilov2019decoupledweightdecayregularization}
Loshchilov, I. and Hutter, F.
\newblock Decoupled weight decay regularization, 2019.
\newblock URL \url{https://arxiv.org/abs/1711.05101}.

\bibitem[Ma et~al.(2024)Ma, Goldstein, Albergo, Boffi, Vanden-Eijnden, and
  Xie]{ma2024sitexploringflowdiffusionbased}
Ma, N., Goldstein, M., Albergo, M.~S., Boffi, N.~M., Vanden-Eijnden, E., and
  Xie, S.
\newblock {SiT: Exploring Flow and Diffusion-based Generative Models with
  Scalable Interpolant Transformers}, 2024.
\newblock URL \url{https://arxiv.org/abs/2401.08740}.

\bibitem[NVIDIA et~al.(2025)NVIDIA, Agarwal, Ali, Bala, Balaji, Barker, Cai,
  Chattopadhyay, Chen, Cui, Ding, Dworakowski, Fan, Fenzi, Ferroni, Fidler,
  Fox, Ge, Ge, Gu, Gururani, He, Huang, Huffman, Jannaty, Jin, Kim, Klár, Lam,
  Lan, Leal-Taixe, Li, Li, Lin, Lin, Ling, Liu, Liu, Luo, Ma, Mao, Mo,
  Mousavian, Nah, Niverty, Page, Paschalidou, Patel, Pavao, Ramezanali, Reda,
  Ren, Sabavat, Schmerling, Shi, Stefaniak, Tang, Tchapmi, Tredak, Tseng,
  Varghese, Wang, Wang, Wang, Wang, Wei, Wei, Wu, Xu, Yang, Yen-Chen, Zeng,
  Zeng, Zhang, Zhang, Zhang, Zhao, and
  Zolkowski]{nvidia2025cosmosworldfoundationmodel}
NVIDIA, Agarwal, N., Ali, A., Bala, M., Balaji, Y., Barker, E., Cai, T.,
  Chattopadhyay, P., Chen, Y., Cui, Y., Ding, Y., Dworakowski, D., Fan, J.,
  Fenzi, M., Ferroni, F., Fidler, S., Fox, D., Ge, S., Ge, Y., Gu, J.,
  Gururani, S., He, E., Huang, J., Huffman, J., Jannaty, P., Jin, J., Kim,
  S.~W., Klár, G., Lam, G., Lan, S., Leal-Taixe, L., Li, A., Li, Z., Lin,
  C.-H., Lin, T.-Y., Ling, H., Liu, M.-Y., Liu, X., Luo, A., Ma, Q., Mao, H.,
  Mo, K., Mousavian, A., Nah, S., Niverty, S., Page, D., Paschalidou, D.,
  Patel, Z., Pavao, L., Ramezanali, M., Reda, F., Ren, X., Sabavat, V. R.~N.,
  Schmerling, E., Shi, S., Stefaniak, B., Tang, S., Tchapmi, L., Tredak, P.,
  Tseng, W.-C., Varghese, J., Wang, H., Wang, H., Wang, H., Wang, T.-C., Wei,
  F., Wei, X., Wu, J.~Z., Xu, J., Yang, W., Yen-Chen, L., Zeng, X., Zeng, Y.,
  Zhang, J., Zhang, Q., Zhang, Y., Zhao, Q., and Zolkowski, A.
\newblock Cosmos world foundation model platform for physical {AI}, 2025.
\newblock URL \url{https://arxiv.org/abs/2501.03575}.

\bibitem[Punzo et~al.(2026)Punzo, Caselli, Pantelidis, Massafra, Lo~Sardo, and
  Salehi]{punzo2026probe4physics}
Punzo, S., Caselli, N., Pantelidis, I., Massafra, F., Lo~Sardo, S., and Salehi,
  M.
\newblock How do video foundation models encode intuitive physics? probing
  across pretraining paradigms.
\newblock In \emph{NeurIPS 2026 Workshop on World Models in Physical AI}, 2026.
\newblock URL \url{https://arxiv.org/abs/2606.09646}.

\bibitem[Sellam et~al.(2022)Sellam, Yadlowsky, Tenney, Wei, Saphra, D'Amour,
  Linzen, Bastings, Turc, Eisenstein, Das, and Pavlick]{sellam2022multiberts}
Sellam, T., Yadlowsky, S., Tenney, I., Wei, J., Saphra, N., D'Amour, A.,
  Linzen, T., Bastings, J., Turc, I., Eisenstein, J., Das, D., and Pavlick, E.
\newblock The {MultiBERTs}: {BERT} reproductions for robustness analysis.
\newblock In \emph{International Conference on Learning Representations}, 2022.
\newblock URL \url{https://arxiv.org/abs/2106.16163}.

\bibitem[Song et~al.(2021)Song, Sohl-Dickstein, Kingma, Kumar, Ermon, and
  Poole]{song2021scorebasedgenerativemodelingstochastic}
Song, Y., Sohl-Dickstein, J., Kingma, D.~P., Kumar, A., Ermon, S., and Poole,
  B.
\newblock {Score-Based Generative Modeling through Stochastic Differential
  Equations}, 2021.
\newblock URL \url{https://arxiv.org/abs/2011.13456}.

\bibitem[Tang et~al.(2026)Tang, Zhong, and
  Ding]{tang2026seekingphysicsdiffusionnoise}
Tang, C., Zhong, L., and Ding, F.
\newblock Seeking physics in diffusion noise, 2026.
\newblock URL \url{https://arxiv.org/abs/2603.14294}.

\bibitem[{Team Wan} et~al.(2025){Team Wan}, Wang, Ai, Wen, Mao, Xie, Chen, Yu,
  Zhao, Yang, Zeng, Wang, Zhang, Zhou, Wang, Chen, Zhu, Zhao, Yan, Huang, Feng,
  Zhang, Li, Wu, Chu, Feng, Zhang, Sun, Fang, Wang, Gui, Weng, Shen, Lin, Wang,
  Wang, Zhou, Wang, Shen, Yu, Shi, Huang, Xu, Kou, Lv, Li, Liu, Wang, Zhang,
  Huang, Li, Wu, Liu, Pan, Zheng, Hong, Shi, Feng, Jiang, Han, Wu, and
  Liu]{wan2025wanopenadvancedlargescale}
{Team Wan}, Wang, A., Ai, B., Wen, B., Mao, C., Xie, C.-W., Chen, D., Yu, F.,
  Zhao, H., Yang, J., Zeng, J., Wang, J., Zhang, J., Zhou, J., Wang, J., Chen,
  J., Zhu, K., Zhao, K., Yan, K., Huang, L., Feng, M., Zhang, N., Li, P., Wu,
  P., Chu, R., Feng, R., Zhang, S., Sun, S., Fang, T., Wang, T., Gui, T., Weng,
  T., Shen, T., Lin, W., Wang, W., Wang, W., Zhou, W., Wang, W., Shen, W., Yu,
  W., Shi, X., Huang, X., Xu, X., Kou, Y., Lv, Y., Li, Y., Liu, Y., Wang, Y.,
  Zhang, Y., Huang, Y., Li, Y., Wu, Y., Liu, Y., Pan, Y., Zheng, Y., Hong, Y.,
  Shi, Y., Feng, Y., Jiang, Z., Han, Z., Wu, Z.-F., and Liu, Z.
\newblock Wan: Open and advanced large-scale video generative models, 2025.
\newblock URL \url{https://arxiv.org/abs/2503.20314}.

\bibitem[Wang et~al.(2026)Wang, Zheng, Yuan, Yang, and
  Liu]{wang2026chosenfuture}
Wang, X., Zheng, H., Yuan, M., Yang, L., and Liu, Z.
\newblock A chosen future can still be rewritten: Causal writability in video
  models, 2026.
\newblock URL \url{https://arxiv.org/abs/2609.15980}.

\bibitem[Yang et~al.(2024)Yang, Du, Ghasemipour, Tompson, Kaelbling,
  Schuurmans, and Abbeel]{yang2024learninginteractiverealworldsimulators}
Yang, S., Du, Y., Ghasemipour, K., Tompson, J., Kaelbling, L., Schuurmans, D.,
  and Abbeel, P.
\newblock Learning interactive real-world simulators, 2024.
\newblock URL \url{https://arxiv.org/abs/2310.06114}.

\bibitem[Yuan et~al.(2026)Yuan, Zhang, Friedrich, Beltran-Velez, Hall,
  Askari-Hemmat, Han, Ballas, Drozdzal, and
  Romero-Soriano]{yuan2026inferencetimephysicsalignmentvideo}
Yuan, J., Zhang, X., Friedrich, F., Beltran-Velez, N., Hall, M., Askari-Hemmat,
  R., Han, X., Ballas, N., Drozdzal, M., and Romero-Soriano, A.
\newblock Inference-time physics alignment of video generative models with
  latent world models, 2026.
\newblock URL \url{https://arxiv.org/abs/2601.10553}.

\bibitem[Zhang et~al.(2025)Zhang, Liao, Zhang, Meng, Wan, Yan, and
  Cheng]{zhang2025videorepalearningphysicsvideo}
Zhang, X., Liao, J., Zhang, S., Meng, F., Wan, X., Yan, J., and Cheng, Y.
\newblock {VideoREPA}: Learning physics for video generation through relational
  alignment with foundation models, 2025.
\newblock URL \url{https://arxiv.org/abs/2505.23656}.

\bibitem[Zhao et~al.(2025)Zhao, Ni, Wang, Cheng, Yang, Jiang, and
  Wang]{zhao2025syntheticvideoenhancesphysicalfidelity}
Zhao, Q., Ni, X., Wang, Z., Cheng, F., Yang, Z., Jiang, L., and Wang, B.
\newblock Synthetic video enhances physical fidelity in video synthesis, 2025.
\newblock URL \url{https://arxiv.org/abs/2503.20822}.

\end{thebibliography}
\bibliographystyle{icml2027}

\clearpage
\appendix
\onecolumn
\section{Implementation and Physical Environments}
\label{app:physical-environments}

\subsection{Architecture and Optimization}
\label{app:model-training-details}

We use the same backbone for both objectives within each comparison.
Both transformers apply joint space--time attention to $8\times 8$ RGB
patches, with sinusoidal position and noise embeddings, adaptive layer
normalization, GELU activations and zero-initialized residual gates and
output projections. The U-Net uses $3\times3\times3$ convolutions, group
normalization, SiLU and noise-level modulation. Two spatial downsampling
stages and skip connections preserve the temporal resolution.

\begin{center}
\small
\begin{tabular}{@{}lrlrr@{}}
\toprule
Backbone & Blocks & Hidden widths & Heads & MLP width\\
\midrule
9.9M transformer & 8 & 256 & 4 & 1024\\
156M transformer & 14 & 768 & 12 & 3280\\
9.5M U-Net & 5 & 72, 144, 288, 144, 72 & --- & ---\\
\bottomrule
\end{tabular}
\end{center}

Each input concatenates the noisy future, the clean observed prefix and
a binary observation mask. We scale RGB values to $[-1,1]$, mask future
pixels in the conditioning channels and compute loss on future frames.
For each seed we pair initialization, minibatches, Gaussian noise and
$s\sim\mathcal U[10^{-5},1]$ across objectives
(Equation~\ref{eq:snr-alignment}). We sample with replacement from
60,000 scenes. Four microbatches of eight form one update. We use
bfloat16 forward passes and AdamW with $(\beta_1,\beta_2)=(0.9,0.999)$,
zero weight decay and no clipping, dropout, augmentation or warmup.
Learning rates are constant at $10^{-4}$ or follow
$\eta_k=\eta_0[1+\cos(\pi(k-1)/80{,}000)]/2$,
$\eta_0\in\{10^{-4},3\times10^{-4}\}$.

The 9.9M constant-rate 2D comparison uses seeds 101, 202, 303, 404,
505 and 606. The other settings use the first three. We use direct
weights throughout except where indicated. The averaged checkpoints
in Appendices~\ref{app:representation-characterization}
and~\ref{app:training-ingredients} use an exponential moving average
(EMA) with decay 0.9999.

\subsection{Scene Definitions and Rendering}
\label{app:scene-definitions}

Each clip shows two objects of radius 0.25\,m in an eight-meter field
at $64\times64$ resolution and 16 frames/s. The first five of 21 RGB
frames condition generation. Below, intervals denote uniform draws,
distances are in meters and time is in seconds.

\paragraph{2D disks.}
We take the last observation as $t=0$. Between contacts,
$p(t)=p_0+v_0t+\tfrac12 at^2$.
Constant-velocity scenes start near $(2,4)$ and $(6,4)$ with coordinate
jitter in $[-0.2,0.2]$. Speed $[0.8,1.6]$ and a uniform direction define
mirrored velocities, with horizontal components scaled by 0.3.
Gravity scenes start near horizontal coordinates 2 and 6 with the same
jitter, vertical coordinates $[0.9,1.3]$, horizontal velocities
$[-0.7,0.7]$, downward velocities $[0.1,0.5]$, and shared downward
acceleration $[2,4]$ m/s$^2$. Collision scenes use a uniform axis, center
near $(4,4)$ with jitter $[-0.25,0.25]$, center velocity
$[-0.25,0.25]^2$, speed $[0.8,1.6]$, and contact time $[0.25,0.65]$ s.
Equal-mass objects reverse relative velocity at contact.
Disk edges are antialiased over one pixel on a
black background. Independent RGB colors are drawn from
$([0.75,1],0.12,[0.12,0.25])$ and $(0.12,[0.65,0.9],[0.75,1])$.

\paragraph{3D rigid bodies.}
PyBullet \citep{coumans2021} simulates the 3D environment at 240 Hz with
50 solver iterations and gravity $-9.81$ m/s$^2$. Unit-mass spheres
start on opposite sides of a plane, with horizontal magnitudes
$[0.8,1.15]$, lateral magnitudes $[0.08,0.35]$, and initial height
$0.27-\phi x$, where $\phi$ is the plane tilt. Rolling scenes use
plane tilts $[0.08,0.16]$ radians and rolling-consistent angular velocity.
Sliding scenes use a level plane and lateral friction $[0.12,0.25]$.
Both use initial horizontal speeds $[0.5,1.1]$ and lateral speed
magnitudes $[0.1,0.2]$. Off-axis collisions use opposing horizontal
speeds $[0.8,1.3]$, lateral velocities $[-0.2,0.2]$, and vertical
velocities $[0,0.8]$. Lateral friction is 0.55 outside sliding scenes.
Rolling and spinning friction are 0.001. Restitution is 0.8 for
collisions and 0.1 otherwise. Linear and angular damping are zero.

The fixed orthographic renderer projects world coordinates to
$(4+c x+s y,\;4+(s x-c y-z)/\sqrt2)$ with
$c=\cos(\pi/8)$ and $s=\sin(\pi/8)$. Depth determines occlusion.
Body-fixed half-sphere shading at 75\%/100\% brightness makes rotation
visible. Colors follow the 2D distributions. Simulator states supply
labels only, never generator inputs.

\subsection{Evaluation Splits and Coordinates}
The shared evaluation panel contains 384 reader-fitting scenes,
96 validation scenes, and 192 scenes per test condition. Each split is
balanced across the three physical families in its environment.
Independent scene seeds separate generator training, reader fitting,
validation, and testing. Test conditions comprise held-out scenes from
the training distribution and separate changes to motion parameters,
object appearance, or starting layouts. Appearance tests redraw colors
while retaining ordinary test trajectories. Motion shifts increase 2D
speed to $[1.8,2.2]$ m/s and gravity to $[4.5,5]$ m/s$^2$, or multiply
3D initial velocities by 1.4. Layout shifts translate starting coordinates
by $\pm0.75$ horizontally and $\pm0.5$ laterally/vertically, with signs
fixed by scene index and motion parameters unchanged.

We compare objectives within each environment in image coordinates.
In 3D, we also fit readers to world coordinates to test whether the
advantage extends to the full three-dimensional trajectories
(Appendix~\ref{app:representation-advantage}). Generated trajectories
are always tracked in the image plane.

\section{Representation Readout Details}
\label{app:representation-readouts}

\subsection{Spatiotemporal Pooling}
\label{app:activation-pooling}

Averaging over an entire clip can obscure where and when an object
appears \citep[Appendix~C.5]{joseph2026interpretingphysicsvideoworld}.
We retain a coarse spatial and temporal layout by adaptively averaging
each channel of the sixteen future-frame activations over three video-time
bins and a $4\times4$ grid. Concatenating the 48 vectors gives the reader
input at one block and sampling call. This pooling is linear and uses
no object labels.

For the direct-weight comparisons, feature and target coordinates are
standardized on the 384 reader-training scenes. Linear ridge regression
selects its penalty from $10^{-6},10^{-5},\ldots,10^4$ by mean standardized
squared error on the 96 validation scenes. Scores are transformed back
to physical units. Each target, site, and model receives an independent
fit with the same candidate penalties. Test scenes play no role in
fitting, normalization, or selection. The nonlinear reader is specified
in Appendix~\ref{app:nonlinear-readouts}.

\subsection{Readout Accuracy across Layers and Sampling Steps}
\label{app:readout-sites}

Section~\ref{sec:representation-advantage-sites} compares the objectives
at a common site. We fixed the final block at call 49 before comparing
training budgets and configurations. To test how the result depends on
this choice, we also measure calls 0 and 99 and repeat all three
measurements at an intermediate block. The intermediate and final
blocks are 3 and 7 (9.9M), 6 and 13 (156M), and 2 and 4 (U-Net), indexed
from zero. Each model follows its own sampling trajectory. Thus, the
sampling stages match while the noisy videos can differ. In the EMA
analyses labeled validation-selected, each model and target uses the
site with lowest validation error across eight blocks and 100 calls.

\begin{figure}[p]
  \centering
  \includegraphics[width=\textwidth]{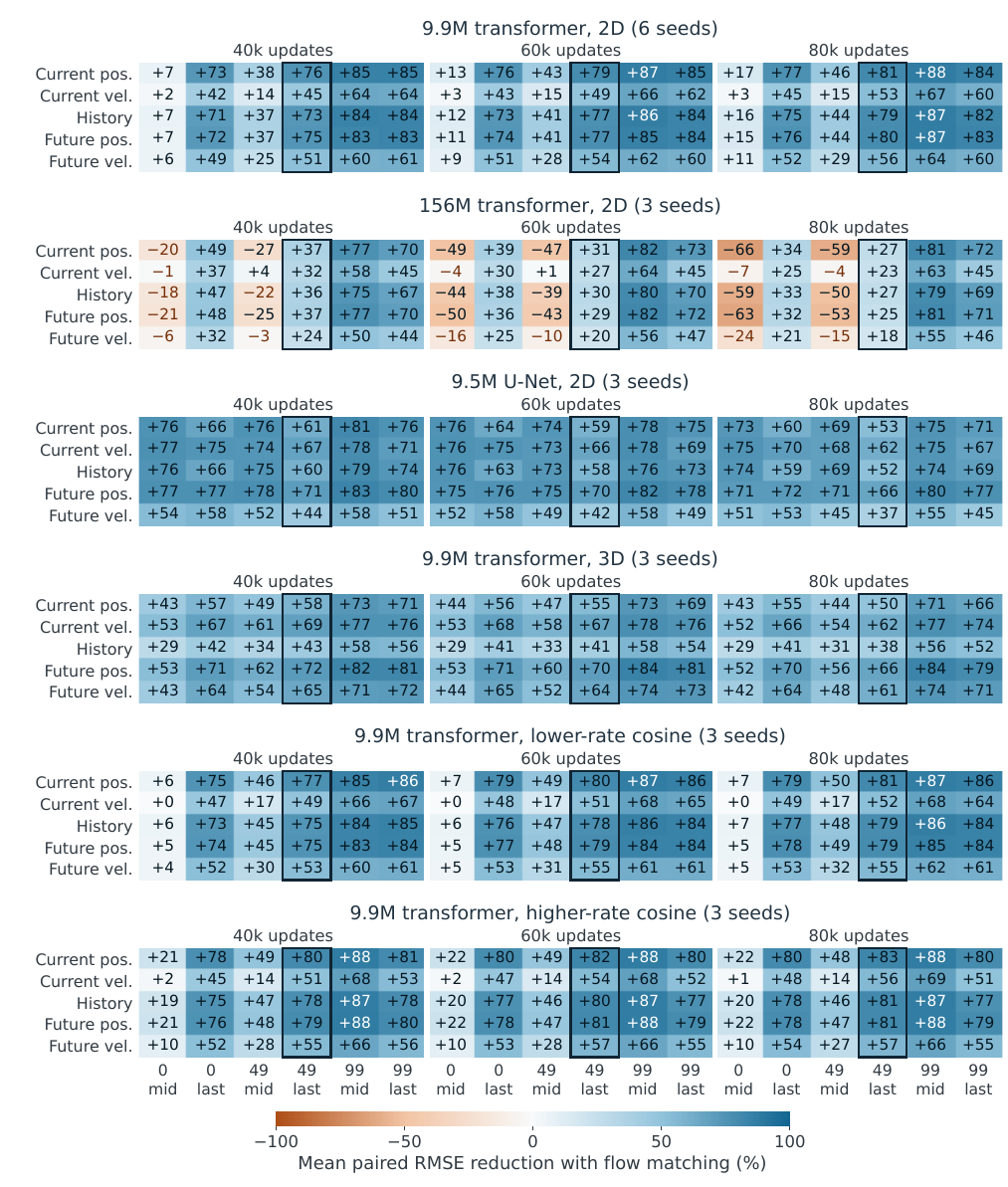}
  \caption{Linear readout profiles across all training budgets. Each
  group of six columns shows sampling calls 0, 49, and 99 at the middle
  and last hidden blocks. Outlines mark the main reporting site. Values
  are mean paired RMSE reductions in percent, rounded to whole percentage
  points. Positive values favor flow matching. Current state refers to
the last observed frame, and history to earlier observed positions.}
  \label{fig:readout-sites-linear-all}
  \label{fig:readout-sites-linear-40k}
  \label{fig:readout-sites-linear-60k}
  \label{fig:readout-sites-linear-80k}
\end{figure}

\begin{figure}[p]
  \centering
  \includegraphics[width=\textwidth]{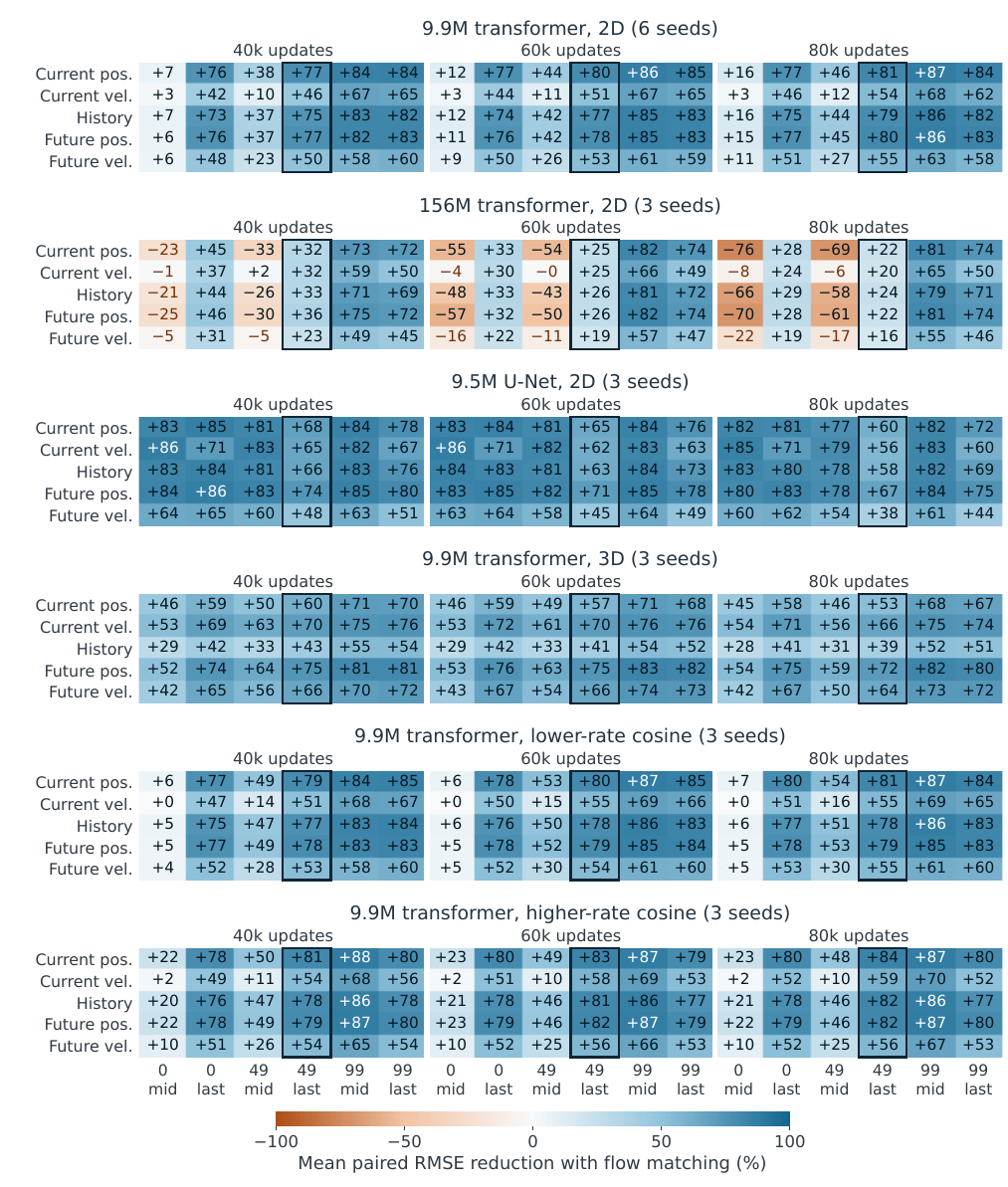}
  \caption{Nonlinear kernel-ridge profiles across all training budgets.
  Sites, targets, paired-seed aggregation, and color scale match
  Figure~\ref{fig:readout-sites-linear-all}. The reader uses training-fitted
  PCA and an RBF kernel (Appendix~\ref{app:nonlinear-readouts}).}
  \label{fig:readout-sites-nonlinear-all}
  \label{fig:readout-sites-nonlinear-40k}
  \label{fig:readout-sites-nonlinear-60k}
  \label{fig:readout-sites-nonlinear-80k}
\end{figure}

For each seed pair we compute the reduction in readout error as
$100(1-\mathrm{RMSE}_{\mathrm{flow}}/\mathrm{RMSE}_{\mathrm{noise}})$.
Figures~\ref{fig:readout-sites-linear-all}
and~\ref{fig:readout-sites-nonlinear-all} average these reductions over
paired seeds on 192 held-out scenes. Positive values favor flow matching.

In the 9.9M settings, 3D environment and U-Net, both reader families
favor flow matching across all six sites. The 156M transformer reveals
a difference across depth. At its intermediate block, noise prediction
has lower mean error at call 0 and for most readouts at call 49. By the
final block, flow matching has lower error at all three sampling stages.
This change in ranking is visible with both readers.

\FloatBarrier
\section{Generation and Trajectory Evaluation Details}
\label{app:generation-details}

\subsection{Sampling Protocol}
\label{app:sampling-protocol}

We match noise levels and sampling budgets across objectives
\citep{ma2024sitexploringflowdiffusionbased,esser2024scalingrectifiedflowtransformers}.
For each scene, the future video is initialized with a standard Gaussian
draw, shared between the two objectives and across the compared training
budgets. The five observed frames remain fixed conditioning throughout
sampling, and no additional random noise is injected during integration.
We use 101 grid points, defining 100 Euler updates, equally spaced in
$\lambda(s)=\log(\alpha_s^2/\sigma_s^2)$ between $s_0=1$ and
$s_{100}=10^{-3}$. Thus,
\begin{equation}
 \lambda(s_i)=\lambda(1)+\frac{i}{100}
 \bigl[\lambda(10^{-3})-\lambda(1)\bigr],
 \qquad i=0,\ldots,100.
\end{equation}
The coefficients are those defined in Section~\ref{sec:training-objectives}.
Noise-prediction diffusion uses native time $\tau_i=s_i$, while linear
flow matching uses $\tau_i=t(s_i)$ from
Equation~\ref{eq:snr-alignment}. Each formulation therefore retains its
own native-time step sizes. With $z_i$ denoting the evolving future video,
the update is
\begin{equation}
 z_{i+1}=z_i+(\tau_{i+1}-\tau_i)\,
 v_\theta(z_i,s_i,c),\qquad i=0,\ldots,99.
\end{equation}
For linear flow matching, $v_\theta=u_\theta$ is the predicted velocity.
For noise-prediction diffusion, the corresponding probability-flow ODE
velocity \citep{song2021scorebasedgenerativemodelingstochastic} is
$v_\theta=(\alpha'_s/\alpha_s)z+
(\sigma'_s-\alpha'_s\sigma_s/\alpha_s)\epsilon_\theta$,
where primes denote derivatives with respect to $s$.

After the 100 updates, one additional model evaluation at $s_*=10^{-3}$
produces the terminal clean-video estimate. Writing $z_*=z_{100}$ and
$t_*=t(s_*)$, the two output conversions are
\begin{equation}
 \widehat{x}_{\mathrm{noise}}
 =\frac{z_*-\sigma_{s_*}\epsilon_\theta(z_*,s_*,c)}{\alpha_{s_*}},
 \qquad
 \widehat{x}_{\mathrm{flow}}
 =z_*-t_*u_\theta(z_*,s_*,c).
\end{equation}
Both objectives thus use 101 model evaluations for 100 Euler updates.
We copy the observed prefix into the clip and score the sixteen generated frames.

\subsection{Object-Template Tracking and Error Aggregation}
\label{app:object-template-tracker}

The tracker is fixed and uses the scene's two known object colors. For
each frame, it maps generated RGB values back from $[-1,1]$ to $[0,1]$
without clipping, then uses the pseudoinverse of the $3\times2$ color
matrix to obtain separate object-occupancy images. Negative occupancies
are set to zero. Each image is convolved with an antialiased disk
template of radius two pixels (0.25 m), supported on a $7\times7$ grid
with zero padding. The template value at pixel offset $(i,j)$ is
$\operatorname{clip}(2-\sqrt{i^2+j^2}+0.5,0,1)$. The highest-scoring
pixel center supplies the object's position. Ties take the first pixel
in raster order. A frame with exactly zero occupancy receives the field
center. No scene is discarded because tracking or generation is poor.

Position RMSE averages squared coordinate errors over future frames,
objects, and scenes before taking the square root. Velocity uses
$16(\widehat p_{f+1}-\widehat p_f)$ for consecutive generated frames,
compared with the same finite difference of ground-truth positions.
The observed-to-generated boundary is excluded. We compute one RMSE per
trained model and average across seeds. Tracking the ground-truth renders
calibrates localization error on clean images. For the 192 ordinary
2D scenes the reference RMSE is 0.03614\,m for position and
0.81489\,m/s for velocity.
Appendix~\ref{app:generation-robustness} tests the comparison with a
second estimator and tracker-independent image measurements.

\FloatBarrier
\section{Representation Accuracy Across Scenes and Models}
\label{app:representation-advantage}

\subsection{Transfer to New Motions, Appearances and Layouts}

Section~\ref{sec:physical-scene-information} compares the two objectives
on held-out scenes drawn from the training distribution. To test which
changes in the scene affect the comparison, we keep the readers fitted
on the original distribution and vary motion, appearance or starting
layout separately (Appendix~\ref{app:physical-environments}).

\begin{figure}[!htbp]
\centering
\includegraphics[width=\linewidth]{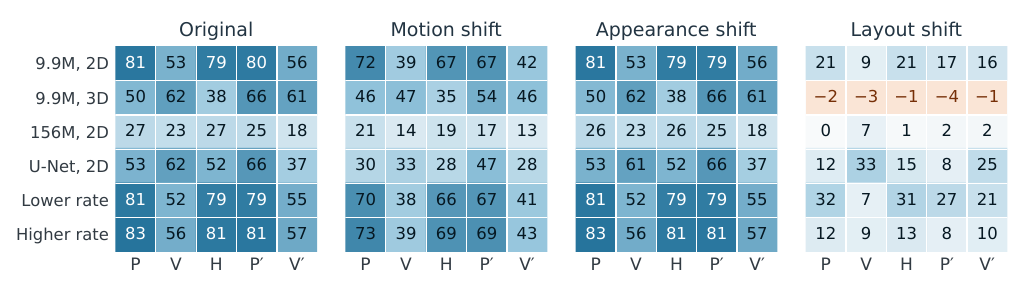}
\caption{\textbf{Transfer of physical readouts at 80k updates.}
Each cell shows the mean paired reduction in linear readout RMSE (\%),
rounded to the nearest percentage point. Blue favors flow matching and
orange favors noise prediction. Columns give current position (P),
current velocity (V), earlier positions (H), future position (P$'$)
and future velocity (V$'$). The cosine schedules use the 9.9M 2D transformer.}
\label{fig:scene-shift-readouts}
\end{figure}

The advantage persists under changes in motion and appearance. At
the final block and sampling call 49, both reader families recover all
five quantities more accurately under flow matching in every seed pair
at 40k, 60k and 80k updates. The same ordering holds on ordinary scenes.
Moving the objects to unfamiliar starting locations has a different
effect (Figure~\ref{fig:scene-shift-readouts}). At 80k the mean
current-position advantage falls from 50.1\% to $-1.5$\% in 3D and
from 26.8\% to less than 0.1\% in the 156M transformer. The U-Net
retains an 11.6\% advantage. These changes measure how well each
representation and its fitted reader transfer together.

\paragraph{World coordinates.}
The 3D simulator also lets us evaluate predictions before image
projection. On ordinary scenes at 80k, the linear reader's future
position RMSE falls from 0.2600 to 0.0885\,m and velocity RMSE from
0.3509 to 0.1350\,m/s under flow matching. The mean paired reductions
of 65.3\% and 60.9\% closely track the corresponding image-plane
reductions of 66.3\% and 61.1\%.

\begin{table}[!htbp]
\centering\small
\caption{Linear readout RMSE for the 9.9M transformer at 80k on ordinary
scenes. Each cell gives noise prediction / flow matching. Position and
history are in meters and velocity in m/s. The reference uses six pairs
and each variation uses three.}
\label{tab:representation-advantage}
\begin{tabular}{@{}lrrr@{}}
\toprule
Setting & Current position & Current velocity & History\\
\midrule
2D, constant $10^{-4}$ & 1.236 / 0.235 & 0.663 / 0.310 & 1.264 / 0.266\\
3D, constant $10^{-4}$ & 0.116 / 0.057 & 0.327 / 0.121 & 0.091 / 0.057\\
2D, cosine from $10^{-4}$ & 1.237 / 0.236 & 0.664 / 0.318 & 1.265 / 0.270\\
2D, cosine from $3\times10^{-4}$ & 1.236 / 0.213 & 0.664 / 0.295 & 1.264 / 0.242\\
\bottomrule
\end{tabular}
\end{table}

\subsection{Readout Errors by Training Seed}
\label{app:representation-advantage-seeds}

Table~\ref{tab:representation-advantage} complements
Table~\ref{tab:representation-advantage-architectures} with the environment
and learning-rate comparisons. Table~\ref{tab:readout-seeds-all} gives
all paired linear readouts at the fixed site. We use direct weights
and 192 held-out scenes per test condition. Each seed identifies one
matched training pair measured repeatedly across targets and budgets.
We compute relative reductions within pairs as in
Appendix~\ref{app:readout-sites}.
\FloatBarrier
{\small
\setlength{\tabcolsep}{4pt}
\setlength{\LTcapwidth}{\textwidth}
\begin{longtable}{rrccccc}
\caption{Linear ridge readouts at the final block and sampling call 49. Entries are noise-prediction / flow-matching RMSEs for each paired seed. Position and history are in meters; velocity is in meters per second. All three budgets and all configurations are retained.}\label{tab:readout-seeds-all}\label{tab:readout-seeds-anchor}\label{tab:readout-seeds-rigid3d}\label{tab:readout-seeds-scale156}\label{tab:readout-seeds-unet}\label{tab:readout-seeds-recipe-cosine-low}\label{tab:readout-seeds-recipe-cosine-high} \\
\toprule
Updates & Seed & Current position & Current velocity & History & Future position & Future velocity \\
\midrule
\endfirsthead
\multicolumn{7}{l}{\textit{Table \thetable{} continued}} \\
\toprule
Updates & Seed & Current position & Current velocity & History & Future position & Future velocity \\
\midrule
\endhead
\midrule
\multicolumn{7}{r}{\textit{Continued on next page}} \\
\endfoot
\bottomrule
\endlastfoot
\multicolumn{7}{l}{\textit{9.9M transformer, 2D, constant rate}} \\*
40k & 101 & 1.2399 / 0.2908 & 0.6627 / 0.3782 & 1.2671 / 0.3313 & 1.0939 / 0.2673 & 0.9556 / 0.4731 \\
 & 202 & 1.2388 / 0.2743 & 0.6641 / 0.3359 & 1.2663 / 0.3032 & 1.0948 / 0.2713 & 0.9562 / 0.4451 \\
 & 303 & 1.2364 / 0.3098 & 0.6634 / 0.3754 & 1.2638 / 0.3495 & 1.0936 / 0.2835 & 0.9541 / 0.4677 \\
 & 404 & 1.2391 / 0.2662 & 0.6625 / 0.3345 & 1.2663 / 0.2998 & 1.0956 / 0.2460 & 0.9552 / 0.4498 \\
 & 505 & 1.2370 / 0.3262 & 0.6634 / 0.3892 & 1.2644 / 0.3646 & 1.0934 / 0.3018 & 0.9550 / 0.4859 \\
 & 606 & 1.2357 / 0.3304 & 0.6621 / 0.3835 & 1.2629 / 0.3692 & 1.0927 / 0.3020 & 0.9533 / 0.4783 \\
\midrule
60k & 101 & 1.2366 / 0.2493 & 0.6631 / 0.3411 & 1.2657 / 0.2868 & 1.0937 / 0.2308 & 0.9551 / 0.4415 \\
 & 202 & 1.2381 / 0.2331 & 0.6635 / 0.3002 & 1.2656 / 0.2552 & 1.0940 / 0.2426 & 0.9562 / 0.4034 \\
 & 303 & 1.2364 / 0.2786 & 0.6634 / 0.3712 & 1.2637 / 0.3216 & 1.0935 / 0.2579 & 0.9541 / 0.4571 \\
 & 404 & 1.2379 / 0.2701 & 0.6630 / 0.3447 & 1.2653 / 0.3066 & 1.0946 / 0.2461 & 0.9552 / 0.4471 \\
 & 505 & 1.2364 / 0.2361 & 0.6632 / 0.3175 & 1.2638 / 0.2661 & 1.0935 / 0.2368 & 0.9550 / 0.4275 \\
 & 606 & 1.2342 / 0.2740 & 0.6621 / 0.3437 & 1.2616 / 0.3084 & 1.0911 / 0.2621 & 0.9531 / 0.4441 \\
\midrule
80k & 101 & 1.2380 / 0.2058 & 0.6626 / 0.2755 & 1.2653 / 0.2339 & 1.0936 / 0.1878 & 0.9551 / 0.3974 \\
 & 202 & 1.2369 / 0.2243 & 0.6635 / 0.2811 & 1.2644 / 0.2416 & 1.0930 / 0.2359 & 0.9558 / 0.3930 \\
 & 303 & 1.2364 / 0.2751 & 0.6632 / 0.3667 & 1.2638 / 0.3194 & 1.0935 / 0.2494 & 0.9540 / 0.4481 \\
 & 404 & 1.2367 / 0.2537 & 0.6629 / 0.3312 & 1.2640 / 0.2894 & 1.0933 / 0.2299 & 0.9549 / 0.4335 \\
 & 505 & 1.2364 / 0.2099 & 0.6627 / 0.2943 & 1.2638 / 0.2400 & 1.0936 / 0.2029 & 0.9541 / 0.4070 \\
 & 606 & 1.2323 / 0.2423 & 0.6628 / 0.3138 & 1.2598 / 0.2731 & 1.0896 / 0.2367 & 0.9527 / 0.4226 \\
\midrule
\multicolumn{7}{l}{\textit{9.9M transformer, 3D, constant rate}} \\*
40k & 101 & 0.1364 / 0.0587 & 0.3878 / 0.1176 & 0.1003 / 0.0584 & 0.3712 / 0.1004 & 0.4837 / 0.1615 \\
 & 202 & 0.1364 / 0.0526 & 0.3863 / 0.1118 & 0.1002 / 0.0523 & 0.3712 / 0.1007 & 0.4832 / 0.1748 \\
 & 303 & 0.1363 / 0.0606 & 0.3878 / 0.1351 & 0.1001 / 0.0598 & 0.3714 / 0.1119 & 0.4828 / 0.1756 \\
\midrule
60k & 101 & 0.1364 / 0.0606 & 0.3878 / 0.1223 & 0.1004 / 0.0590 & 0.3714 / 0.1062 & 0.4838 / 0.1619 \\
 & 202 & 0.1154 / 0.0523 & 0.3281 / 0.1109 & 0.0908 / 0.0524 & 0.3098 / 0.0939 & 0.4211 / 0.1578 \\
 & 303 & 0.1292 / 0.0604 & 0.3632 / 0.1276 & 0.0970 / 0.0595 & 0.3438 / 0.1063 & 0.4538 / 0.1633 \\
\midrule
80k & 101 & 0.1365 / 0.0608 & 0.3878 / 0.1239 & 0.1002 / 0.0589 & 0.3714 / 0.1080 & 0.4842 / 0.1625 \\
 & 202 & 0.0922 / 0.0506 & 0.2504 / 0.1093 & 0.0809 / 0.0515 & 0.2372 / 0.0909 & 0.3505 / 0.1565 \\
 & 303 & 0.1206 / 0.0606 & 0.3426 / 0.1299 & 0.0931 / 0.0594 & 0.3220 / 0.1087 & 0.4320 / 0.1664 \\
\midrule
\multicolumn{7}{l}{\textit{156M transformer, 2D, constant rate}} \\*
40k & 101 & 0.4589 / 0.2595 & 0.5509 / 0.3520 & 0.5095 / 0.2963 & 0.4366 / 0.2504 & 0.6072 / 0.4410 \\
 & 202 & 0.4665 / 0.2517 & 0.4942 / 0.3268 & 0.5121 / 0.2841 & 0.4250 / 0.2355 & 0.5808 / 0.4199 \\
 & 303 & 0.3744 / 0.2968 & 0.5014 / 0.3705 & 0.4272 / 0.3375 & 0.3564 / 0.2685 & 0.5657 / 0.4638 \\
\midrule
60k & 101 & 0.3854 / 0.2465 & 0.4769 / 0.3468 & 0.4373 / 0.2842 & 0.3454 / 0.2373 & 0.5472 / 0.4357 \\
 & 202 & 0.4007 / 0.2539 & 0.4920 / 0.3411 & 0.4502 / 0.2903 & 0.3753 / 0.2347 & 0.5640 / 0.4264 \\
 & 303 & 0.3580 / 0.2894 & 0.4825 / 0.3769 & 0.4159 / 0.3326 & 0.3199 / 0.2610 & 0.5432 / 0.4635 \\
\midrule
80k & 101 & 0.3592 / 0.2387 & 0.4532 / 0.3501 & 0.4096 / 0.2782 & 0.3220 / 0.2304 & 0.5287 / 0.4322 \\
 & 202 & 0.3700 / 0.2574 & 0.4939 / 0.3491 & 0.4237 / 0.2956 & 0.3468 / 0.2364 & 0.5587 / 0.4275 \\
 & 303 & 0.3421 / 0.2862 & 0.4561 / 0.3750 & 0.3986 / 0.3298 & 0.3031 / 0.2574 & 0.5195 / 0.4612 \\
\midrule
\multicolumn{7}{l}{\textit{9.5M U-Net, 2D, constant rate}} \\*
40k & 101 & 0.3962 / 0.1392 & 0.4892 / 0.1744 & 0.4291 / 0.1562 & 0.4218 / 0.1203 & 0.6156 / 0.3433 \\
 & 202 & 0.4059 / 0.1262 & 0.5877 / 0.1519 & 0.4354 / 0.1420 & 0.4704 / 0.1062 & 0.6661 / 0.3306 \\
 & 303 & 0.2640 / 0.1305 & 0.4200 / 0.1527 & 0.2898 / 0.1461 & 0.3092 / 0.1124 & 0.5462 / 0.3343 \\
\midrule
60k & 101 & 0.2692 / 0.1430 & 0.4292 / 0.1821 & 0.3030 / 0.1614 & 0.3133 / 0.1266 & 0.5373 / 0.3532 \\
 & 202 & 0.3156 / 0.1282 & 0.5021 / 0.1546 & 0.3421 / 0.1442 & 0.3859 / 0.1048 & 0.6186 / 0.3271 \\
 & 303 & 0.4240 / 0.1261 & 0.4842 / 0.1453 & 0.4510 / 0.1424 & 0.4368 / 0.1021 & 0.6101 / 0.3324 \\
\midrule
80k & 101 & 0.3079 / 0.1403 & 0.4070 / 0.1661 & 0.3409 / 0.1581 & 0.3189 / 0.1183 & 0.5417 / 0.3497 \\
 & 202 & 0.2650 / 0.1321 & 0.4306 / 0.1549 & 0.3002 / 0.1498 & 0.3120 / 0.1023 & 0.5523 / 0.3293 \\
 & 303 & 0.2725 / 0.1262 & 0.3898 / 0.1488 & 0.2938 / 0.1433 & 0.3055 / 0.0999 & 0.5205 / 0.3331 \\
\midrule
\multicolumn{7}{l}{\textit{9.9M transformer, 2D, cosine from $10^{-4}$}} \\*
40k & 101 & 1.2365 / 0.2808 & 0.6635 / 0.3377 & 1.2639 / 0.3150 & 1.0937 / 0.2591 & 0.9553 / 0.4477 \\
 & 202 & 1.2382 / 0.2604 & 0.6635 / 0.3025 & 1.2656 / 0.2858 & 1.0947 / 0.2518 & 0.9548 / 0.4213 \\
 & 303 & 1.2363 / 0.3197 & 0.6629 / 0.3806 & 1.2637 / 0.3561 & 1.0935 / 0.2975 & 0.9537 / 0.4813 \\
\midrule
60k & 101 & 1.2376 / 0.2439 & 0.6639 / 0.3186 & 1.2651 / 0.2780 & 1.0936 / 0.2292 & 0.9556 / 0.4308 \\
 & 202 & 1.2382 / 0.2124 & 0.6634 / 0.2828 & 1.2656 / 0.2375 & 1.0936 / 0.2158 & 0.9552 / 0.4049 \\
 & 303 & 1.2365 / 0.2811 & 0.6631 / 0.3694 & 1.2640 / 0.3229 & 1.0934 / 0.2594 & 0.9543 / 0.4673 \\
\midrule
80k & 101 & 1.2375 / 0.2395 & 0.6638 / 0.3200 & 1.2650 / 0.2745 & 1.0935 / 0.2264 & 0.9559 / 0.4295 \\
 & 202 & 1.2375 / 0.1984 & 0.6635 / 0.2706 & 1.2650 / 0.2226 & 1.0935 / 0.2035 & 0.9548 / 0.3972 \\
 & 303 & 1.2367 / 0.2716 & 0.6634 / 0.3640 & 1.2642 / 0.3138 & 1.0928 / 0.2494 & 0.9548 / 0.4631 \\
\midrule
\multicolumn{7}{l}{\textit{9.9M transformer, 2D, cosine from $3\times10^{-4}$}} \\*
40k & 101 & 1.2365 / 0.2416 & 0.6604 / 0.3027 & 1.2639 / 0.2730 & 1.0937 / 0.2189 & 0.9522 / 0.4098 \\
 & 202 & 1.2397 / 0.2481 & 0.6640 / 0.3388 & 1.2673 / 0.2820 & 1.0957 / 0.2347 & 0.9562 / 0.4441 \\
 & 303 & 1.2345 / 0.2384 & 0.6619 / 0.3370 & 1.2621 / 0.2723 & 1.0931 / 0.2361 & 0.9536 / 0.4441 \\
\midrule
60k & 101 & 1.2384 / 0.2164 & 0.6606 / 0.2851 & 1.2657 / 0.2465 & 1.0956 / 0.1972 & 0.9525 / 0.3918 \\
 & 202 & 1.2390 / 0.2249 & 0.6674 / 0.3070 & 1.2670 / 0.2542 & 1.0937 / 0.2174 & 0.9600 / 0.4222 \\
 & 303 & 1.2357 / 0.2154 & 0.6607 / 0.3132 & 1.2634 / 0.2475 & 1.0932 / 0.2173 & 0.9556 / 0.4268 \\
\midrule
80k & 101 & 1.2370 / 0.2111 & 0.6606 / 0.2802 & 1.2641 / 0.2406 & 1.0945 / 0.1920 & 0.9526 / 0.3867 \\
 & 202 & 1.2366 / 0.2180 & 0.6679 / 0.2986 & 1.2668 / 0.2460 & 1.0935 / 0.2123 & 0.9603 / 0.4137 \\
 & 303 & 1.2336 / 0.2087 & 0.6640 / 0.3073 & 1.2610 / 0.2404 & 1.0912 / 0.2131 & 0.9487 / 0.4247 \\
\end{longtable}
}

\FloatBarrier
\section{What the Scene Representations Support}
\label{app:representation-characterization}

\subsection{Nonlinear Readout Comparison}
\label{app:nonlinear-readouts}

Section~\ref{sec:reader-robustness} tests whether the ranking depends on
a linear readout. We change only the reader, keeping the direct weights,
activations, targets and splits fixed. After training-set standardization,
PCA retains up to 128 components, capped at the training rank. We select
a ridge penalty from $10^{-6},10^{-5},\ldots,10^4$ and a Gaussian kernel
bandwidth multiplier from $0.25,1,4$ relative to the median positive
squared distance between training features, using the validation scenes.

At the final block and call 49, the nonlinear reader recovers all five
quantities more accurately under flow matching in every seed pair at all
three budgets (Table~\ref{tab:nonlinear-seeds-all}). The variation across
depth closely follows the linear profiles
(Figure~\ref{fig:readout-sites-nonlinear-all}).

{\small
\setlength{\tabcolsep}{4pt}
\setlength{\LTcapwidth}{\textwidth}
\begin{longtable}{rrccccc}
\caption{Nonlinear kernel ridge readouts at the final block and sampling call 49. Entries are noise-prediction / flow-matching RMSEs for each paired seed. Position and history are in meters; velocity is in meters per second. All three budgets and all configurations are retained.}\label{tab:nonlinear-seeds-all}\label{tab:nonlinear-seeds-anchor}\label{tab:nonlinear-seeds-rigid3d}\label{tab:nonlinear-seeds-scale156}\label{tab:nonlinear-seeds-unet}\label{tab:nonlinear-seeds-recipe-cosine-low}\label{tab:nonlinear-seeds-recipe-cosine-high} \\
\toprule
Updates & Seed & Current position & Current velocity & History & Future position & Future velocity \\
\midrule
\endfirsthead
\multicolumn{7}{l}{\textit{Table \thetable{} continued}} \\
\toprule
Updates & Seed & Current position & Current velocity & History & Future position & Future velocity \\
\midrule
\endhead
\midrule
\multicolumn{7}{r}{\textit{Continued on next page}} \\
\endfoot
\bottomrule
\endlastfoot
\multicolumn{7}{l}{\textit{9.9M transformer, 2D, constant rate}} \\*
40k & 101 & 1.2388 / 0.2710 & 0.6596 / 0.3884 & 1.2659 / 0.3167 & 1.0955 / 0.2415 & 0.9533 / 0.4848 \\
 & 202 & 1.2431 / 0.2638 & 0.6608 / 0.3067 & 1.2703 / 0.2938 & 1.0978 / 0.2530 & 0.9570 / 0.4452 \\
 & 303 & 1.2366 / 0.2864 & 0.6596 / 0.3691 & 1.2639 / 0.3283 & 1.0937 / 0.2535 & 0.9522 / 0.4744 \\
 & 404 & 1.2432 / 0.2781 & 0.6600 / 0.3216 & 1.2703 / 0.3081 & 1.1000 / 0.2483 & 0.9545 / 0.4641 \\
 & 505 & 1.2388 / 0.2735 & 0.6605 / 0.3749 & 1.2660 / 0.3186 & 1.0938 / 0.2489 & 0.9531 / 0.4861 \\
 & 606 & 1.2383 / 0.3033 & 0.6594 / 0.3889 & 1.2651 / 0.3460 & 1.0937 / 0.2685 & 0.9537 / 0.4831 \\
\midrule
60k & 101 & 1.2369 / 0.2446 & 0.6599 / 0.3302 & 1.2641 / 0.2981 & 1.0941 / 0.2339 & 0.9534 / 0.4521 \\
 & 202 & 1.2401 / 0.2228 & 0.6605 / 0.2737 & 1.2673 / 0.2466 & 1.0959 / 0.2394 & 0.9584 / 0.4053 \\
 & 303 & 1.2362 / 0.2777 & 0.6595 / 0.3713 & 1.2635 / 0.3336 & 1.0933 / 0.2594 & 0.9521 / 0.4674 \\
 & 404 & 1.2452 / 0.2642 & 0.6603 / 0.3313 & 1.2722 / 0.3131 & 1.1011 / 0.2472 & 0.9550 / 0.4661 \\
 & 505 & 1.2367 / 0.2315 & 0.6602 / 0.2943 & 1.2640 / 0.2611 & 1.0937 / 0.2171 & 0.9551 / 0.4381 \\
 & 606 & 1.2345 / 0.2703 & 0.6601 / 0.3473 & 1.2616 / 0.3034 & 1.0914 / 0.2469 & 0.9528 / 0.4538 \\
\midrule
80k & 101 & 1.2367 / 0.1945 & 0.6598 / 0.2493 & 1.2638 / 0.2230 & 1.0938 / 0.1796 & 0.9531 / 0.4083 \\
 & 202 & 1.2372 / 0.2146 & 0.6609 / 0.2555 & 1.2648 / 0.2323 & 1.0939 / 0.2313 & 0.9549 / 0.3904 \\
 & 303 & 1.2364 / 0.2854 & 0.6594 / 0.3819 & 1.2637 / 0.3363 & 1.0935 / 0.2504 & 0.9521 / 0.4719 \\
 & 404 & 1.2377 / 0.2479 & 0.6603 / 0.3278 & 1.2648 / 0.2864 & 1.0948 / 0.2247 & 0.9542 / 0.4506 \\
 & 505 & 1.2360 / 0.2027 & 0.6600 / 0.2876 & 1.2633 / 0.2353 & 1.0929 / 0.1948 & 0.9525 / 0.4200 \\
 & 606 & 1.2305 / 0.2357 & 0.6599 / 0.3127 & 1.2581 / 0.2790 & 1.0874 / 0.2342 & 0.9523 / 0.4329 \\
\midrule
\multicolumn{7}{l}{\textit{9.9M transformer, 3D, constant rate}} \\*
40k & 101 & 0.1362 / 0.0564 & 0.3878 / 0.1107 & 0.1001 / 0.0589 & 0.3709 / 0.0852 & 0.4848 / 0.1551 \\
 & 202 & 0.1362 / 0.0492 & 0.3869 / 0.1093 & 0.1000 / 0.0513 & 0.3705 / 0.0998 & 0.4848 / 0.1739 \\
 & 303 & 0.1359 / 0.0577 & 0.3863 / 0.1250 & 0.1000 / 0.0609 & 0.3700 / 0.0981 & 0.4861 / 0.1700 \\
\midrule
60k & 101 & 0.1362 / 0.0576 & 0.3878 / 0.1049 & 0.1001 / 0.0593 & 0.3712 / 0.0867 & 0.4845 / 0.1501 \\
 & 202 & 0.1115 / 0.0477 & 0.3219 / 0.1026 & 0.0903 / 0.0510 & 0.3049 / 0.0839 & 0.4197 / 0.1548 \\
 & 303 & 0.1314 / 0.0578 & 0.3745 / 0.1123 & 0.0979 / 0.0599 & 0.3552 / 0.0885 & 0.4767 / 0.1561 \\
\midrule
80k & 101 & 0.1363 / 0.0571 & 0.3878 / 0.1054 & 0.1001 / 0.0583 & 0.3712 / 0.0890 & 0.4846 / 0.1493 \\
 & 202 & 0.0883 / 0.0462 & 0.2352 / 0.0999 & 0.0807 / 0.0502 & 0.2240 / 0.0783 & 0.3406 / 0.1503 \\
 & 303 & 0.1228 / 0.0565 & 0.3571 / 0.1130 & 0.0939 / 0.0587 & 0.3316 / 0.0881 & 0.4446 / 0.1524 \\
\midrule
\multicolumn{7}{l}{\textit{156M transformer, 2D, constant rate}} \\*
40k & 101 & 0.4193 / 0.2626 & 0.5658 / 0.3714 & 0.4816 / 0.3011 & 0.4042 / 0.2370 & 0.6234 / 0.4657 \\
 & 202 & 0.4307 / 0.2521 & 0.5003 / 0.3159 & 0.4860 / 0.2851 & 0.3958 / 0.2216 & 0.5862 / 0.4349 \\
 & 303 & 0.3382 / 0.2846 & 0.5181 / 0.3829 & 0.4010 / 0.3239 & 0.3196 / 0.2486 & 0.5870 / 0.4889 \\
\midrule
60k & 101 & 0.3543 / 0.2477 & 0.4821 / 0.3666 & 0.4157 / 0.3003 & 0.3232 / 0.2325 & 0.5556 / 0.4600 \\
 & 202 & 0.3735 / 0.2583 & 0.4994 / 0.3474 & 0.4342 / 0.2960 & 0.3523 / 0.2249 & 0.5895 / 0.4445 \\
 & 303 & 0.3429 / 0.2928 & 0.4965 / 0.3882 & 0.4128 / 0.3338 & 0.2977 / 0.2542 & 0.5694 / 0.4900 \\
\midrule
80k & 101 & 0.3281 / 0.2367 & 0.4475 / 0.3669 & 0.3866 / 0.2802 & 0.2939 / 0.2289 & 0.5362 / 0.4519 \\
 & 202 & 0.3466 / 0.2564 & 0.5024 / 0.3654 & 0.4108 / 0.2977 & 0.3231 / 0.2224 & 0.5837 / 0.4501 \\
 & 303 & 0.3337 / 0.2892 & 0.4705 / 0.4059 & 0.4004 / 0.3324 & 0.2826 / 0.2494 & 0.5411 / 0.4866 \\
\midrule
\multicolumn{7}{l}{\textit{9.5M U-Net, 2D, constant rate}} \\*
40k & 101 & 0.6248 / 0.1715 & 0.5643 / 0.2006 & 0.6434 / 0.1887 & 0.6356 / 0.1572 & 0.6696 / 0.3510 \\
 & 202 & 0.6619 / 0.1607 & 0.6438 / 0.1843 & 0.6984 / 0.1788 & 0.6608 / 0.1370 & 0.7569 / 0.3318 \\
 & 303 & 0.4198 / 0.1811 & 0.4871 / 0.1944 & 0.4352 / 0.1994 & 0.4745 / 0.1560 & 0.5868 / 0.3519 \\
\midrule
60k & 101 & 0.3764 / 0.1819 & 0.4471 / 0.2145 & 0.3965 / 0.2009 & 0.4136 / 0.1678 & 0.5594 / 0.3595 \\
 & 202 & 0.5468 / 0.1555 & 0.6293 / 0.1849 & 0.5814 / 0.1735 & 0.5956 / 0.1358 & 0.7031 / 0.3333 \\
 & 303 & 0.6111 / 0.1738 & 0.5234 / 0.1982 & 0.6237 / 0.1937 & 0.6164 / 0.1541 & 0.6556 / 0.3529 \\
\midrule
80k & 101 & 0.4189 / 0.1823 & 0.4686 / 0.2228 & 0.4400 / 0.2050 & 0.4417 / 0.1655 & 0.5688 / 0.3666 \\
 & 202 & 0.4652 / 0.1565 & 0.5574 / 0.2040 & 0.4978 / 0.1766 & 0.4933 / 0.1397 & 0.6237 / 0.3428 \\
 & 303 & 0.4298 / 0.1785 & 0.4217 / 0.2025 & 0.4422 / 0.1987 & 0.4462 / 0.1496 & 0.5396 / 0.3523 \\
\midrule
\multicolumn{7}{l}{\textit{9.9M transformer, 2D, cosine from $10^{-4}$}} \\*
40k & 101 & 1.2380 / 0.2750 & 0.6602 / 0.3387 & 1.2652 / 0.3067 & 1.0950 / 0.2481 & 0.9534 / 0.4514 \\
 & 202 & 1.2411 / 0.2283 & 0.6603 / 0.2876 & 1.2683 / 0.2546 & 1.0971 / 0.2166 & 0.9531 / 0.4211 \\
 & 303 & 1.2374 / 0.2744 & 0.6598 / 0.3435 & 1.2660 / 0.3139 & 1.0945 / 0.2509 & 0.9532 / 0.4769 \\
\midrule
60k & 101 & 1.2383 / 0.2583 & 0.6632 / 0.3066 & 1.2655 / 0.2876 & 1.0949 / 0.2326 & 0.9554 / 0.4345 \\
 & 202 & 1.2400 / 0.2079 & 0.6627 / 0.2601 & 1.2674 / 0.2398 & 1.0958 / 0.2048 & 0.9526 / 0.4089 \\
 & 303 & 1.2381 / 0.2819 & 0.6602 / 0.3298 & 1.2655 / 0.3208 & 1.0942 / 0.2510 & 0.9528 / 0.4648 \\
\midrule
80k & 101 & 1.2379 / 0.2353 & 0.6635 / 0.3107 & 1.2652 / 0.2903 & 1.0943 / 0.2333 & 0.9559 / 0.4355 \\
 & 202 & 1.2392 / 0.1885 & 0.6604 / 0.2473 & 1.2667 / 0.2154 & 1.0952 / 0.1988 & 0.9524 / 0.4023 \\
 & 303 & 1.2384 / 0.2682 & 0.6604 / 0.3333 & 1.2658 / 0.3132 & 1.0941 / 0.2477 & 0.9582 / 0.4604 \\
\midrule
\multicolumn{7}{l}{\textit{9.9M transformer, 2D, cosine from $3\times10^{-4}$}} \\*
40k & 101 & 1.2365 / 0.2504 & 0.6602 / 0.2957 & 1.2639 / 0.2788 & 1.0937 / 0.2178 & 0.9522 / 0.4242 \\
 & 202 & 1.2441 / 0.2386 & 0.6603 / 0.3133 & 1.2714 / 0.2864 & 1.0995 / 0.2260 & 0.9553 / 0.4499 \\
 & 303 & 1.2402 / 0.2249 & 0.6606 / 0.3039 & 1.2674 / 0.2610 & 1.0929 / 0.2313 & 0.9556 / 0.4520 \\
\midrule
60k & 101 & 1.2365 / 0.2061 & 0.6644 / 0.2768 & 1.2639 / 0.2389 & 1.0938 / 0.1873 & 0.9534 / 0.4039 \\
 & 202 & 1.2413 / 0.2136 & 0.6647 / 0.2742 & 1.2696 / 0.2437 & 1.0952 / 0.2064 & 0.9633 / 0.4324 \\
 & 303 & 1.2370 / 0.2020 & 0.6602 / 0.2806 & 1.2644 / 0.2353 & 1.0928 / 0.2105 & 0.9528 / 0.4365 \\
\midrule
80k & 101 & 1.2380 / 0.2004 & 0.6608 / 0.2730 & 1.2653 / 0.2326 & 1.0946 / 0.1822 & 0.9525 / 0.3986 \\
 & 202 & 1.2386 / 0.2071 & 0.6624 / 0.2656 & 1.2665 / 0.2347 & 1.0936 / 0.2006 & 0.9550 / 0.4236 \\
 & 303 & 1.2365 / 0.1965 & 0.6641 / 0.2752 & 1.2639 / 0.2290 & 1.0937 / 0.2072 & 0.9522 / 0.4354 \\
\end{longtable}
}

\subsection{Sensitivity to Preprocessing and Reader Training Data}
\label{app:historical-reader-controls}

We vary feature scaling, dimensionality and the number of labeled scenes
available to the reader. These controls and the analyses below use the
six paired 40k EMA checkpoints of the 9.9M 2D transformer. For each
model and target we select the site, regularization and kernel bandwidth
on validation scenes. Readers receive only pooled activations.

Across all nine readers, flow matching yields lower future-position and
future-velocity error in each seed pair on ordinary scenes and under
motion and appearance shifts (Table~\ref{tab:historical-reader-controls}).
The mean advantage also holds at six shared sites, with more variation
across seeds at early sites. Increasing supervision from 48 to 384 scenes
improves flow-matching readouts and preserves the ranking
(Table~\ref{tab:historical-probe-supervision}). For each smaller sample
we average three nested-subset fits within each trained model.

\begin{table}[htbp]
\centering
\small
\caption{Supplementary reader controls on the earlier averaged-weight models. Mean RMSE over six paired training seeds, with 384 probe-training scenes.}
\label{tab:historical-reader-controls}
\begin{tabular}{lrrrr}
\toprule
 & \multicolumn{2}{c}{Future position (m)} & \multicolumn{2}{c}{Future velocity (m/s)} \\
\cmidrule(lr){2-3}\cmidrule(lr){4-5}
Reader & Noise prediction & Flow matching & Noise prediction & Flow matching \\
\midrule
Standardized linear & 1.0884 & 0.3930 & 0.9570 & 0.5482 \\
Global-scale linear & 1.0881 & 0.3732 & 0.9576 & 0.5282 \\
PCA 16 + linear & 1.0875 & 0.4417 & 0.9526 & 0.5851 \\
PCA 64 + linear & 1.0875 & 0.4099 & 0.9558 & 0.5586 \\
PCA 128 + linear & 1.0902 & 0.4040 & 0.9565 & 0.5540 \\
Full-feature RBF & 1.0885 & 0.3891 & 0.9506 & 0.5468 \\
PCA 16 + RBF & 1.0883 & 0.3086 & 0.9452 & 0.5305 \\
PCA 64 + RBF & 1.0879 & 0.3497 & 0.9489 & 0.5495 \\
PCA 128 + RBF & 1.0896 & 0.3688 & 0.9498 & 0.5439 \\
\bottomrule
\end{tabular}
\end{table}

\begin{table}[htbp]
\centering
\small
\caption{Supplementary probe-supervision control on the earlier averaged-weight models. Mean RMSE over six paired training seeds using standardized linear ridge.}
\label{tab:historical-probe-supervision}
\begin{tabular}{lrrrr}
\toprule
 & \multicolumn{2}{c}{Future position (m)} & \multicolumn{2}{c}{Future velocity (m/s)} \\
\cmidrule(lr){2-3}\cmidrule(lr){4-5}
Probe-training scenes & Noise prediction & Flow matching & Noise prediction & Flow matching \\
\midrule
48 & 1.0944 & 0.6253 & 0.9480 & 0.7124 \\
96 & 1.0915 & 0.5403 & 0.9523 & 0.6562 \\
192 & 1.0884 & 0.4575 & 0.9465 & 0.5977 \\
384 & 1.0884 & 0.3930 & 0.9570 & 0.5482 \\
\bottomrule
\end{tabular}
\end{table}

\subsection{Scene History: Feature Repair and Forecasting}
\label{app:scene-history}

We examine two ways in which the observed trajectory could support
state estimates. First, we restore the feature directions used to read
out that trajectory after disrupting an internal update. Second, we
predict future motion directly from the recovered trajectory. Both tests
use the five observed positions of each object, including the final
observation. The separate history score in
Appendix~\ref{app:representation-advantage} uses the four earlier positions.

\begin{figure}[htbp]
  \centering
  \includegraphics[width=\linewidth]{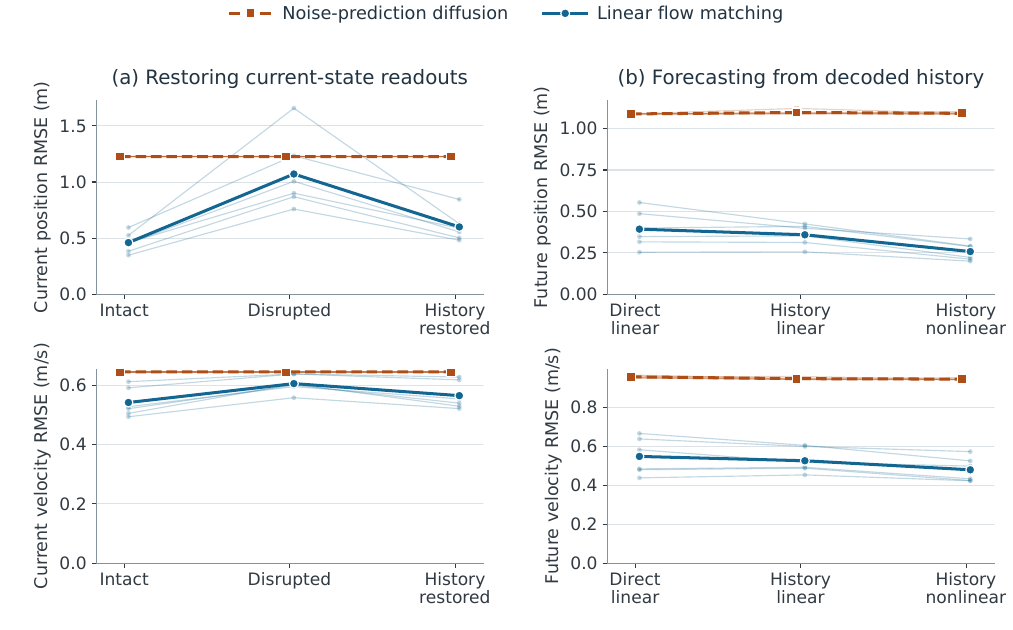}
\caption{\textbf{Recovering current and future state from scene history.}
  (a) Nonlinear readouts of current position and velocity before
  disruption, after disruption and after linear history repair.
  (b) Direct linear forecasts and two-stage forecasts using either linear
  or nonlinear readers at both stages. Thick lines show mean RMSE and
  thin lines show the six 40k EMA seeds.}
  \label{fig:history-reconstruction-repair}
\end{figure}

\subsubsection{Disruption and Restoration of History-Bearing Features}
\label{app:history-repair}

We zero one attention or MLP residual update at a time in blocks 4--7 at
call 49 and recompute the subsequent blocks. Frozen readers measure the
result at block 7. Each of the eight disruptions is paired with its
unedited forward pass at the same call in the model's own sampler.

For each of the three scene families we construct 16 development and
32 confirmation groups, each varying position and motion in a
$2\times2$ design with appearance controls. We evaluate both symmetric
base cases in each confirmation group, giving 192 scenes per model.

At the endpoint, we restore the component spanned by the frozen linear
history decoder. Let $z_{\mathrm{clean}}$ and $z_{\mathrm{damaged}}$
denote standardized pooled features and let the columns of $Q$ form an
orthonormal basis for the feature directions used by that decoder.
The repaired features are
\begin{equation}
z_{\mathrm{restored}} = z_{\mathrm{damaged}}
 + (z_{\mathrm{clean}}-z_{\mathrm{damaged}})QQ^{\top}.
\label{eq:history-feature-repair}
\end{equation}
The projection restores the linear trajectory readout by construction.
Because the trajectory includes the final position, a linear reader
fitted to that position with the same ridge penalty already lies in
the restored span. We therefore emphasize recovery for independently
fitted nonlinear readers
(Figure~\ref{fig:history-reconstruction-repair}a). We pool squared
errors across scenes and weight the eight disruptions equally before
taking the square root within each seed.

For flow matching, nonlinear current-position RMSE rises from 0.461
to 1.071\,m after disruption and falls to 0.600\,m after repair.
Restoring the history component removes 77.2\% of the induced position
error and 63.7\% of the velocity error. Recovery extends to future
position (78.1\%) and velocity (69.6\%). Linear current-state estimates
return to their intact values to numerical precision, with 99.3\%
and 90.4\% recovery for future position and velocity. We compute
\begin{equation}
\mathrm{error\ recovered}
=100\,\frac{\overline E_{\mathrm{damaged}}-
                  \overline E_{\mathrm{restored}}}
                 {\overline E_{\mathrm{damaged}}-
                  \overline E_{\mathrm{clean}}},
\label{eq:history-error-recovery}
\end{equation}
where $\overline E$ denotes mean RMSE over the six models.
Table~\ref{tab:history-repair-ridge} reports absolute errors for both
objectives. For noise prediction, nonlinear current-position error
changes by only 0.0001\,m on disruption, leaving little error to recover.
Tables~\ref{tab:history-repair-seeds-all}
and~\ref{tab:history-repair-branches-all} separate seeds and disruptions.
\FloatBarrier

\begin{table}[!htbp]
\centering\footnotesize
\setlength{\tabcolsep}{4pt}
\caption{Restoring the component used by the five-frame history decoder.
Each entry averages six model RMSEs across the eight disruptions on
confirmation scenes. The two history rows score all five frames and
the first four frames, respectively.}
\label{tab:history-repair-ridge}\label{tab:history-repair-rbf}
\begin{tabular}{@{}lrrrrrr@{}}
\toprule
 & \multicolumn{3}{c}{Noise prediction} & \multicolumn{3}{c}{Linear flow matching} \\
\cmidrule(lr){2-4}\cmidrule(lr){5-7}
Quantity & Intact & Disrupted & Restored & Intact & Disrupted & Restored \\
\midrule
\multicolumn{7}{l}{\emph{Linear readout}} \\
Current position (m) & 1.2272 & 1.2283 & 1.2272 & 0.5275 & 1.9803 & 0.5275 \\
Current velocity (m/s) & 0.6442 & 0.6446 & 0.6442 & 0.5350 & 0.9385 & 0.5350 \\
Observed history (m) & 1.2492 & 1.2502 & 1.2492 & 0.5637 & 2.0235 & 0.5637 \\
Earlier history (m) & 1.2547 & 1.2557 & 1.2547 & 0.5724 & 2.0338 & 0.5724 \\
Observed acceleration (m/s$^2$) & 1.0572 & 1.1040 & 1.1498 & 0.4549 & 1.2000 & 0.4549 \\
Future position (m) & 1.0750 & 1.0751 & 1.0750 & 0.4803 & 1.8014 & 0.4899 \\
Future velocity (m/s) & 0.9680 & 0.9936 & 0.9792 & 0.6320 & 1.3947 & 0.7054 \\
\midrule
\multicolumn{7}{l}{\emph{Nonlinear readout}} \\
Current position (m) & 1.2269 & 1.2270 & 1.2268 & 0.4606 & 1.0714 & 0.6001 \\
Current velocity (m/s) & 0.6447 & 0.6447 & 0.6447 & 0.5418 & 0.6055 & 0.5649 \\
Observed history (m) & 1.2491 & 1.2492 & 1.2491 & 0.5033 & 1.0955 & 0.6367 \\
Earlier history (m) & 1.2546 & 1.2547 & 1.2545 & 0.5134 & 1.1014 & 0.6455 \\
Observed acceleration (m/s$^2$) & 1.0504 & 1.0725 & 1.0547 & 0.3922 & 0.8068 & 0.5030 \\
Future position (m) & 1.0750 & 1.0750 & 1.0750 & 0.4286 & 0.9748 & 0.5480 \\
Future velocity (m/s) & 0.9655 & 0.9668 & 0.9658 & 0.6173 & 0.8333 & 0.6830 \\
\bottomrule
\end{tabular}
\end{table}

\begin{table}[!htbp]
\centering\footnotesize
\setlength{\tabcolsep}{3pt}
\caption{Repair errors by seed, pooling squared errors over eight disruptions. Each cell gives RMSE for intact / disrupted / restored features. Position is in meters and velocity in m/s.}
\label{tab:history-repair-seeds-all}\label{tab:history-repair-seeds-ridge}\label{tab:history-repair-seeds-rbf}
\begin{tabular}{@{}lcccc@{}}
\toprule
 & \multicolumn{2}{c}{Current state} & \multicolumn{2}{c}{Future state} \\
\cmidrule(lr){2-3}\cmidrule(lr){4-5}
Seed & Noise prediction & Flow matching & Noise prediction & Flow matching \\
\midrule
\multicolumn{5}{l}{\emph{Linear reader, position}} \\
101 & 1.2276 / 1.2282 / 1.2276 & 0.5831 / 1.6071 / 0.5831 & 1.0753 / 1.0757 / 1.0753 & 0.5343 / 1.5275 / 0.5360 \\
202 & 1.2272 / 1.2272 / 1.2272 & 0.5169 / 1.6104 / 0.5169 & 1.0752 / 1.0751 / 1.0752 & 0.4904 / 1.5692 / 0.4952 \\
303 & 1.2269 / 1.2270 / 1.2269 & 0.4575 / 1.5786 / 0.4575 & 1.0749 / 1.0749 / 1.0749 & 0.4135 / 1.0705 / 0.4394 \\
404 & 1.2275 / 1.2322 / 1.2275 & 0.3887 / 0.7242 / 0.3887 & 1.0750 / 1.0750 / 1.0750 & 0.3589 / 0.6597 / 0.3715 \\
505 & 1.2274 / 1.2287 / 1.2275 & 0.6982 / 5.5139 / 0.6982 & 1.0748 / 1.0749 / 1.0748 & 0.6305 / 5.2161 / 0.6387 \\
606 & 1.2268 / 1.2267 / 1.2268 & 0.5202 / 0.8474 / 0.5202 & 1.0749 / 1.0748 / 1.0749 & 0.4543 / 0.7656 / 0.4585 \\
\midrule
\multicolumn{5}{l}{\emph{Linear reader, velocity}} \\
101 & 0.6440 / 0.6451 / 0.6440 & 0.6060 / 0.6714 / 0.6060 & 0.9653 / 0.9667 / 0.9653 & 0.6930 / 0.9180 / 0.6997 \\
202 & 0.6441 / 0.6442 / 0.6441 & 0.5076 / 0.5955 / 0.5076 & 0.9726 / 0.9937 / 0.9870 & 0.6080 / 0.8102 / 0.6422 \\
303 & 0.6445 / 0.6446 / 0.6445 & 0.5229 / 1.5710 / 0.5229 & 0.9646 / 0.9659 / 0.9647 & 0.6007 / 2.0411 / 0.6984 \\
404 & 0.6441 / 0.6446 / 0.6442 & 0.4723 / 0.7208 / 0.4723 & 0.9730 / 1.0992 / 1.0258 & 0.5546 / 1.0017 / 0.7071 \\
505 & 0.6445 / 0.6448 / 0.6445 & 0.5898 / 1.4966 / 0.5898 & 0.9674 / 0.9705 / 0.9678 & 0.7232 / 2.8412 / 0.8544 \\
606 & 0.6442 / 0.6444 / 0.6442 & 0.5114 / 0.5760 / 0.5114 & 0.9649 / 0.9653 / 0.9649 & 0.6128 / 0.7562 / 0.6308 \\
\midrule
\multicolumn{5}{l}{\emph{Nonlinear reader, position}} \\
101 & 1.2271 / 1.2271 / 1.2271 & 0.5245 / 1.6583 / 0.6279 & 1.0750 / 1.0750 / 1.0750 & 0.4969 / 1.5557 / 0.5883 \\
202 & 1.2271 / 1.2271 / 1.2271 & 0.4521 / 1.0068 / 0.5555 & 1.0750 / 1.0750 / 1.0750 & 0.4440 / 0.9467 / 0.5254 \\
303 & 1.2270 / 1.2271 / 1.2271 & 0.3837 / 0.8690 / 0.5022 & 1.0750 / 1.0750 / 1.0750 & 0.3533 / 0.7555 / 0.4624 \\
404 & 1.2269 / 1.2274 / 1.2268 & 0.3484 / 0.7594 / 0.4815 & 1.0750 / 1.0750 / 1.0750 & 0.3208 / 0.6764 / 0.4305 \\
505 & 1.2269 / 1.2271 / 1.2269 & 0.5948 / 1.2344 / 0.8450 & 1.0750 / 1.0750 / 1.0750 & 0.5579 / 1.1052 / 0.7638 \\
606 & 1.2261 / 1.2263 / 1.2261 & 0.4601 / 0.9007 / 0.5883 & 1.0750 / 1.0750 / 1.0750 & 0.3989 / 0.8091 / 0.5177 \\
\midrule
\multicolumn{5}{l}{\emph{Nonlinear reader, velocity}} \\
101 & 0.6447 / 0.6447 / 0.6447 & 0.6120 / 0.6380 / 0.6276 & 0.9658 / 0.9658 / 0.9658 & 0.6802 / 0.9543 / 0.7155 \\
202 & 0.6447 / 0.6447 / 0.6447 & 0.4938 / 0.5579 / 0.5212 & 0.9652 / 0.9654 / 0.9653 & 0.5963 / 0.7632 / 0.6426 \\
303 & 0.6447 / 0.6447 / 0.6447 & 0.5210 / 0.6001 / 0.5396 & 0.9642 / 0.9651 / 0.9647 & 0.5880 / 0.8588 / 0.6610 \\
404 & 0.6447 / 0.6447 / 0.6447 & 0.5051 / 0.6039 / 0.5291 & 0.9658 / 0.9667 / 0.9661 & 0.5633 / 0.7834 / 0.6439 \\
505 & 0.6447 / 0.6447 / 0.6447 & 0.5913 / 0.6379 / 0.6180 & 0.9680 / 0.9729 / 0.9686 & 0.6892 / 0.9127 / 0.7827 \\
606 & 0.6447 / 0.6447 / 0.6447 & 0.5275 / 0.5953 / 0.5538 & 0.9642 / 0.9651 / 0.9646 & 0.5868 / 0.7274 / 0.6521 \\
\bottomrule
\end{tabular}
\end{table}

\begin{table}[!htbp]
\centering\footnotesize
\setlength{\tabcolsep}{3pt}
\caption{Mean repair errors across six seeds for each disruption. Each cell gives RMSE for intact / disrupted / restored features. Position is in meters and velocity in m/s.}
\label{tab:history-repair-branches-all}\label{tab:history-repair-branches-ridge}\label{tab:history-repair-branches-rbf}
\begin{tabular}{@{}lcccc@{}}
\toprule
 & \multicolumn{2}{c}{Current state} & \multicolumn{2}{c}{Future state} \\
\cmidrule(lr){2-3}\cmidrule(lr){4-5}
Update & Noise prediction & Flow matching & Noise prediction & Flow matching \\
\midrule
\multicolumn{5}{l}{\emph{Linear reader, position}} \\
Attention 4 & 1.2272 / 1.2294 / 1.2274 & 0.5275 / 0.6424 / 0.5275 & 1.0750 / 1.0750 / 1.0750 & 0.4803 / 0.5911 / 0.4816 \\
Attention 5 & 1.2272 / 1.2291 / 1.2272 & 0.5275 / 0.8317 / 0.5275 & 1.0750 / 1.0754 / 1.0750 & 0.4803 / 0.7523 / 0.4823 \\
Attention 6 & 1.2272 / 1.2280 / 1.2272 & 0.5275 / 1.2191 / 0.5275 & 1.0750 / 1.0751 / 1.0750 & 0.4803 / 1.1269 / 0.4834 \\
Attention 7 & 1.2272 / 1.2274 / 1.2272 & 0.5275 / 1.0570 / 0.5275 & 1.0750 / 1.0750 / 1.0750 & 0.4803 / 0.9592 / 0.4852 \\
MLP 4 & 1.2272 / 1.2278 / 1.2272 & 0.5275 / 0.6567 / 0.5275 & 1.0750 / 1.0749 / 1.0750 & 0.4803 / 0.5958 / 0.4811 \\
MLP 5 & 1.2272 / 1.2289 / 1.2272 & 0.5275 / 2.5320 / 0.5275 & 1.0750 / 1.0750 / 1.0750 & 0.4803 / 2.3507 / 0.4827 \\
MLP 6 & 1.2272 / 1.2280 / 1.2272 & 0.5275 / 0.7277 / 0.5275 & 1.0750 / 1.0750 / 1.0750 & 0.4803 / 0.6757 / 0.4805 \\
MLP 7 & 1.2272 / 1.2280 / 1.2272 & 0.5275 / 3.8033 / 0.5275 & 1.0750 / 1.0751 / 1.0750 & 0.4803 / 3.4397 / 0.5367 \\
\midrule
\multicolumn{5}{l}{\emph{Linear reader, velocity}} \\
Attention 4 & 0.6442 / 0.6452 / 0.6442 & 0.5350 / 0.5564 / 0.5350 & 0.9680 / 1.0496 / 0.9786 & 0.6320 / 0.6725 / 0.6349 \\
Attention 5 & 0.6442 / 0.6446 / 0.6443 & 0.5350 / 0.5815 / 0.5350 & 0.9680 / 0.9916 / 0.9915 & 0.6320 / 0.7586 / 0.6363 \\
Attention 6 & 0.6442 / 0.6450 / 0.6443 & 0.5350 / 0.6485 / 0.5350 & 0.9680 / 0.9830 / 0.9829 & 0.6320 / 0.8682 / 0.6448 \\
Attention 7 & 0.6442 / 0.6445 / 0.6442 & 0.5350 / 0.6369 / 0.5350 & 0.9680 / 0.9711 / 0.9720 & 0.6320 / 0.8737 / 0.6498 \\
MLP 4 & 0.6442 / 0.6444 / 0.6442 & 0.5350 / 0.5445 / 0.5350 & 0.9680 / 0.9784 / 0.9782 & 0.6320 / 0.6757 / 0.6335 \\
MLP 5 & 0.6442 / 0.6443 / 0.6442 & 0.5350 / 0.8749 / 0.5350 & 0.9680 / 1.0079 / 0.9761 & 0.6320 / 1.5874 / 0.6929 \\
MLP 6 & 0.6442 / 0.6445 / 0.6443 & 0.5350 / 0.5951 / 0.5350 & 0.9680 / 0.9813 / 0.9769 & 0.6320 / 0.7091 / 0.6376 \\
MLP 7 & 0.6442 / 0.6445 / 0.6442 & 0.5350 / 1.7934 / 0.5350 & 0.9680 / 0.9725 / 0.9768 & 0.6320 / 2.6437 / 0.9884 \\
\midrule
\multicolumn{5}{l}{\emph{Nonlinear reader, position}} \\
Attention 4 & 1.2269 / 1.2271 / 1.2269 & 0.4606 / 0.6016 / 0.4742 & 1.0750 / 1.0750 / 1.0750 & 0.4286 / 0.5607 / 0.4399 \\
Attention 5 & 1.2269 / 1.2271 / 1.2268 & 0.4606 / 0.8897 / 0.4920 & 1.0750 / 1.0750 / 1.0750 & 0.4286 / 0.8035 / 0.4549 \\
Attention 6 & 1.2269 / 1.2270 / 1.2267 & 0.4606 / 1.3109 / 0.5377 & 1.0750 / 1.0750 / 1.0750 & 0.4286 / 1.2005 / 0.5034 \\
Attention 7 & 1.2269 / 1.2268 / 1.2268 & 0.4606 / 1.1107 / 0.5256 & 1.0750 / 1.0750 / 1.0750 & 0.4286 / 1.0087 / 0.4885 \\
MLP 4 & 1.2269 / 1.2269 / 1.2268 & 0.4606 / 0.6957 / 0.4904 & 1.0750 / 1.0750 / 1.0750 & 0.4286 / 0.6297 / 0.4523 \\
MLP 5 & 1.2269 / 1.2271 / 1.2269 & 0.4606 / 0.7952 / 0.5834 & 1.0750 / 1.0750 / 1.0750 & 0.4286 / 0.7116 / 0.5288 \\
MLP 6 & 1.2269 / 1.2269 / 1.2268 & 0.4606 / 0.7215 / 0.4894 & 1.0750 / 1.0750 / 1.0750 & 0.4286 / 0.6673 / 0.4513 \\
MLP 7 & 1.2269 / 1.2270 / 1.2269 & 0.4606 / 1.6801 / 0.9796 & 1.0750 / 1.0750 / 1.0750 & 0.4286 / 1.5197 / 0.8770 \\
\midrule
\multicolumn{5}{l}{\emph{Nonlinear reader, velocity}} \\
Attention 4 & 0.6447 / 0.6447 / 0.6447 & 0.5418 / 0.5564 / 0.5423 & 0.9655 / 0.9656 / 0.9660 & 0.6173 / 0.6575 / 0.6251 \\
Attention 5 & 0.6447 / 0.6447 / 0.6447 & 0.5418 / 0.5986 / 0.5460 & 0.9655 / 0.9705 / 0.9661 & 0.6173 / 0.7667 / 0.6315 \\
Attention 6 & 0.6447 / 0.6447 / 0.6447 & 0.5418 / 0.6476 / 0.5685 & 0.9655 / 0.9665 / 0.9658 & 0.6173 / 0.9184 / 0.6510 \\
Attention 7 & 0.6447 / 0.6447 / 0.6447 & 0.5418 / 0.6606 / 0.5644 & 0.9655 / 0.9670 / 0.9658 & 0.6173 / 0.8728 / 0.6484 \\
MLP 4 & 0.6447 / 0.6447 / 0.6447 & 0.5418 / 0.5556 / 0.5410 & 0.9655 / 0.9662 / 0.9658 & 0.6173 / 0.6861 / 0.6249 \\
MLP 5 & 0.6447 / 0.6447 / 0.6447 & 0.5418 / 0.5846 / 0.5565 & 0.9655 / 0.9660 / 0.9658 & 0.6173 / 0.7434 / 0.6713 \\
MLP 6 & 0.6447 / 0.6447 / 0.6447 & 0.5418 / 0.5633 / 0.5472 & 0.9655 / 0.9662 / 0.9657 & 0.6173 / 0.6847 / 0.6310 \\
MLP 7 & 0.6447 / 0.6447 / 0.6447 & 0.5418 / 0.6459 / 0.6429 & 0.9655 / 0.9666 / 0.9657 & 0.6173 / 1.1532 / 0.9142 \\
\bottomrule
\end{tabular}
\end{table}

\FloatBarrier

\subsubsection{Forecasting from Decoded History}
\label{app:history-forecasting}

Can the observed trajectory alone reproduce the advantage in forecasting
future motion? We decode both objects' five observed positions from each
frozen generator at the validation-selected site for the original linear
readout. A second reader predicts future positions or velocities using
only those decoded positions. We pair linear ridge and nonlinear
PCA/kernel ridge at each stage, giving four routes.

We split the 384 training scenes into four folds stratified by scene
family. For each fold a decoder fitted to the other three produces the
histories used to train the forecaster. A decoder fitted to all 384
scenes supplies the 96 validation scenes and 192 scenes per test
condition. We select reader hyperparameters as above and keep the
direct linear baseline's original penalty.

With a linear reader at each stage, future-position RMSE is 0.359\,m
under flow matching and 1.097\,m under noise prediction, compared with
0.393 and 1.088\,m for direct linear readout
(Table~\ref{tab:history-forecast-summary}). Thus the decoded histories
alone suffice to reproduce the forecasting advantage. All four routes
preserve the ranking in every seed pair on ordinary scenes and under
motion and appearance shifts (Table~\ref{tab:history-forecast-shifts}).
Tables~\ref{tab:history-forecast-seeds-future-position}
and~\ref{tab:history-forecast-seeds-future-velocity} give the individual
ordinary-scene results. We include forecasts from true positions and a
fixed quadratic fit as references.

\begin{table}[htbp]
\centering
\footnotesize
\setlength{\tabcolsep}{4pt}
\caption{Forecasting from recovered scene history on ordinary held-out scenes. Mean per-model RMSE over six paired 40k averaged-weight checkpoints. All four learned history routes are shown. True-history predictors are external references; true coordinates are never supplied to the generator.}
\label{tab:history-forecast-summary}
\begin{tabular}{lrrrr}
\toprule
 & \multicolumn{2}{c}{Future position (m)} & \multicolumn{2}{c}{Future velocity (m/s)} \\
\cmidrule(lr){2-3}\cmidrule(lr){4-5}
Readout route & Noise prediction & Flow matching & Noise prediction & Flow matching \\
\midrule
Direct linear readout & 1.0884 & 0.3930 & 0.9570 & 0.5482 \\
Direct nonlinear readout & 1.0896 & 0.3688 & 0.9498 & 0.5439 \\
\midrule
Linear history $\to$ linear forecast & 1.0971 & 0.3591 & 0.9475 & 0.5261 \\
Linear history $\to$ nonlinear forecast & 1.0938 & 0.2593 & 0.9445 & 0.4754 \\
Nonlinear history $\to$ linear forecast & 1.0907 & 0.3437 & 0.9432 & 0.5292 \\
Nonlinear history $\to$ nonlinear forecast & 1.0920 & 0.2578 & 0.9452 & 0.4797 \\
\midrule
Linear history $\to$ quadratic calculator & 1.0888 & 0.4346 & 0.9482 & 0.7009 \\
Nonlinear history $\to$ quadratic calculator & 1.0894 & 0.4081 & 0.9453 & 0.6932 \\
\midrule
True history $\to$ linear forecast & 0.1034 & 0.1034 & 0.3154 & 0.3154 \\
True history $\to$ nonlinear forecast & 0.0487 & 0.0487 & 0.2283 & 0.2283 \\
True history $\to$ quadratic calculator & 0.2634 & 0.2634 & 0.7543 & 0.7543 \\
\bottomrule
\end{tabular}
\end{table}

\begin{table}[htbp]
\centering
\footnotesize
\setlength{\tabcolsep}{4pt}
\caption{History-based forecasting under motion-parameter and appearance shifts. All four learned routes, with 192 scenes per population and all six paired averaged-weight models. Entries are mean RMSE; every learned route favors linear flow matching in all six pairs for both targets and populations.}
\label{tab:history-forecast-shifts}
\begin{tabular}{lrrrr}
\toprule
 & \multicolumn{2}{c}{Future position (m)} & \multicolumn{2}{c}{Future velocity (m/s)} \\
\cmidrule(lr){2-3}\cmidrule(lr){4-5}
Readout route & Noise prediction & Flow matching & Noise prediction & Flow matching \\
\midrule
\multicolumn{5}{l}{\textit{Motion-parameter shift}} \\
Linear history $\to$ linear forecast & 1.1413 & 0.5043 & 1.4967 & 0.9439 \\
Linear history $\to$ nonlinear forecast & 1.1381 & 0.4140 & 1.4954 & 0.8624 \\
Nonlinear history $\to$ linear forecast & 1.1376 & 0.4979 & 1.4986 & 0.9693 \\
Nonlinear history $\to$ nonlinear forecast & 1.1390 & 0.4188 & 1.4996 & 0.8898 \\
\midrule
\multicolumn{5}{l}{\textit{Appearance shift}} \\
Linear history $\to$ linear forecast & 1.0971 & 0.3563 & 0.9475 & 0.5271 \\
Linear history $\to$ nonlinear forecast & 1.0938 & 0.2598 & 0.9445 & 0.4765 \\
Nonlinear history $\to$ linear forecast & 1.0907 & 0.3420 & 0.9432 & 0.5297 \\
Nonlinear history $\to$ nonlinear forecast & 1.0920 & 0.2576 & 0.9452 & 0.4798 \\
\bottomrule
\end{tabular}
\end{table}

\begin{table}[htbp]
\centering
\scriptsize
\setlength{\tabcolsep}{4pt}
\caption{Individual-seed future position (m) RMSEs for ordinary-scene forecasting from the earlier averaged-weight models. Both direct readers and all four learned history routes are retained.}
\label{tab:history-forecast-seeds-future-position}
\begin{tabular}{llrrrrrr}
\toprule
Readout route & Objective & 101 & 202 & 303 & 404 & 505 & 606 \\
\midrule
Direct linear readout & Noise prediction & 1.0887 & 1.0881 & 1.0884 & 1.0888 & 1.0884 & 1.0878 \\
 & Linear flow matching & 0.4865 & 0.3995 & 0.3480 & 0.2539 & 0.5538 & 0.3165 \\
\addlinespace[2pt]
Direct nonlinear readout & Noise prediction & 1.0930 & 1.0915 & 1.0887 & 1.0871 & 1.0885 & 1.0886 \\
 & Linear flow matching & 0.4397 & 0.3877 & 0.3347 & 0.2438 & 0.5138 & 0.2929 \\
\addlinespace[2pt]
Linear history $\to$ linear forecast & Noise prediction & 1.0913 & 1.0986 & 1.0938 & 1.1215 & 1.0887 & 1.0887 \\
 & Linear flow matching & 0.3984 & 0.4101 & 0.3524 & 0.2562 & 0.4247 & 0.3127 \\
\addlinespace[2pt]
Linear history $\to$ nonlinear forecast & Noise prediction & 1.0985 & 1.1033 & 1.0886 & 1.0976 & 1.0887 & 1.0864 \\
 & Linear flow matching & 0.3077 & 0.2833 & 0.2329 & 0.2017 & 0.3058 & 0.2241 \\
\addlinespace[2pt]
Nonlinear history $\to$ linear forecast & Noise prediction & 1.0989 & 1.0902 & 1.0889 & 1.0887 & 1.0887 & 1.0887 \\
 & Linear flow matching & 0.4062 & 0.3848 & 0.3401 & 0.2407 & 0.4099 & 0.2809 \\
\addlinespace[2pt]
Nonlinear history $\to$ nonlinear forecast & Noise prediction & 1.0882 & 1.0919 & 1.0887 & 1.0925 & 1.0881 & 1.1026 \\
 & Linear flow matching & 0.3339 & 0.2878 & 0.2226 & 0.1999 & 0.2908 & 0.2118 \\
\addlinespace[2pt]
\bottomrule
\end{tabular}
\end{table}

\begin{table}[htbp]
\centering
\scriptsize
\setlength{\tabcolsep}{4pt}
\caption{Individual-seed future velocity (m/s) RMSEs for ordinary-scene forecasting from the earlier averaged-weight models. Both direct readers and all four learned history routes are retained.}
\label{tab:history-forecast-seeds-future-velocity}
\begin{tabular}{llrrrrrr}
\toprule
Readout route & Objective & 101 & 202 & 303 & 404 & 505 & 606 \\
\midrule
Direct linear readout & Noise prediction & 0.9512 & 0.9616 & 0.9516 & 0.9662 & 0.9559 & 0.9554 \\
 & Linear flow matching & 0.6382 & 0.5825 & 0.4802 & 0.4382 & 0.6661 & 0.4843 \\
\addlinespace[2pt]
Direct nonlinear readout & Noise prediction & 0.9534 & 0.9449 & 0.9550 & 0.9556 & 0.9445 & 0.9451 \\
 & Linear flow matching & 0.6322 & 0.5787 & 0.4693 & 0.4299 & 0.6611 & 0.4925 \\
\addlinespace[2pt]
Linear history $\to$ linear forecast & Noise prediction & 0.9432 & 0.9468 & 0.9443 & 0.9482 & 0.9435 & 0.9591 \\
 & Linear flow matching & 0.5996 & 0.5181 & 0.4879 & 0.4535 & 0.6052 & 0.4926 \\
\addlinespace[2pt]
Linear history $\to$ nonlinear forecast & Noise prediction & 0.9432 & 0.9443 & 0.9487 & 0.9432 & 0.9440 & 0.9436 \\
 & Linear flow matching & 0.5713 & 0.4423 & 0.4297 & 0.4226 & 0.5445 & 0.4418 \\
\addlinespace[2pt]
Nonlinear history $\to$ linear forecast & Noise prediction & 0.9432 & 0.9432 & 0.9437 & 0.9432 & 0.9432 & 0.9429 \\
 & Linear flow matching & 0.6051 & 0.5502 & 0.4767 & 0.4395 & 0.6179 & 0.4856 \\
\addlinespace[2pt]
Nonlinear history $\to$ nonlinear forecast & Noise prediction & 0.9432 & 0.9431 & 0.9457 & 0.9523 & 0.9435 & 0.9432 \\
 & Linear flow matching & 0.5730 & 0.4986 & 0.4245 & 0.4234 & 0.5253 & 0.4334 \\
\addlinespace[2pt]
\bottomrule
\end{tabular}
\end{table}

\FloatBarrier
\subsection{Predicting Motion and Its Response to Physical Changes}
\label{app:physical-responses}

The last image fixes object positions but leaves the direction of
incoming motion ambiguous. Reversing that motion isolates information
in the earlier frames. Changing gravity or collision conditions
tests sensitivity to the dynamics governing the continuation. We
apply the same frozen linear readers to the 40k EMA checkpoints on
pairs of scenes that differ in one physical condition. Each reader takes the full 12,288-dimensional pooled
state at its validation-selected site. We use 256 fresh base scenes
covering collisions (128), constant velocity (64) and gravity (64).

\paragraph{Paired physical changes.}
Collision scenes span four speeds (0.9, 1.1, 1.3, and 1.5~m/s) and
four half-gaps between object surfaces (0.40, 0.45, 0.50, and 0.55~m),
with eight independent base scenes per combination. We change speed to
the next value cyclically while preserving positions at the last
observed frame, or change separation while preserving initial
velocities and center of mass. In noncollision scenes, we reverse
horizontal velocity. In gravity scenes, we additionally change
acceleration from $g$ to $6-g$, preserving position and velocity at the
last observed frame. We render the earlier frames for each trajectory
so the change is visible in the prefix. Both versions of the scene
share the same initial sampling noise.

We score the discrepancy between the predicted and true changes in
future velocity using
\begin{equation}
E_{\mathrm{response}}
=\sqrt{\operatorname{mean}
\left[\bigl((\widehat v_{\mathrm{changed}}-\widehat v_{\mathrm{base}})
 -(v_{\mathrm{changed}}-v_{\mathrm{base}})\bigr)^2\right]},
\label{eq:physical-response-error}
\end{equation}
where the mean covers scene pairs, future frames, objects and velocity
coordinates within each model. We average the six model RMSEs.
Predicting an unchanged velocity gives the RMS magnitude of the true
change, shown as a reference in Table~\ref{tab:physical-responses}.

\paragraph{Which changes are easier to predict?}
Flow matching improves absolute future-position and velocity estimates
in all six pairs. With the final image fixed, the error in the predicted velocity
change under horizontal reversal falls from 0.388 to 0.294\,m/s at
constant velocity and from 0.607 to 0.492\,m/s under gravity, improving
in every seed pair. Appendix~\ref{app:ingredient-history} tests the
same contrast on a separate set of pairs before the first sampling
update and in the completed videos. For changes in collision
speed or separation, both objectives give response errors close to the
unchanged-velocity reference. Changing gravity yields slightly higher
response error under flow matching. The advantage in tracking an
object's state therefore extends more readily to reversals of observed
motion than to the response to a changed interaction or force.

\paragraph{Balancing the collision conditions.}
To test whether this difference arises from reader supervision, we refit
linear readers on 384 new scenes with 96 separate validation scenes.
For collisions, we train on eight checkerboard cells of the speed--gap
grid and evaluate all sixteen. Each speed and gap appears in training,
while half of the combinations are new to the reader.

The contrast persists (Table~\ref{tab:physical-response-balanced}).
Flow matching lowers absolute collision-velocity RMSE from 0.982 to
0.687\,m/s, including gains on held-out combinations. Speed-response
errors remain similar at 0.580 and 0.582\,m/s. For separation changes,
the contact-time advantage with the original readers
(0.0762 vs.\ 0.0701\,s) narrows after balancing (0.0762 vs.\ 0.0753\,s).
Tables~\ref{tab:physical-response-seeds-absolute}
and~\ref{tab:physical-response-seeds-responses} give individual seeds.

\begin{table}[!htbp]
\centering\footnotesize
\setlength{\tabcolsep}{3.5pt}
\caption{Absolute accuracy and sensitivity to physical changes with the
same frozen readers. Differences are flow matching minus noise prediction,
with pointwise 95\% paired-seed bootstrap intervals. Wins count pairs with
lower flow-matching RMSE. The last column scores a prediction of no change.}
\label{tab:physical-response-absolute}\label{tab:physical-responses}
\begin{tabular}{@{}lrrlrr@{}}
\toprule
Quantity & Noise & Flow & Difference [95\% interval] & Wins & No change \\
\midrule
\multicolumn{6}{l}{\emph{Absolute error}}\\
Future position, all scenes (m) & 1.1114 & 0.4025 & -0.7089 [-0.7915, -0.6141] & 6/6 & --- \\
Future velocity, all scenes (m/s) & 1.0037 & 0.6005 & -0.4031 [-0.4820, -0.3242] & 6/6 & --- \\
Future velocity, collision (m/s) & 0.9974 & 0.7028 & -0.2946 [-0.3870, -0.2037] & 6/6 & --- \\
Gravity strength (m/s$^2$) & 0.6489 & 0.6526 & +0.0037 [-0.0031, +0.0103] & 2/6 & --- \\
Contact time (s) & 0.1082 & 0.1064 & -0.0018 [-0.0057, +0.0017] & 4/6 & --- \\
\midrule
\multicolumn{6}{l}{\emph{Error in the change in future velocity (m/s)}}\\
Collision speed & 0.5804 & 0.5814 & +0.0009 [-0.0013, +0.0032] & 1/6 & 0.5804 \\
Collision separation & 0.3907 & 0.3920 & +0.0013 [+0.0001, +0.0028] & 2/6 & 0.3907 \\
Horizontal reversal (constant velocity) & 0.3880 & 0.2935 & -0.0946 [-0.1357, -0.0578] & 6/6 & 0.3880 \\
Horizontal reversal (gravity) & 0.6066 & 0.4923 & -0.1143 [-0.1599, -0.0716] & 6/6 & 0.6066 \\
Gravitational acceleration & 0.5205 & 0.5321 & +0.0116 [+0.0020, +0.0248] & 1/6 & 0.5206 \\
\bottomrule
\end{tabular}
\end{table}

\begin{table}[htbp]
\centering\footnotesize
\setlength{\tabcolsep}{4pt}
\caption{Balanced linear readers on the same scenes. Velocity errors are
in m/s and contact-time errors in seconds. Differences, intervals and seed
counts follow Table~\ref{tab:physical-responses}.}
\label{tab:physical-response-balanced}
\begin{tabular}{lrrlr}
\toprule
Quantity & Noise prediction & Flow matching & Difference [95\% interval] & Wins \\
\midrule
Collision, absolute velocity & 0.9818 & 0.6873 & -0.2946 [-0.3898, -0.1994] & 6/6 \\
Collision, speed response & 0.5804 & 0.5816 & +0.0012 [-0.0013, +0.0037] & 1/6 \\
Collision, separation response & 0.3907 & 0.3926 & +0.0019 [+0.0008, +0.0034] & 0/6 \\
Collision, reader-seen cells & 0.9830 & 0.6852 & -0.2978 [-0.3916, -0.2047] & 6/6 \\
Collision, reader-held-out cells & 0.9807 & 0.6893 & -0.2913 [-0.3877, -0.1946] & 6/6 \\
Contact time: separation response & 0.0762 & 0.0753 & -0.0009 [-0.0019, +0.0000] & 3/6 \\
\bottomrule
\end{tabular}
\end{table}

\begin{table}[htbp]
\centering\footnotesize
\setlength{\tabcolsep}{4pt}
\caption{Individual paired-seed absolute readout errors. Units appear beside each quantity. Original readers on fresh confirmation scenes; the earlier 40k averaged-weight models.}
\label{tab:physical-response-seeds-absolute}
\begin{tabular}{llrrrrrr}
\toprule
Quantity & Objective & 101 & 202 & 303 & 404 & 505 & 606 \\
\midrule
Future position, all scenes (m) & Noise prediction & 1.1103 & 1.1142 & 1.1104 & 1.1146 & 1.1076 & 1.1114 \\
 & Flow matching & 0.4854 & 0.4044 & 0.3323 & 0.2559 & 0.5956 & 0.3416 \\
\addlinespace[2pt]
Future velocity, all scenes (m/s) & Noise prediction & 1.0022 & 1.0035 & 1.0032 & 1.0033 & 1.0073 & 1.0025 \\
 & Flow matching & 0.7005 & 0.6528 & 0.4932 & 0.4680 & 0.7370 & 0.5516 \\
\addlinespace[2pt]
Future velocity, collision (m/s) & Noise prediction & 0.9919 & 1.0001 & 0.9941 & 0.9983 & 1.0015 & 0.9986 \\
 & Flow matching & 0.8149 & 0.7659 & 0.5650 & 0.5471 & 0.8529 & 0.6712 \\
\addlinespace[2pt]
Gravity strength (m/s$^2$) & Noise prediction & 0.6479 & 0.6486 & 0.6556 & 0.6476 & 0.6455 & 0.6480 \\
 & Flow matching & 0.6510 & 0.6647 & 0.6544 & 0.6368 & 0.6529 & 0.6559 \\
\addlinespace[2pt]
Contact time (s) & Noise prediction & 0.1070 & 0.1070 & 0.1086 & 0.1118 & 0.1070 & 0.1078 \\
 & Flow matching & 0.1055 & 0.1101 & 0.1055 & 0.1010 & 0.1107 & 0.1057 \\
\addlinespace[2pt]
\bottomrule
\end{tabular}
\end{table}

\begin{table}[htbp]
\centering\footnotesize
\setlength{\tabcolsep}{4pt}
\caption{Individual paired-seed future-velocity response errors (m/s). Original readers on fresh confirmation scenes; the earlier 40k averaged-weight models.}
\label{tab:physical-response-seeds-responses}
\begin{tabular}{llrrrrrr}
\toprule
Quantity & Objective & 101 & 202 & 303 & 404 & 505 & 606 \\
\midrule
Collision: speed & Noise prediction & 0.5804 & 0.5805 & 0.5804 & 0.5804 & 0.5804 & 0.5804 \\
 & Flow matching & 0.5811 & 0.5807 & 0.5840 & 0.5761 & 0.5810 & 0.5852 \\
\addlinespace[2pt]
Collision: separation & Noise prediction & 0.3907 & 0.3907 & 0.3907 & 0.3907 & 0.3907 & 0.3907 \\
 & Flow matching & 0.3914 & 0.3903 & 0.3950 & 0.3906 & 0.3916 & 0.3932 \\
\addlinespace[2pt]
Constant velocity: horizontal reversal & Noise prediction & 0.3880 & 0.3880 & 0.3880 & 0.3881 & 0.3880 & 0.3880 \\
 & Flow matching & 0.3395 & 0.3285 & 0.2920 & 0.2411 & 0.3422 & 0.2175 \\
\addlinespace[2pt]
Gravity: horizontal reversal & Noise prediction & 0.6066 & 0.6066 & 0.6066 & 0.6066 & 0.6066 & 0.6066 \\
 & Flow matching & 0.5414 & 0.5344 & 0.4738 & 0.4313 & 0.5595 & 0.4133 \\
\addlinespace[2pt]
Gravity: acceleration & Noise prediction & 0.5206 & 0.5204 & 0.5206 & 0.5201 & 0.5207 & 0.5205 \\
 & Flow matching & 0.5244 & 0.5162 & 0.5620 & 0.5314 & 0.5289 & 0.5298 \\
\addlinespace[2pt]
\bottomrule
\end{tabular}
\end{table}

\FloatBarrier
\section{Separating the Prediction Target, Error Weighting and Input Scale}
\label{app:training-ingredients}

\subsection{Controlled Training Formulations}
\label{app:ingredient-formulations}

The two objectives in Section~\ref{sec:training-objectives} change three
properties at once. To vary them independently, we first express both
inputs at the same signal-to-noise ratio. Let $q_s=\alpha_s+\sigma_s$
and $t=\sigma_s/q_s$. Then
\begin{equation}
z_t^{\mathrm{lin}}=(1-t)x+t\epsilon,
\qquad z_s^{\mathrm{VP}}=q_s z_t^{\mathrm{lin}}.
\end{equation}
Only the noisy future-video input is rescaled. The observed prefix and
conditioning mask are unchanged. Every recipe receives the same time
coordinate $s$. The direct prediction target is either noise $\epsilon$
or linear transport velocity $u=\epsilon-x$, independently of the input
scale.

To compare weighting separately from the direct prediction target, we
write each loss in terms of its implied clean-video estimate,
\begin{equation}
\widehat x_{\mathrm{noise}}
 =\frac{z_t^{\mathrm{lin}}-t\epsilon_\theta}{1-t},
\qquad
\widehat x_{\mathrm{transport}}
 =z_t^{\mathrm{lin}}-t u_\theta.
\end{equation}
The effective reconstruction loss is
\begin{equation}
\mathcal L_w=\mathbb E\!\left[
 \frac{w(t)}{d}\|\widehat x-x\|_2^2\right],
\qquad
w_{\mathrm{noise}}(t)=\frac{(1-t)^2}{t^2},
\quad
w_{\mathrm{flow}}(t)=\frac{1}{t^2}.
\label{eq:ingredient-clean-error-weights}
\end{equation}
Both native objectives use unweighted squared error in their prediction
spaces. To retain the noise-prediction reconstruction weight when
predicting transport, we multiply the transport loss by $(1-t)^2$.
Conversely, multiplying the noise loss by $1/(1-t)^2$ gives it the
flow-matching reconstruction weight. We implement these multipliers
directly in the target space. This lets us hold the cost of a fixed
reconstruction error constant while changing what the network predicts.

\begin{table}[htbp]
\centering
\small
\setlength{\tabcolsep}{5pt}
\caption{Controlled formulations. The transport target $\epsilon-x$ is
the change in pixel values along the linear path. The last column
identifies the environments in which we trained each formulation.}
\label{tab:ingredient-recipes}
\begin{tabular}{@{}lllll@{}}
\toprule
Recipe & Direct target & Effective weight & Noisy input & Environment \\
\midrule
Noise-prediction diffusion & $\epsilon$ & $w_{\mathrm{noise}}$ & $z_s^{\mathrm{VP}}$ & 2D and 3D \\
Input scaling only & $\epsilon$ & $w_{\mathrm{noise}}$ & $z_t^{\mathrm{lin}}$ & 2D only \\
Target only & $\epsilon-x$ & $w_{\mathrm{noise}}$ & $z_s^{\mathrm{VP}}$ & 2D and 3D \\
Target and input scaling & $\epsilon-x$ & $w_{\mathrm{noise}}$ & $z_t^{\mathrm{lin}}$ & 2D only \\
Weighting only & $\epsilon$ & $w_{\mathrm{flow}}$ & $z_s^{\mathrm{VP}}$ & 2D and 3D \\
Weighting and input scaling & $\epsilon$ & $w_{\mathrm{flow}}$ & $z_t^{\mathrm{lin}}$ & 2D only \\
Target and weighting & $\epsilon-x$ & $w_{\mathrm{flow}}$ & $z_s^{\mathrm{VP}}$ & 2D and 3D \\
Linear flow matching & $\epsilon-x$ & $w_{\mathrm{flow}}$ & $z_t^{\mathrm{lin}}$ & 2D and 3D \\
\bottomrule
\end{tabular}
\end{table}

In 2D, we train the 9.9M transformer with all eight formulations in
Table~\ref{tab:ingredient-recipes} using six paired seeds. We match
initialization, batches, noise, conditioning and optimization. For each
40k checkpoint we evaluate two continuations to 80k, at the original
and half learning rate. Both branches share the first 40k updates.
The original 2D factorial uses EMA weights.
Appendix~\ref{app:common-ingredient-inputs} also evaluates direct
weights on matched corruptions. In 3D we use three paired seeds and
direct weights to test the target--weighting interaction under VP inputs
and compare the combined change with linear flow matching.

\subsection{Ingredient Effects and Interactions}
\label{app:ingredient-results}

We fit linear readers to the final block at call 49 on each model's
own sampling trajectory, using the splits in
Appendix~\ref{app:physical-environments}. In 2D at 80k with the original
rate, mean future-position RMSE falls from 1.061\,m for noise prediction
to 0.603\,m after changing the target alone. Changing only the weighting
gives 1.061\,m. Changing both gives 0.213\,m, close to the 0.227\,m of
linear flow matching despite retaining VP input scaling
(Tables~\ref{tab:ingredient-factorial-summary}
and~\ref{tab:ingredient-factorial-seeds-all}).

\paragraph{Does the effect of weighting depend on the target?}
We estimate interaction directly within each paired seed. Let
$E_{p,w,a}$ denote a readout RMSE for prediction target
$p\in\{\mathrm{noise},\mathrm{transport}\}$, effective weighting
$w\in\{\mathrm{noise},\mathrm{flow}\}$, and input scale $a$. The interaction
at a fixed input scale is
\begin{equation}
\begin{split}
I_a={}&
 (E_{\mathrm{transport},\mathrm{flow},a}
  -E_{\mathrm{transport},\mathrm{noise},a})\\
&-(E_{\mathrm{noise},\mathrm{flow},a}
  -E_{\mathrm{noise},\mathrm{noise},a}).
\end{split}
\label{eq:ingredient-interaction}
\end{equation}
A negative $I_a$ means that switching to flow-matching weighting lowers
error more, or raises it less, with the transport target. Averaging over
both input scales, the interaction is negative for future position and
velocity in all six pairs at all three endpoints
(Table~\ref{tab:ingredient-interactions-2d}). At the primary site this
pattern persists with both readers and under motion and appearance
shifts. At the shallow block on the first sampling call, the mean
interaction reverses at 80k.

\paragraph{Which quantities benefit in 3D?}
The target change alone accounts for most of the gain in current
position and scene history (Table~\ref{tab:ingredient-3d-summary}).
Adding flow-matching weighting slightly increases those two errors,
but further reduces errors in current velocity and both future
quantities. For these three quantities the interaction under VP inputs
is negative in every pair. Its sign varies for current position and
history (Figure~\ref{fig:training-ingredients} and
Table~\ref{tab:ingredient-interactions-3d}).
For each pair $j$ we express the hybrid's reduction in error relative
to the gap between noise prediction and flow matching as
\begin{equation}
R_j=100\,
\frac{E_{\mathrm{noise},j}-E_{\mathrm{hybrid},j}}
     {E_{\mathrm{noise},j}-E_{\mathrm{flow},j}}.
\label{eq:ingredient-gap-recovery}
\end{equation}
Values above 100\% indicate lower error than flow matching. Negative
values indicate higher error than noise prediction.
For future position and velocity, the target alone recovers 66.6\% and
56.1\% of the gap. With flow-matching weighting these fractions rise to
93.8\% and 97.6\% (Table~\ref{tab:ingredient-3d-gap-recovery}).
For 2D activations outside the float16 storage range we use float32
storage to preserve their values.

\begin{table}[htbp]
\centering\footnotesize
\setlength{\tabcolsep}{4pt}
\caption{Full 2D factorial: future-position (m) and future-velocity (m/s) linear-readout RMSE. Entries average six trained-model RMSEs at the fixed reporting site on ordinary held-out scenes. The historical experiment uses averaged weights. Continuation rates are reported separately.}
\label{tab:ingredient-factorial-summary}
\begin{tabular}{lrrrrrr}
\toprule
 & \multicolumn{2}{c}{40k} & \multicolumn{2}{c}{80k, original rate} & \multicolumn{2}{c}{80k, half rate} \\
\cmidrule(lr){2-3}\cmidrule(lr){4-5}\cmidrule(lr){6-7}
Recipe & Position & Velocity & Position & Velocity & Position & Velocity \\
\midrule
Noise prediction & 1.0584 & 0.9657 & 1.0614 & 0.9654 & 1.0583 & 0.9646 \\
Input scaling only & 1.0581 & 0.9636 & 1.0644 & 0.9673 & 1.0632 & 0.9663 \\
Target only & 0.9433 & 0.9063 & 0.6031 & 0.6922 & 0.6203 & 0.7100 \\
Target + input scaling & 0.9069 & 0.8802 & 0.6579 & 0.7050 & 0.6807 & 0.7226 \\
Weighting only & 1.0634 & 0.9632 & 1.0611 & 0.9638 & 1.0681 & 0.9636 \\
Weighting + input scaling & 1.0630 & 0.9631 & 1.0577 & 0.9627 & 1.0605 & 0.9623 \\
Target + weighting & 0.3942 & 0.5855 & 0.2127 & 0.4096 & 0.2162 & 0.4187 \\
Linear flow matching & 0.4563 & 0.6129 & 0.2266 & 0.4150 & 0.2254 & 0.4170 \\
\bottomrule
\end{tabular}
\end{table}

\begin{table}[htbp]
\centering\footnotesize
\setlength{\tabcolsep}{4pt}
\caption{Target--weighting interaction in the 2D factorial, in position RMSE (m) or velocity RMSE (m/s). Each paired-seed contrast averages the difference of weighting effects over both input scales. Negative values indicate a more favorable weighting effect with the transport target. All six seed contrasts are retained.}
\label{tab:ingredient-interactions-2d}
\begin{tabular}{llrrrrrrr}
\toprule
Endpoint & Quantity & 101 & 202 & 303 & 404 & 505 & 606 & Mean \\
\midrule
40k & Position & -0.3730 & -0.3203 & -0.7260 & -0.4712 & -0.4625 & -0.6756 & -0.5048 \\
40k & Velocity & -0.2153 & -0.1944 & -0.4028 & -0.2701 & -0.2904 & -0.3822 & -0.2925 \\
80k, original rate & Position & -0.1204 & -0.0980 & -0.8226 & -0.1290 & -0.4166 & -0.8576 & -0.4074 \\
80k, original rate & Velocity & -0.0975 & -0.1122 & -0.5409 & -0.1120 & -0.2826 & -0.5537 & -0.2832 \\
80k, half rate & Position & -0.1380 & -0.1335 & -0.8489 & -0.1516 & -0.4908 & -0.8363 & -0.4332 \\
80k, half rate & Velocity & -0.1173 & -0.1232 & -0.5357 & -0.1239 & -0.3366 & -0.5392 & -0.2960 \\
\bottomrule
\end{tabular}
\end{table}

\begin{table}[htbp]
\centering\footnotesize
\setlength{\tabcolsep}{4pt}
\caption{Target--weighting interaction under VP input scaling in the 3D comparison at 80k, using direct weights and the primary linear readouts. Entries retain every paired seed. The interaction is consistently favorable for current velocity and future states, but its sign varies across seeds for current position and scene history.}
\label{tab:ingredient-interactions-3d}
\begin{tabular}{lrrrr}
\toprule
Quantity & 101 & 202 & 303 & Mean \\
\midrule
Current position (m) & 0.0062 & -0.0414 & -0.0197 & -0.0183 \\
Current velocity (m/s) & -0.0481 & -0.1792 & -0.1081 & -0.1118 \\
Scene history (m) & 0.0067 & -0.0153 & -0.0087 & -0.0058 \\
Future position (m) & -0.0457 & -0.1797 & -0.1183 & -0.1145 \\
Future velocity (m/s) & -0.1009 & -0.2283 & -0.1717 & -0.1670 \\
\bottomrule
\end{tabular}
\end{table}

{\small
\setlength{\tabcolsep}{4pt}
\setlength{\LTcapwidth}{\textwidth}
\begin{longtable}{lrrrrrrr}
\caption{Individual-seed RMSEs for all eight 2D ingredient recipes at all three endpoints. These historical comparisons use averaged weights.}\label{tab:ingredient-factorial-seeds-all}\label{tab:ingredient-factorial-seeds-future-position}\label{tab:ingredient-factorial-seeds-future-velocity} \\
\toprule
Recipe & 101 & 202 & 303 & 404 & 505 & 606 & Mean \\
\midrule
\endfirsthead
\multicolumn{8}{l}{\textit{Table \thetable{} continued}} \\
\toprule
Recipe & 101 & 202 & 303 & 404 & 505 & 606 & Mean \\
\midrule
\endhead
\midrule
\multicolumn{8}{r}{\textit{Continued on next page}} \\
\endfoot
\bottomrule
\endlastfoot
\multicolumn{8}{l}{\textit{Future position (m)}} \\*
\multicolumn{8}{l}{\textit{40k}} \\
Noise prediction & 1.0574 & 1.0579 & 1.0568 & 1.0671 & 1.0580 & 1.0535 & 1.0584 \\
Input scaling only & 1.0578 & 1.0578 & 1.0579 & 1.0587 & 1.0575 & 1.0589 & 1.0581 \\
Target only & 1.0563 & 0.5751 & 1.0705 & 1.0706 & 0.8288 & 1.0585 & 0.9433 \\
Target + input scaling & 0.6410 & 0.9983 & 1.0702 & 0.6150 & 1.0587 & 1.0579 & 0.9069 \\
Weighting only & 1.0706 & 1.0588 & 1.0716 & 1.0605 & 1.0590 & 1.0602 & 1.0634 \\
Weighting + input scaling & 1.0709 & 1.0590 & 1.0595 & 1.0698 & 1.0590 & 1.0598 & 1.0630 \\
Target + weighting & 0.4551 & 0.4743 & 0.3251 & 0.4074 & 0.3604 & 0.3431 & 0.3942 \\
Linear flow matching & 0.5224 & 0.4605 & 0.3800 & 0.3403 & 0.6046 & 0.4298 & 0.4563 \\
\midrule
\multicolumn{8}{l}{\textit{80k, original rate}} \\
Noise prediction & 1.0579 & 1.0581 & 1.0751 & 1.0614 & 1.0581 & 1.0579 & 1.0614 \\
Input scaling only & 1.0600 & 1.0591 & 1.0750 & 1.0734 & 1.0583 & 1.0605 & 1.0644 \\
Target only & 0.3833 & 0.3317 & 1.0584 & 0.4709 & 0.3003 & 1.0740 & 0.6031 \\
Target + input scaling & 0.3024 & 0.2989 & 1.0588 & 0.2862 & 0.9336 & 1.0677 & 0.6579 \\
Weighting only & 1.0618 & 1.0652 & 1.0607 & 1.0582 & 1.0585 & 1.0625 & 1.0611 \\
Weighting + input scaling & 1.0578 & 1.0575 & 1.0582 & 1.0578 & 1.0565 & 1.0583 & 1.0577 \\
Target + weighting & 0.2331 & 0.2123 & 0.2070 & 0.2568 & 0.1855 & 0.1818 & 0.2127 \\
Linear flow matching & 0.2134 & 0.2278 & 0.2339 & 0.2235 & 0.2137 & 0.2472 & 0.2266 \\
\midrule
\multicolumn{8}{l}{\textit{80k, half rate}} \\
Noise prediction & 1.0562 & 1.0569 & 1.0580 & 1.0602 & 1.0608 & 1.0580 & 1.0583 \\
Input scaling only & 1.0686 & 1.0584 & 1.0597 & 1.0604 & 1.0585 & 1.0738 & 1.0632 \\
Target only & 0.4307 & 0.3522 & 1.0750 & 0.4756 & 0.3304 & 1.0580 & 0.6203 \\
Target + input scaling & 0.3101 & 0.3063 & 1.0589 & 0.2757 & 1.0700 & 1.0630 & 0.6807 \\
Weighting only & 1.0619 & 1.0990 & 1.0586 & 1.0692 & 1.0576 & 1.0623 & 1.0681 \\
Weighting + input scaling & 1.0579 & 1.0582 & 1.0678 & 1.0582 & 1.0552 & 1.0654 & 1.0605 \\
Target + weighting & 0.2378 & 0.2140 & 0.2147 & 0.2439 & 0.1975 & 0.1893 & 0.2162 \\
Linear flow matching & 0.2221 & 0.2195 & 0.2300 & 0.2110 & 0.2148 & 0.2550 & 0.2254 \\
\midrule
\multicolumn{8}{l}{\textit{Future velocity (m/s)}} \\*
\multicolumn{8}{l}{\textit{40k}} \\
Noise prediction & 0.9734 & 0.9639 & 0.9629 & 0.9688 & 0.9625 & 0.9628 & 0.9657 \\
Input scaling only & 0.9615 & 0.9630 & 0.9622 & 0.9659 & 0.9655 & 0.9633 & 0.9636 \\
Target only & 0.9574 & 0.6948 & 0.9633 & 0.9631 & 0.8958 & 0.9633 & 0.9063 \\
Target + input scaling & 0.7297 & 0.9315 & 0.9633 & 0.7301 & 0.9631 & 0.9631 & 0.8802 \\
Weighting only & 0.9633 & 0.9632 & 0.9631 & 0.9632 & 0.9631 & 0.9632 & 0.9632 \\
Weighting + input scaling & 0.9632 & 0.9632 & 0.9631 & 0.9631 & 0.9631 & 0.9632 & 0.9631 \\
Target + weighting & 0.5763 & 0.6415 & 0.5420 & 0.6106 & 0.5662 & 0.5761 & 0.5855 \\
Linear flow matching & 0.6718 & 0.5954 & 0.5800 & 0.5339 & 0.7102 & 0.5863 & 0.6129 \\
\midrule
\multicolumn{8}{l}{\textit{80k, original rate}} \\
Noise prediction & 0.9667 & 0.9673 & 0.9643 & 0.9677 & 0.9635 & 0.9630 & 0.9654 \\
Input scaling only & 0.9693 & 0.9660 & 0.9687 & 0.9682 & 0.9634 & 0.9682 & 0.9673 \\
Target only & 0.5623 & 0.5413 & 0.9667 & 0.6388 & 0.4807 & 0.9632 & 0.6922 \\
Target + input scaling & 0.4873 & 0.4803 & 0.9632 & 0.4714 & 0.8662 & 0.9615 & 0.7050 \\
Weighting only & 0.9632 & 0.9647 & 0.9631 & 0.9632 & 0.9646 & 0.9639 & 0.9638 \\
Weighting + input scaling & 0.9630 & 0.9633 & 0.9631 & 0.9631 & 0.9613 & 0.9624 & 0.9627 \\
Target + weighting & 0.4306 & 0.4126 & 0.4012 & 0.4558 & 0.3756 & 0.3817 & 0.4096 \\
Linear flow matching & 0.4142 & 0.3792 & 0.4402 & 0.4207 & 0.4053 & 0.4305 & 0.4150 \\
\midrule
\multicolumn{8}{l}{\textit{80k, half rate}} \\
Noise prediction & 0.9649 & 0.9634 & 0.9638 & 0.9689 & 0.9635 & 0.9632 & 0.9646 \\
Input scaling only & 0.9669 & 0.9655 & 0.9667 & 0.9678 & 0.9632 & 0.9675 & 0.9663 \\
Target only & 0.6103 & 0.5633 & 0.9635 & 0.6444 & 0.5152 & 0.9632 & 0.7100 \\
Target + input scaling & 0.4889 & 0.4848 & 0.9632 & 0.4733 & 0.9621 & 0.9631 & 0.7226 \\
Weighting only & 0.9631 & 0.9628 & 0.9631 & 0.9650 & 0.9625 & 0.9653 & 0.9636 \\
Weighting + input scaling & 0.9604 & 0.9632 & 0.9630 & 0.9632 & 0.9611 & 0.9631 & 0.9623 \\
Target + weighting & 0.4289 & 0.4162 & 0.4119 & 0.4558 & 0.3954 & 0.4040 & 0.4187 \\
Linear flow matching & 0.4275 & 0.3827 & 0.4390 & 0.4054 & 0.4056 & 0.4417 & 0.4170 \\
\end{longtable}
}

\begin{table}[!htbp]
\centering\small
\setlength{\tabcolsep}{4pt}
\caption{Which ingredients recover the 3D readout advantage? We report
linear readout RMSE at 80k for the final block halfway through sampling.
For the two forecasting tasks we also report the percentage of the gap
recovered by each hybrid within each seed (Eq.~\ref{eq:ingredient-gap-recovery}).
Bold entries give the mean recovery for the combined change.}
\label{tab:ingredient-3d-summary}\label{tab:ingredient-3d-seeds}\label{tab:ingredient-3d-gap-recovery}
\begin{tabular}{@{}lrrrrrrrr@{}}
\toprule
& \multicolumn{4}{c}{Readout RMSE} & \multicolumn{4}{c}{Gap recovered (\%)} \\
\cmidrule(lr){2-5}\cmidrule(lr){6-9}
Recipe & 101 & 202 & 303 & Mean & 101 & 202 & 303 & Mean \\
\midrule
\multicolumn{9}{l}{\textit{Current position (m)}} \\
Noise prediction & 0.1365 & 0.0922 & 0.1206 & 0.1164 & \multicolumn{4}{c}{---} \\
Target only & 0.0561 & 0.0649 & 0.0616 & 0.0609 & \multicolumn{4}{c}{---} \\
Weighting only & 0.1362 & 0.1369 & 0.1366 & 0.1366 & \multicolumn{4}{c}{---} \\
Target + weighting & 0.0621 & 0.0683 & 0.0579 & 0.0628 & \multicolumn{4}{c}{---} \\
Linear flow matching & 0.0608 & 0.0506 & 0.0606 & 0.0573 & \multicolumn{4}{c}{---} \\
\midrule
\multicolumn{9}{l}{\textit{Current velocity (m/s)}} \\
Noise prediction & 0.3878 & 0.2504 & 0.3426 & 0.3270 & \multicolumn{4}{c}{---} \\
Target only & 0.1756 & 0.1825 & 0.1855 & 0.1812 & \multicolumn{4}{c}{---} \\
Weighting only & 0.3869 & 0.3881 & 0.3873 & 0.3874 & \multicolumn{4}{c}{---} \\
Target + weighting & 0.1266 & 0.1409 & 0.1221 & 0.1299 & \multicolumn{4}{c}{---} \\
Linear flow matching & 0.1239 & 0.1093 & 0.1299 & 0.1210 & \multicolumn{4}{c}{---} \\
\midrule
\multicolumn{9}{l}{\textit{Scene history (m)}} \\
Noise prediction & 0.1002 & 0.0809 & 0.0931 & 0.0914 & \multicolumn{4}{c}{---} \\
Target only & 0.0532 & 0.0599 & 0.0585 & 0.0572 & \multicolumn{4}{c}{---} \\
Weighting only & 0.1000 & 0.1007 & 0.1003 & 0.1003 & \multicolumn{4}{c}{---} \\
Target + weighting & 0.0596 & 0.0643 & 0.0569 & 0.0603 & \multicolumn{4}{c}{---} \\
Linear flow matching & 0.0589 & 0.0515 & 0.0594 & 0.0566 & \multicolumn{4}{c}{---} \\
\midrule
\multicolumn{9}{l}{\textit{Future position (m)}} \\
Noise prediction & 0.3714 & 0.2372 & 0.3220 & 0.3102 & \multicolumn{4}{c}{---} \\
Target only & 0.1554 & 0.1691 & 0.1699 & 0.1648 & 82.0 & 46.5 & 71.3 & 66.6 \\
Weighting only & 0.3703 & 0.3711 & 0.3712 & 0.3709 & 0.4 & -91.5 & -23.0 & -38.0 \\
Target + weighting & 0.1087 & 0.1233 & 0.1007 & 0.1109 & 99.8 & 77.9 & 103.7 & \textbf{93.8} \\
Linear flow matching & 0.1080 & 0.0909 & 0.1087 & 0.1025 & \multicolumn{4}{c}{---} \\
\midrule
\multicolumn{9}{l}{\textit{Future velocity (m/s)}} \\
Noise prediction & 0.4842 & 0.3505 & 0.4320 & 0.4222 & \multicolumn{4}{c}{---} \\
Target only & 0.2601 & 0.2723 & 0.2775 & 0.2700 & 69.7 & 40.3 & 58.2 & 56.1 \\
Weighting only & 0.4844 & 0.4844 & 0.4847 & 0.4845 & -0.1 & -69.0 & -19.9 & -29.7 \\
Target + weighting & 0.1593 & 0.1779 & 0.1585 & 0.1653 & 101.0 & 89.0 & 103.0 & \textbf{97.6} \\
Linear flow matching & 0.1625 & 0.1565 & 0.1664 & 0.1618 & \multicolumn{4}{c}{---} \\
\bottomrule
\end{tabular}
\end{table}

\FloatBarrier
\subsection{Why the Objectives Differ at High Noise}
\label{app:ingredient-denoising}

The difference in supervision is largest near the noise endpoint.
For the same clean-video error, $w_{\mathrm{noise}}\to0$ while
$w_{\mathrm{flow}}\to1$ as $t\to1$
(Equation~\ref{eq:ingredient-clean-error-weights}). Why does increasing
the weight alone fail to recover the advantage? At a fixed input,
prediction errors translate into reconstruction errors as
\begin{equation}
\delta\widehat x_{\mathrm{noise}}
 =-\frac{t}{1-t}\,\delta\widehat\epsilon,
\qquad
\delta\widehat x_{\mathrm{transport}}
 =-t\,\delta\widehat u.
\label{eq:ingredient-output-conditioning}
\end{equation}
When little signal remains, a small noise-prediction error can produce
a large reconstruction error. Increasing the loss weight leaves this
amplification intact. Transport prediction keeps the conversion bounded
while flow-matching weighting keeps reconstruction errors consequential.

To examine this prediction directly, we corrupt the same known future
videos at five noise levels on 96 development scenes and measure
single-step reconstruction MSE (Table~\ref{tab:ingredient-denoising-all}).
At the highest noise level after 80k updates at the original rate,
MSE falls from 5.103 for noise prediction to 0.01592 for the transport
target alone. Weighting alone yields $2.515\times10^4$. Combining
target and weighting gives 0.001522, close to 0.001495 for linear flow
matching. The combined change thus recovers accurate reconstruction
precisely where the two objectives differ most in supervision.

{\small
\setlength{\tabcolsep}{4pt}
\setlength{\LTcapwidth}{\textwidth}
\begin{longtable}{lrrrrr}
\caption{Reconstruction MSE on 96 development scenes at five noise levels, ordered from most to least noise. Each model receives a corrupted ground-truth future. The two 80k branches start from the same 40k checkpoint.}\label{tab:ingredient-denoising-all}\label{tab:ingredient-denoising-base-40000}\label{tab:ingredient-denoising-same_rate-80000}\label{tab:ingredient-denoising-half_rate-80000} \\
\toprule
Recipe & Call 0 & Call 24 & Call 49 & Call 74 & Call 99 \\
\midrule
\endfirsthead
\multicolumn{6}{l}{\textit{Table \thetable{} continued}} \\
\toprule
Recipe & Call 0 & Call 24 & Call 49 & Call 74 & Call 99 \\
\midrule
\endhead
\midrule
\multicolumn{6}{r}{\textit{Continued on next page}} \\
\endfoot
\bottomrule
\endlastfoot
\multicolumn{6}{l}{\textit{40k updates}} \\*
Noise prediction & 46.41 & 0.4453 & 0.007099 & 0.0003407 & 2.962e-05 \\
Input scaling only & 50.63 & 0.5001 & 0.008327 & 0.0004171 & 3.29e-05 \\
Target only & 0.02279 & 0.01138 & 0.004773 & 0.0002269 & 2.278e-05 \\
Target + input scaling & 0.0254 & 0.009977 & 0.00416 & 0.0002045 & 2.157e-05 \\
Weighting only & 22.34 & 0.214 & 0.008117 & 0.00106 & 9.319e-05 \\
Weighting + input scaling & 24.49 & 0.264 & 0.009609 & 0.00112 & 9.372e-05 \\
Target + weighting & 0.008692 & 0.007918 & 0.00357 & 0.0003091 & 3.495e-05 \\
Linear flow matching & 0.007613 & 0.007061 & 0.00304 & 0.0003694 & 4.047e-05 \\
\midrule
\multicolumn{6}{l}{\textit{80k updates, original continuation rate}} \\*
Noise prediction & 5.103 & 0.05392 & 0.002161 & 0.0001026 & 1.282e-05 \\
Input scaling only & 4.895 & 0.05363 & 0.002171 & 0.000107 & 1.225e-05 \\
Target only & 0.01592 & 0.006195 & 0.001042 & 6.977e-05 & 1.167e-05 \\
Target + input scaling & 0.01918 & 0.006291 & 0.001329 & 7.1e-05 & 9.762e-06 \\
Weighting only & 2.515e+04 & 254.8 & 2.038 & 0.02215 & 0.0001813 \\
Weighting + input scaling & 2.172e+04 & 228.5 & 1.936 & 0.01877 & 0.0001505 \\
Target + weighting & 0.001522 & 0.001419 & 0.0005801 & 7.291e-05 & 1.229e-05 \\
Linear flow matching & 0.001495 & 0.001413 & 0.0005529 & 7.297e-05 & 1.111e-05 \\
\midrule
\multicolumn{6}{l}{\textit{80k updates, half continuation rate}} \\*
Noise prediction & 1.898 & 0.02467 & 0.002013 & 0.0001049 & 1.328e-05 \\
Input scaling only & 2.241 & 0.02587 & 0.00214 & 0.0001142 & 1.264e-05 \\
Target only & 0.01692 & 0.006299 & 0.001121 & 6.604e-05 & 1.089e-05 \\
Target + input scaling & 0.02162 & 0.00641 & 0.001422 & 6.792e-05 & 9.747e-06 \\
Weighting only & 2.232e+04 & 222.6 & 2.019 & 0.01934 & 0.0001667 \\
Weighting + input scaling & 2.04e+04 & 205.5 & 1.739 & 0.01475 & 0.0001318 \\
Target + weighting & 0.001655 & 0.001532 & 0.0006019 & 7.469e-05 & 1.246e-05 \\
Linear flow matching & 0.001614 & 0.001515 & 0.0006105 & 7.495e-05 & 1.131e-05 \\
\end{longtable}
}

\FloatBarrier
\subsection{Controlling the Intermediate Video}
\label{app:common-ingredient-inputs}

By call 49 each generator has already produced part of its own
continuation. Could differences in those videos explain why the
transport target benefits more from flow-matching weighting? We repeat
the comparison at the same block and noise level with two sources of
shared inputs. We use the six paired 9.9M transformers at 80k updates
with the original learning rate. For each input condition we fit the
readers separately on 384 scenes, select them on 96 and test on 192.

\paragraph{The same corrupted video.}
We add identical Gaussian noise to each known future across models
and express the result at each model's input scale. All four VP
formulations therefore see identical inputs. With direct weights and
the transport target, switching to flow-matching weighting reduces
future-position RMSE from 0.260 to 0.203\,m and future-velocity RMSE
from 0.466 to 0.409\,m/s. Under noise prediction, the same change
increases both errors. The interaction favors the combined change in
every seed with both linear and nonlinear readers
(Table~\ref{tab:common-ingredient-inputs}).

\paragraph{The same partially generated video.}
A corrupted true future can reveal part of the answer. We therefore
also generate the shared input from observations and noise alone.
For each seed, we freeze either the 40k noise-prediction model or the
40k flow-matching model and supply its intermediate sample to all
formulations. We convert samples between input scales using
$q_s=\alpha_s+\sigma_s$ as in Appendix~\ref{app:ingredient-formulations}.
This comparison uses the original 2D factorial scenes and EMA weights.

The input matters. Supplying a flow-matching sample lowers the noise
model's future-position error from 1.061 to 0.664\,m. Even on this
shared sample, adding flow-matching weighting to transport prediction
lowers error from 0.445 to 0.213\,m. The interaction persists on average
with either source of generated inputs, so the difference in what the
models encode is already apparent when they process the same video.

\newcommand{\datacommoninputrows}{%
Corrupted video (direct) & 0.301 & 0.260 & 0.948 & 0.203 & 0.217 & $-0.704$ & 6/6 \\
Corrupted video (EMA) & 0.325 & 0.272 & 0.962 & 0.212 & 0.227 & $-0.696$ & 6/6 \\
Own sample (EMA) & 1.061 & 0.603 & 1.061 & 0.213 & 0.227 & $-0.390$ & 6/6 \\
Shared noise model (EMA) & 1.053 & 0.583 & 1.058 & 0.272 & 0.274 & $-0.316$ & 5/6 \\
Shared flow model (EMA) & 0.664 & 0.445 & 1.054 & 0.213 & 0.229 & $-0.622$ & 6/6 \\
\midrule
\multicolumn{8}{@{}l}{\emph{Future velocity (m/s)}} \\
Corrupted video (direct) & 0.514 & 0.466 & 0.908 & 0.409 & 0.413 & $-0.451$ & 6/6 \\
Corrupted video (EMA) & 0.536 & 0.474 & 0.927 & 0.420 & 0.425 & $-0.445$ & 6/6 \\
Own sample (EMA) & 0.965 & 0.692 & 0.964 & 0.410 & 0.415 & $-0.281$ & 6/6 \\
Shared noise model (EMA) & 0.964 & 0.689 & 0.963 & 0.466 & 0.451 & $-0.223$ & 5/6 \\
Shared flow model (EMA) & 0.738 & 0.599 & 0.959 & 0.408 & 0.416 & $-0.412$ & 6/6 \\%
}

\begin{table}[!htbp]
\centering\small
\setlength{\tabcolsep}{4pt}
\caption{Final-block linear readouts at call 49 under different input
controls. Entries are six-seed mean RMSE. The four VP columns change
the target, weighting or both relative to noise prediction. Flow uses
linear input scaling. $I$ is the paired VP interaction in
Equation~\ref{eq:ingredient-interaction}. The last column counts
negative interactions. Compare formulations within each row.}
\label{tab:common-ingredient-inputs}
\begin{tabular}{@{}lrrrrrrr@{}}
\toprule
& \multicolumn{4}{c}{Diffusion input scaling} & & & \\
\cmidrule(lr){2-5}
Input (weights) & Noise & Target only & Weight only & Both & Flow & $I$ & $I<0$ \\
\midrule
\multicolumn{8}{@{}l}{\emph{Future position (m)}} \\
\datacommoninputrows
\bottomrule
\end{tabular}
\end{table}

\FloatBarrier
\section{How Scene Information Contributes to Generated Motion}
\label{app:generative-use}

\subsection{Generated Trajectories Across Training Budgets}
\label{app:generation-training-budgets}

Linear flow matching produces lower position and velocity errors in
every matched training pair at 40k, 60k and 80k updates across all six
settings. We compare direct weights on the same 192 held-out scenes
within each setting, pairing the initial noise across objectives and
checkpoints (Appendix~\ref{app:sampling-protocol}).

\paragraph{Accuracy across settings.}
Both errors fall from 40k to 80k in all nine flow-matching runs across
the two constant-rate 2D transformer sizes
(Tables~\ref{tab:generation-training-seeds-small}
and~\ref{tab:generation-training-seeds-large}). With noise prediction,
two of the three 156M runs improve, but the increase in error for seed
303 raises the overall mean. In 3D, both objectives improve. Position
RMSE falls from 1.6656 to 1.1571\,m for noise prediction and from
0.0590 to 0.0463\,m for flow matching
(Table~\ref{tab:generated-trajectories-extensions}).

\paragraph{Normalized training progress.}
For each objective and model size, let $E_{r,k}$ denote the RMSE for
training seed $r$ at update count $k$, and $E_{\mathrm{ref}}$ the
ground-truth tracking reference for the same quantity. The curves in
Figure~\ref{fig:generation-training-progress} report
\begin{equation}
  P_{r,k}=100\frac{E_{r,40\mathrm{k}}-E_{r,k}}
                       {E_{r,40\mathrm{k}}-E_{\mathrm{ref}}},
  \qquad
  \overline{P}_k=\frac{1}{n}\sum_{r=1}^{n}P_{r,k}.
  \label{eq:generation-training-progress}
\end{equation}
The 40k baseline is zero by construction. A value of 100\% means
the model has reached the error measured by tracking ground-truth
renders. Negative values indicate higher error than at 40k. We average
the percentages within each model size and objective.
Table~\ref{tab:generation-training-budgets} gives the absolute errors,
which are especially useful for models already close to the reference.

\paragraph{Uncertainty.}
We adapt the paired bootstrap of \citet{sellam2022multiberts}.
Each of 20,000 replicates resamples complete scenes and training seeds
with replacement, preserving the original sample sizes. We share the
192 scene draws across models, checkpoints and tracker calibration.
Within a model size, we share seed draws across objectives and checkpoints
(six seeds for 9.9M and three for 156M). Each replicate recomputes the
reference, RMSEs and mean seed-level progress with the original noise
draws. All denominators were positive. We report the 2.5th and 97.5th
percentiles as pointwise 95\% intervals
(Table~\ref{tab:generation-progress-intervals}, random seed 20261216).
At 40k the interval is zero by definition.

\begin{table}[!htbp]
\centering
\small
\begin{tabular}{llrrrrrr}
\toprule
& & \multicolumn{3}{c}{Position RMSE (m)} & \multicolumn{3}{c}{Velocity RMSE (m/s)} \\
\cmidrule(lr){3-5}\cmidrule(lr){6-8}
Training objective & Seed & 40k & 60k & 80k & 40k & 60k & 80k \\
\midrule
Noise prediction & 101 & 2.5074 & 2.5698 & 2.5015 & 47.954 & 48.945 & 47.584 \\
 & 202 & 2.4020 & 2.5721 & 2.3771 & 45.786 & 48.901 & 44.118 \\
 & 303 & 2.4914 & 2.6153 & 2.5936 & 47.020 & 49.597 & 48.587 \\
 & 404 & 2.0295 & 1.9983 & 2.3701 & 37.504 & 36.604 & 45.060 \\
 & 505 & 2.5597 & 2.4236 & 2.5768 & 47.300 & 45.162 & 49.067 \\
 & 606 & 2.4786 & 2.3882 & 2.2632 & 48.279 & 44.457 & 40.538 \\
\midrule
Linear flow matching & 101 & 0.1595 & 0.1037 & 0.0622 & 2.231 & 1.033 & 0.948 \\
 & 202 & 0.1605 & 0.0905 & 0.0547 & 2.324 & 1.297 & 0.884 \\
 & 303 & 0.1833 & 0.1312 & 0.0842 & 3.059 & 1.661 & 1.012 \\
 & 404 & 0.1242 & 0.0711 & 0.0550 & 1.425 & 0.977 & 0.893 \\
 & 505 & 0.2349 & 0.1351 & 0.0680 & 3.090 & 1.504 & 1.009 \\
 & 606 & 0.1375 & 0.1209 & 0.1097 & 1.662 & 1.304 & 0.981 \\
\bottomrule
\end{tabular}
\caption{Individual-seed finished-video errors for the 9.9M transformer in 2D, using direct weights and object-template tracking.}
\label{tab:generation-training-seeds-small}
\end{table}

\begin{table}[!htbp]
\centering
\small
\begin{tabular}{llrrrrrr}
\toprule
& & \multicolumn{3}{c}{Position RMSE (m)} & \multicolumn{3}{c}{Velocity RMSE (m/s)} \\
\cmidrule(lr){3-5}\cmidrule(lr){6-8}
Training objective & Seed & 40k & 60k & 80k & 40k & 60k & 80k \\
\midrule
Noise prediction & 101 & 2.0123 & 1.7595 & 1.8827 & 40.406 & 35.713 & 38.150 \\
 & 202 & 1.8808 & 1.7655 & 1.8311 & 38.103 & 35.842 & 37.174 \\
 & 303 & 0.8314 & 1.7539 & 1.2315 & 16.651 & 36.097 & 25.713 \\
\midrule
Linear flow matching & 101 & 0.0516 & 0.0444 & 0.0419 & 0.909 & 0.831 & 0.829 \\
 & 202 & 0.0466 & 0.0448 & 0.0431 & 0.840 & 0.837 & 0.829 \\
 & 303 & 0.0431 & 0.0419 & 0.0400 & 0.835 & 0.826 & 0.822 \\
\bottomrule
\end{tabular}
\caption{Individual-seed finished-video errors for the 156M transformer in 2D, using direct weights and object-template tracking.}
\label{tab:generation-training-seeds-large}
\end{table}

\begin{table}[!htbp]
\centering
\small
\begin{tabular}{lllrr}
\toprule
Transformer & Training objective & Quantity & 60k & 80k \\
\midrule
9.9M & Noise prediction & Position & -0.7 [-4.4, 3.0] & -2.0 [-8.8, 3.8] \\
 &  & Velocity & 0.1 [-4.3, 4.6] & -1.2 [-10.4, 7.5] \\
 & Linear flow matching & Position & 44.0 [29.0, 55.9] & 70.2 [50.7, 82.7] \\
 &  & Velocity & 66.7 [49.0, 78.2] & 89.4 [82.7, 93.7] \\
\midrule
156M & Noise prediction & Position & -32.3 [-111.9, 12.4] & -13.7 [-47.6, 6.6] \\
 &  & Velocity & -35.0 [-117.2, 11.6] & -16.3 [-53.8, 5.9] \\
 & Linear flow matching & Position & 26.8 [9.0, 48.9] & 46.7 [32.1, 64.0] \\
 &  & Velocity & 47.9 [5.1, 79.1] & 65.8 [31.3, 86.5] \\
\bottomrule
\end{tabular}
\caption{Percentage of the 40k-to-tracking-reference gap closed: seed means with approximate pointwise 95\% paired seed-and-scene bootstrap intervals. The 40k value is zero by definition.}
\label{tab:generation-progress-intervals}
\end{table}

\begin{table}[!htbp]
\centering\small
\setlength{\tabcolsep}{5pt}
\caption{Generated trajectories in four further settings. We compare the two
objectives within each row. Values average object-template RMSE across
three paired training seeds. The two constant-rate 2D transformers
appear in Table~\ref{tab:generation-training-budgets}.}
\label{tab:generated-trajectories-extensions}
\begin{tabular}{@{}llrrrr@{}}
\toprule
& & \multicolumn{2}{c}{Position (m)} & \multicolumn{2}{c}{Velocity (m/s)} \\
\cmidrule(lr){3-4}\cmidrule(lr){5-6}
Setting & Updates & Noise pred. & Flow match. & Noise pred. & Flow match. \\
\midrule
9.9M transformer (3D) & 40k & 1.6656 & 0.0590 & 35.4586 & 0.8644 \\
 & 60k & 1.5916 & 0.0474 & 33.9241 & 0.8185 \\
 & 80k & 1.1571 & 0.0463 & 23.9056 & 0.8010 \\
\midrule
9.5M U-Net (2D) & 40k & 1.9050 & 0.0580 & 35.0297 & 0.8462 \\
 & 60k & 1.8137 & 0.0536 & 34.1356 & 0.8490 \\
 & 80k & 1.7435 & 0.0481 & 33.4163 & 0.8251 \\
\midrule
9.9M lower cosine (2D) & 40k & 2.4604 & 0.1841 & 47.3243 & 2.6995 \\
 & 60k & 2.2535 & 0.1403 & 41.7025 & 1.9031 \\
 & 80k & 2.1491 & 0.1378 & 38.4637 & 1.9218 \\
\midrule
9.9M higher cosine (2D) & 40k & 2.4648 & 0.0532 & 46.1869 & 0.8875 \\
 & 60k & 2.4367 & 0.0425 & 44.9515 & 0.8452 \\
 & 80k & 2.3056 & 0.0405 & 41.7745 & 0.8353 \\
\bottomrule
\end{tabular}
\end{table}

\FloatBarrier
\subsection{Robustness of the Generation Comparison}
\label{app:generation-robustness}

\paragraph{How much of the gap is visible without a tracker?}
Across 192 held-out scenes per seed, mean image RMSE is 0.7316 for
noise prediction and 0.0189 for linear flow matching
(Table~\ref{tab:generation-image-robustness}). We compare the 156M
transformers at 80k updates using direct weights and three paired seeds
(101, 202 and 303). We score all sixteen generated frames on the
original $[-1,1]$ scale without clipping.

\paragraph{Could the objects simply be in the wrong place?}
We fit the two-disk renderer to each generated frame, letting both
centers move freely. Before retrieving the scores we fixed scenes
0--5, two per physical family, giving 36 clips across seeds and
objectives. Fitting reduces noise-prediction image RMSE from 0.6662 to
0.6650, compared with 0.0180 to 0.0123 for flow matching. Thus even
after repositioning the objects, substantial image error remains in
the noise-prediction videos.

We can also bound the error for \emph{any} pair of positions. Each
disk and its antialiased edge fit inside a $6\times6$ pixel box.
We drop the 72 pixels furthest in squared RGB distance from the black
background in each frame, retaining the original $64\times64\times3$
denominator. Even if both disks explained all the error in those
pixels, the remaining RMSE would be at least 0.6474 for noise prediction.

\paragraph{Independent localization.}
The renderer locates the known colors and radii by global search
followed by continuous least squares, independently in each frame.
It uses neither reference positions nor template tracks. Position RMSE
is 1.3914\,m for noise prediction and 0.0176\,m for flow matching.
The mean frame-to-frame displacements from the template and renderer
are 14.40 and 13.36 pixels for noise prediction, compared with 0.81
and 0.72 for flow matching. In degraded frames either estimator can
jump between detections. The image comparison above captures this
loss of scene fidelity independently of localization.

\begin{table}[htbp]
\centering
\caption{Generation measurements with and without object tracking for
the 156M models at 80k updates. All quantities are RMSE (lower is better).
The complete evaluation averages three seed-level RMSEs over 192 scenes
per seed; the fixed subset averages 18 per-clip RMSEs per objective.
Image errors use the original $[-1,1]$ pixel scale. Freely fitted
positions and the geometry-derived lower bound require no reference
object locations.}
\label{tab:generation-image-robustness}
\small
\begin{tabular}{lrr}
\toprule
Measurement & Noise prediction & Linear flow matching \\
\midrule
\multicolumn{3}{l}{\textit{Complete ordinary-scene evaluation: three seeds}}\\
Template position (m) & 1.6484 & 0.0417 \\
Template velocity (m/s) & 33.6788 & 0.8266 \\
Image error against reference & 0.7316 & 0.0189 \\
\midrule
\multicolumn{3}{l}{\textit{Fixed diagnostic subset: six scenes per seed, 36 clips total}}\\
Image error against reference & 0.6662 & 0.0180 \\
Image error after freely fitting positions & 0.6650 & 0.0123 \\
Lower bound on error to any two-disk image & 0.6474 & 0.0107 \\
Renderer-fit position (m) & 1.3914 & 0.0176 \\
Renderer-fit velocity (m/s) & 28.2349 & 0.1473 \\
\bottomrule
\end{tabular}
\end{table}

\paragraph{Sensitivity to the sampler.}
Following \citet{ma2024sitexploringflowdiffusionbased}, we vary the
solver and integration budget for a fixed pair of checkpoints.
We use FP32 inference on scenes 0--2 (one per family, seed 101) with
a new paired noise draw and the endpoint in
Appendix~\ref{app:sampling-protocol}. Relative to 100 Euler steps,
400 Euler steps reduce noise-prediction image RMSE by 4.6\% and 200
Heun steps by 5.9\%. Flow-matching RMSE stays below 0.019 throughout
(Table~\ref{tab:generation-sampling-robustness}).

\paragraph{Reconstruction in a single prediction.}
To examine the difference before integration errors accumulate, we
also give both models the same real videos corrupted at matched
signal-to-noise ratios \citep{gagneux2026trainingflowmatchingrole}.
Both reconstruct nearly clean inputs accurately. At the highest noise
level the first prediction already differs sharply in accuracy, with
image RMSE of 0.82042 for noise prediction and 0.01383 for flow matching.

\begin{table}[htbp]
\centering
\caption{Sampling refinement and single-prediction reconstruction for
the prespecified 156M checkpoint pair (seed 101, 80k updates), averaged
over three scenes. Image RMSE uses unclipped values on the $[-1,1]$
scale; lower is better. Sampling runs share initial noise and observed
frames. Network calls include the terminal clean-video estimate.
Single-prediction rows use corrupted real videos at matched
signal-to-noise levels, with $s$ denoting diffusion time as in
Section~\ref{sec:training-objectives}.}
\label{tab:generation-sampling-robustness}
\small
\begin{tabular}{lrrr}
\toprule
Sampling method & Network calls & Noise prediction & Linear flow matching \\
\midrule
Euler, 100 steps & 101 & 0.7482 & 0.0187 \\
Euler, 400 steps & 401 & 0.7140 & 0.0188 \\
Heun, 200 steps & 401 & 0.7037 & 0.0189 \\
\midrule
Single-prediction corruption level & & & \\
\midrule
$s=1.00000$ & 1 & 0.82042 & 0.01383 \\
$s=0.32385$ & 1 & 0.02237 & 0.01286 \\
$s=0.03528$ & 1 & 0.00677 & 0.00584 \\
$s=0.00119$ & 1 & 0.00208 & 0.00182 \\
\bottomrule
\end{tabular}
\end{table}

\clearpage
\paragraph{Do the training ingredients reproduce the generation gap?}
We compare the five 3D formulations from
Appendix~\ref{app:ingredient-results} on the same 192 held-out scenes,
using direct 80k weights, paired initial noise and three training seeds.
The four diffusion-scale formulations share the same sampling grid and
input scaling. We score the generated videos with the object-template
tracker and separately compare their pixels with the simulated frames.

With transport prediction fixed, switching to flow-matching weighting
reduces mean position RMSE by 77.5\% and velocity RMSE by 30.9\%.
Image RMSE falls from 0.0577 to 0.0208. All three errors fall in
each paired seed. Changing only the weighting under noise prediction
instead produces large reconstruction errors. Changing both ingredients
recovers nearly the entire trajectory and image advantage of linear
flow matching while retaining diffusion input scaling
(Table~\ref{tab:ingredient-video-3d}). The agreement between tracked
positions and direct image comparisons ties the improvement to the
generated videos themselves.

\newcommand{\dataingredientvideoThreedrows}{%
Noise prediction & 1.1571 & 23.9056 & 0.2432 \\
Target only & 0.1939 & 1.1692 & 0.0577 \\
Weighting only & 2.3540 & 50.7149 & 130.9255 \\
Target + weighting & 0.0436 & 0.8079 & 0.0208 \\
Linear flow matching & 0.0463 & 0.8010 & 0.0212 \\%
}

\begin{table}[!htbp]
\centering\small
\caption{Generation under the 3D training controls at 80k. We average
each RMSE over three seeds. Position and velocity use projected
trajectories. Image RMSE uses all RGB values without clipping,
including the large errors under weighting alone.}
\label{tab:ingredient-video-3d}
\begin{tabular}{@{}lrrr@{}}
\toprule
Formulation & Position (m) & Velocity (m/s) & Image RMSE \\
\midrule
\dataingredientvideoThreedrows
\bottomrule
\end{tabular}
\end{table}
\FloatBarrier

\subsection{Removal of Position-Associated Computation and Observed History}
\label{app:scene-information-removal}

\paragraph{How were position-associated heads identified?}
We screened all 32 heads in the 9.9M transformer using exponential
moving average (EMA) weights on development scenes. At sampling call
49 we held the noisy future fixed and changed the observed object
positions. We replaced each head's output to future tokens in turn,
before output projection, with its output under the changed history.
We ranked heads by the reduction in squared error relative to the
simulated change in position. We averaged ranks across three scene
families and two trackers (template and centroid), breaking ties
lexicographically. We fixed the top head for each objective, seed and
checkpoint before evaluating direct weights
(Table~\ref{tab:intervention-heads}).

\paragraph{Removal during generation.}
At 80k we zero the selected head's output to future tokens, repeat the
last observed image in place of the preceding four frames, or apply
both changes. A control zeros the next head in the same block. We
intervene between 50\% and 75\% of sampling, keeping scenes and initial
noise paired with the unmodified run. The six flow-matching seeds reuse
48 development and 48 confirmation scenes from earlier evaluations,
each set containing 16 scenes per family. These differ from the 192
scenes in Appendix~\ref{app:generation-training-budgets}.

On the confirmation scenes, position RMSE rises from 0.073\,m to
0.247\,m after removing the neighboring head and to 0.438\,m after
removing the selected head. Repeating the final frame gives 0.300\,m.
Combining history and selected-head removal produces the largest mean
error (0.553\,m). Selected-head and joint removal raise both errors
in every seed on both sets. History removal raises position error in
all runs and velocity error in all but one confirmation run
(Tables~\ref{tab:scene-information-removal-confirm}
and~\ref{tab:scene-information-removal-development}).

\begin{table}[htbp]
\centering\small
\caption{Frozen position-associated attention sites, shown as zero-based
block/head indices. The neighboring-head control uses $(h+1)\bmod4$ in
the same block. Sites were nominated before direct-weight evaluation.}
\label{tab:intervention-heads}
\begin{tabular}{rcccc}
\toprule
 & \multicolumn{2}{c}{Noise prediction} & \multicolumn{2}{c}{Flow matching} \\
\cmidrule(lr){2-3}\cmidrule(lr){4-5}
Seed & 40k & 80k & 40k & 80k \\
\midrule
101 & 7/1 & 7/1 & 5/0 & 6/1 \\
202 & 5/2 & 5/2 & 6/3 & 7/1 \\
303 & 7/0 & 4/3 & 3/3 & 7/3 \\
404 & 5/2 & 7/3 & 2/3 & 5/2 \\
505 & 7/0 & 7/3 & 5/1 & 7/2 \\
606 & 7/2 & 6/2 & 0/3 & 7/3 \\
\bottomrule
\end{tabular}
\end{table}

\begin{table}[htbp]
  \centering
  \small
  \caption{Removal interventions in the 9.9M linear flow-matching model at
  80k updates: confirmation scenes. Object-template RMSE for each training
  seed and the mean across six seeds. Lower is better.}
  \label{tab:scene-information-removal-confirm}
  \begin{tabular}{@{}llrrrrrrr@{}}
    \toprule
    Condition & Quantity & 101 & 202 & 303 & 404 & 505 & 606 & Mean \\
    \midrule
    Unmodified & Position (m) & 0.058 & 0.053 & 0.090 & 0.054 & 0.064 & 0.120 & 0.073 \\
     & Velocity (m/s) & 0.877 & 0.877 & 1.155 & 0.892 & 0.887 & 1.190 & 0.980 \\
    \addlinespace
    Position attention & Position (m) & 0.200 & 0.411 & 0.484 & 0.367 & 0.723 & 0.446 & 0.438 \\
     & Velocity (m/s) & 3.668 & 5.845 & 8.088 & 6.684 & 13.249 & 6.414 & 7.325 \\
    \addlinespace
    Observed history & Position (m) & 0.269 & 0.334 & 0.268 & 0.296 & 0.375 & 0.261 & 0.300 \\
     & Velocity (m/s) & 1.954 & 2.680 & 2.233 & 1.224 & 5.442 & 1.102 & 2.439 \\
    \addlinespace
    Position + history & Position (m) & 0.388 & 0.604 & 0.438 & 0.525 & 0.781 & 0.582 & 0.553 \\
     & Velocity (m/s) & 5.313 & 9.261 & 8.081 & 7.569 & 13.985 & 8.757 & 8.828 \\
    \addlinespace
    Neighboring attention & Position (m) & 0.121 & 0.445 & 0.535 & 0.086 & 0.168 & 0.127 & 0.247 \\
     & Velocity (m/s) & 1.757 & 8.151 & 9.783 & 1.328 & 2.678 & 1.423 & 4.187 \\
    \bottomrule
  \end{tabular}
\end{table}

\begin{table}[htbp]
  \centering
  \small
  \caption{Removal interventions in the 9.9M linear flow-matching model at
  80k updates: development scenes. Object-template RMSE for each training
  seed and the mean across six seeds. Lower is better.}
  \label{tab:scene-information-removal-development}
  \begin{tabular}{@{}llrrrrrrr@{}}
    \toprule
    Condition & Quantity & 101 & 202 & 303 & 404 & 505 & 606 & Mean \\
    \midrule
    Unmodified & Position (m) & 0.059 & 0.055 & 0.075 & 0.056 & 0.059 & 0.098 & 0.067 \\
     & Velocity (m/s) & 0.897 & 0.904 & 0.980 & 0.877 & 0.884 & 0.939 & 0.913 \\
    \addlinespace
    Position attention & Position (m) & 0.146 & 0.309 & 0.526 & 0.394 & 0.751 & 0.427 & 0.426 \\
     & Velocity (m/s) & 2.271 & 4.662 & 7.867 & 7.506 & 13.990 & 6.438 & 7.122 \\
    \addlinespace
    Observed history & Position (m) & 0.231 & 0.306 & 0.213 & 0.296 & 0.306 & 0.222 & 0.262 \\
     & Velocity (m/s) & 2.024 & 2.112 & 1.119 & 2.342 & 3.285 & 1.189 & 2.012 \\
    \addlinespace
    Position + history & Position (m) & 0.387 & 0.594 & 0.495 & 0.487 & 0.774 & 0.480 & 0.536 \\
     & Velocity (m/s) & 5.982 & 9.463 & 8.117 & 8.365 & 14.358 & 7.577 & 8.977 \\
    \addlinespace
    Neighboring attention & Position (m) & 0.102 & 0.387 & 0.558 & 0.107 & 0.089 & 0.115 & 0.226 \\
     & Velocity (m/s) & 1.608 & 7.183 & 10.093 & 1.765 & 1.307 & 1.224 & 3.863 \\
    \bottomrule
  \end{tabular}
\end{table}

\FloatBarrier
\subsection{Contribution Transfers Across Training Checkpoints}
\label{app:contribution-transfers}

We ask whether the contribution of a given computation changes during
training. At checkpoint $m$ we evaluate the usual prediction $f_m$ and
the prediction $f_m^I$ with intervention $I$ on the same noisy video,
time and observed prefix. Their difference is the contribution removed
by $I$. We replace it with the corresponding contribution from the other
checkpoint of the same run,
\begin{align}
  C_m^I &= f_m-f_m^I,\\
  f_{\mathrm{recipient}}^{\mathrm{transfer}}
    &= f_{\mathrm{recipient}}-C_{\mathrm{recipient}}^I
       +C_{\mathrm{donor}}^I.
  \label{eq:generative-contribution-transfer}
\end{align}
We exchange contributions between 40k and 80k in both 9.9M
transformers, using the paired seeds, scenes and sampling window of
Appendix~\ref{app:scene-information-removal}. At each intervened step
we recompute both contributions on the recipient's current noisy video.
The joint intervention suppresses the selected head and repeats the
final observed frame. Outside the window the recipient samples normally.

\paragraph{Does the direction of the change matter?}
A control scrambles the signs of
$C_{\mathrm{donor}}^I-C_{\mathrm{recipient}}^I$ with a fixed pattern
per scene. This preserves the magnitude of the change at a shared input
while altering its direction. The two sampling paths can then diverge.
In every flow-matching confirmation seed, the later joint contribution
reduces both errors in the earlier model relative to the native and
scrambled runs. The reverse transfer raises both errors. Development
scenes reproduce the comparison with native generation in all six
seeds. For one seed, the scrambled forward transfer yields lower
position error than the actual transfer. Under noise prediction the
later joint contribution increases both mean errors in the earlier model
(Tables~\ref{tab:joint-contribution-transfer-confirm}
and~\ref{tab:joint-contribution-transfer-development}).

\begin{figure}[htbp]
  \centering
  \includegraphics[width=\linewidth]{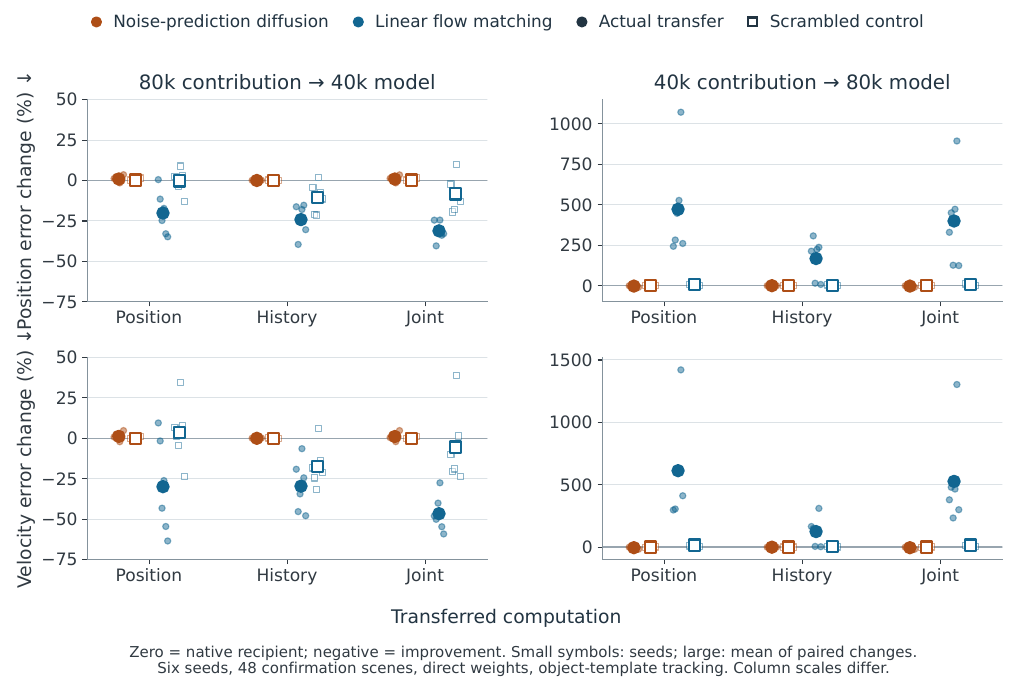}
\caption{Exchanging individual and joint contributions in the 9.9M
  transformers on 48 confirmation scenes. Small symbols show percentage
  changes in each seed's RMSE. Large symbols average these changes.
  Circles show transfers and open squares their scrambled controls.
  Negative values indicate improvement. The columns use different scales.}
  \label{fig:contribution-transfers}
\end{figure}

\paragraph{Comparing effect sizes.}
Table~\ref{tab:joint-contribution-transfer-summary} reports
$100(\overline E_{\mathrm{transfer}}/\overline E_{\mathrm{native}}-1)$,
where $\overline E$ is mean RMSE across seeds. Negative changes indicate
improvement. Figure~\ref{fig:contribution-transfers} shows how the
effects vary across seeds. These exchanges measure changes in sampling
predictions. Appendix~\ref{app:representation-decoder} separates the
features supplied to the decoder from how it uses them.

\begin{table}[htbp]
  \centering
  \small
  \caption{Joint position/history transfers in the 9.9M transformers on
  confirmation scenes. Object-template RMSE for each training seed and the
  mean across seeds. The donor is the opposite checkpoint (40k or 80k).
  Scrambled controls match the proposed perturbation norm at a shared state.
  Lower is better.}
  \label{tab:joint-contribution-transfer-confirm}
  \begin{tabular}{@{}lllrrrrrrr@{}}
    \toprule
    Recipient & Condition & Quantity & 101 & 202 & 303 & 404 & 505 & 606 & Mean \\
    \midrule
    \multicolumn{10}{l}{Linear flow matching} \\
    40k & Unmodified & Position (m) & 0.151 & 0.188 & 0.190 & 0.130 & 0.197 & 0.201 & 0.176 \\
    40k & Unmodified & Velocity (m/s) & 1.947 & 2.755 & 3.081 & 1.325 & 2.846 & 3.344 & 2.549 \\
    40k & Transfer & Position (m) & 0.114 & 0.112 & 0.132 & 0.098 & 0.130 & 0.135 & 0.120 \\
    40k & Transfer & Velocity (m/s) & 1.013 & 1.375 & 1.847 & 0.961 & 1.291 & 1.367 & 1.309 \\
    40k & Scrambled & Position (m) & 0.147 & 0.151 & 0.156 & 0.143 & 0.184 & 0.175 & 0.159 \\
    40k & Scrambled & Velocity (m/s) & 1.755 & 2.185 & 2.498 & 1.840 & 2.887 & 2.561 & 2.288 \\
    \addlinespace
    80k & Unmodified & Position (m) & 0.058 & 0.053 & 0.090 & 0.054 & 0.064 & 0.120 & 0.073 \\
    80k & Unmodified & Velocity (m/s) & 0.877 & 0.877 & 1.155 & 0.892 & 0.887 & 1.190 & 0.980 \\
    80k & Transfer & Position (m) & 0.251 & 0.294 & 0.205 & 0.309 & 0.640 & 0.269 & 0.328 \\
    80k & Transfer & Velocity (m/s) & 4.204 & 5.084 & 3.857 & 5.044 & 12.449 & 4.762 & 5.900 \\
    80k & Scrambled & Position (m) & 0.065 & 0.057 & 0.089 & 0.060 & 0.073 & 0.122 & 0.078 \\
    80k & Scrambled & Velocity (m/s) & 1.003 & 1.004 & 1.264 & 1.076 & 1.188 & 1.243 & 1.130 \\
    \midrule
    \multicolumn{10}{l}{Noise-prediction diffusion} \\
    40k & Unmodified & Position (m) & 2.482 & 2.382 & 2.449 & 2.029 & 2.526 & 2.427 & 2.382 \\
    40k & Unmodified & Velocity (m/s) & 46.914 & 45.145 & 45.943 & 37.387 & 46.237 & 46.266 & 44.649 \\
    40k & Transfer & Position (m) & 2.514 & 2.433 & 2.457 & 1.999 & 2.520 & 2.512 & 2.406 \\
    40k & Transfer & Velocity (m/s) & 47.136 & 46.119 & 46.483 & 36.625 & 46.294 & 48.481 & 45.190 \\
    40k & Scrambled & Position (m) & 2.489 & 2.381 & 2.462 & 2.016 & 2.519 & 2.465 & 2.389 \\
    40k & Scrambled & Velocity (m/s) & 46.921 & 44.973 & 46.165 & 37.166 & 46.069 & 46.763 & 44.676 \\
    \addlinespace
    80k & Unmodified & Position (m) & 2.440 & 2.260 & 2.565 & 2.329 & 2.537 & 2.185 & 2.386 \\
    80k & Unmodified & Velocity (m/s) & 46.608 & 41.618 & 47.205 & 43.245 & 48.225 & 37.658 & 44.093 \\
    80k & Transfer & Position (m) & 2.425 & 2.124 & 2.563 & 2.330 & 2.549 & 1.975 & 2.328 \\
    80k & Transfer & Velocity (m/s) & 46.424 & 37.983 & 47.180 & 43.293 & 48.388 & 31.387 & 42.443 \\
    80k & Scrambled & Position (m) & 2.440 & 2.267 & 2.569 & 2.321 & 2.536 & 2.225 & 2.393 \\
    80k & Scrambled & Velocity (m/s) & 46.335 & 41.787 & 47.247 & 42.896 & 48.272 & 38.656 & 44.199 \\
    \bottomrule
  \end{tabular}
\end{table}

\begin{table}[htbp]
  \centering
  \small
  \caption{Joint position/history transfers in the 9.9M transformers on
  development scenes. Object-template RMSE for each training seed and the
  mean across seeds. The donor is the opposite checkpoint (40k or 80k).
  Scrambled controls match the proposed perturbation norm at a shared state.
  Lower is better.}
  \label{tab:joint-contribution-transfer-development}
  \begin{tabular}{@{}lllrrrrrrr@{}}
    \toprule
    Recipient & Condition & Quantity & 101 & 202 & 303 & 404 & 505 & 606 & Mean \\
    \midrule
    \multicolumn{10}{l}{Linear flow matching} \\
    40k & Unmodified & Position (m) & 0.163 & 0.214 & 0.220 & 0.153 & 0.258 & 0.186 & 0.199 \\
    40k & Unmodified & Velocity (m/s) & 1.841 & 3.249 & 4.226 & 2.465 & 3.991 & 3.149 & 3.153 \\
    40k & Transfer & Position (m) & 0.125 & 0.100 & 0.162 & 0.097 & 0.151 & 0.121 & 0.126 \\
    40k & Transfer & Velocity (m/s) & 1.479 & 1.266 & 2.100 & 0.964 & 1.450 & 1.374 & 1.439 \\
    40k & Scrambled & Position (m) & 0.167 & 0.148 & 0.159 & 0.132 & 0.251 & 0.141 & 0.166 \\
    40k & Scrambled & Velocity (m/s) & 1.860 & 2.042 & 2.427 & 1.760 & 3.618 & 1.863 & 2.262 \\
    \addlinespace
    80k & Unmodified & Position (m) & 0.059 & 0.055 & 0.075 & 0.056 & 0.059 & 0.098 & 0.067 \\
    80k & Unmodified & Velocity (m/s) & 0.897 & 0.904 & 0.980 & 0.877 & 0.884 & 0.939 & 0.913 \\
    80k & Transfer & Position (m) & 0.279 & 0.305 & 0.229 & 0.352 & 0.727 & 0.354 & 0.375 \\
    80k & Transfer & Velocity (m/s) & 4.953 & 5.767 & 3.241 & 6.296 & 13.725 & 6.199 & 6.697 \\
    80k & Scrambled & Position (m) & 0.064 & 0.057 & 0.086 & 0.061 & 0.077 & 0.101 & 0.074 \\
    80k & Scrambled & Velocity (m/s) & 0.998 & 0.991 & 1.208 & 1.040 & 1.310 & 1.046 & 1.099 \\
    \midrule
    \multicolumn{10}{l}{Noise-prediction diffusion} \\
    40k & Unmodified & Position (m) & 2.535 & 2.427 & 2.513 & 2.037 & 2.600 & 2.507 & 2.437 \\
    40k & Unmodified & Velocity (m/s) & 48.468 & 45.409 & 46.686 & 37.638 & 48.479 & 48.098 & 45.796 \\
    40k & Transfer & Position (m) & 2.574 & 2.461 & 2.519 & 2.029 & 2.602 & 2.603 & 2.465 \\
    40k & Transfer & Velocity (m/s) & 49.198 & 45.998 & 46.944 & 37.558 & 48.547 & 49.700 & 46.324 \\
    40k & Scrambled & Position (m) & 2.525 & 2.419 & 2.499 & 2.044 & 2.609 & 2.510 & 2.434 \\
    40k & Scrambled & Velocity (m/s) & 48.236 & 45.621 & 46.427 & 37.887 & 48.713 & 48.102 & 45.831 \\
    \addlinespace
    80k & Unmodified & Position (m) & 2.531 & 2.389 & 2.635 & 2.375 & 2.645 & 2.405 & 2.497 \\
    80k & Unmodified & Velocity (m/s) & 47.249 & 43.462 & 48.893 & 45.068 & 50.102 & 41.950 & 46.121 \\
    80k & Transfer & Position (m) & 2.509 & 2.261 & 2.630 & 2.394 & 2.659 & 2.196 & 2.442 \\
    80k & Transfer & Velocity (m/s) & 47.161 & 40.280 & 48.194 & 45.090 & 50.306 & 36.977 & 44.668 \\
    80k & Scrambled & Position (m) & 2.531 & 2.390 & 2.631 & 2.366 & 2.642 & 2.416 & 2.496 \\
    80k & Scrambled & Velocity (m/s) & 47.064 & 43.554 & 48.657 & 44.761 & 50.073 & 43.065 & 46.196 \\
    \bottomrule
  \end{tabular}
\end{table}

\FloatBarrier
\subsection{History Transfers Across Configurations}
\label{app:generative-use-configurations}

Repeating the final observed frame defines the same history intervention
across architectures without needing to match attention heads. We use
three paired seeds per setting (101, 202 and 303), 48 development and
48 confirmation scenes, and the same direct weights, intervention
window and sign control as in Appendix~\ref{app:contribution-transfers}.
For each seed we compute $100(E_{\mathrm{transfer}}/E_{\mathrm{native}}-1)$
relative to the unmodified recipient. Table~\ref{tab:history-transfer-all}
averages these paired changes.

\paragraph{Transfer across settings.}
On confirmation scenes the later flow-matching contribution lowers
earlier position error in all three seeds in the 156M transformer,
U-Net, higher-rate recipe and 3D environment. The reverse transfer
raises error in all three seeds in each setting. In 3D, for example,
the forward transfer reduces position RMSE by 2.43\% while scrambling
increases it by 2.22\%. The reverse transfer increases it by 83.39\%.
At the lower learning rate, two forward transfers improve position
accuracy and the third increases error by 12.31\%. Velocity effects
vary more across seeds.

The larger noise-prediction transformer also benefits from the later
history contribution in two seeds for position and all three for
velocity. In the noise-prediction U-Net the forward transfer improves
both quantities in every seed and the reverse transfer worsens both.

{\footnotesize
\setlength{\tabcolsep}{3pt}
\setlength{\LTcapwidth}{\textwidth}
\begin{longtable}{@{}llrrrrr@{}}
\caption{Changing the history contribution. Each entry gives the percentage change in position / velocity RMSE relative to the unmodified recipient. Negative values indicate improvement. The first three columns of results show the actual transfer by training seed. The last two columns compare mean changes for the actual and sign-scrambled transfers.}\label{tab:history-transfer-all}\label{tab:history-transfer-scale156}\label{tab:history-transfer-unet}\label{tab:history-transfer-recipe-cosine-low}\label{tab:history-transfer-recipe-cosine-high} \\
\toprule
Objective & Donor $\to$ recipient & 101 & 202 & 303 & Mean & Scrambled \\
\midrule
\endfirsthead
\multicolumn{7}{l}{\textit{Table \thetable{} continued. Percentage change in position / velocity RMSE.}} \\
\toprule
Objective & Donor $\to$ recipient & 101 & 202 & 303 & Mean & Scrambled \\
\midrule
\endhead
\midrule
\multicolumn{7}{r}{\textit{Continued on next page}} \\
\endfoot
\bottomrule
\endlastfoot
\multicolumn{7}{@{}l}{\textit{156M transformer --- confirmation}} \\*
Flow matching & 80k $\to$ 40k & -4.64 / -0.34 & -0.80 / -0.31 & -2.26 / +0.13 & -2.57 / -0.17 & +0.79 / +1.81 \\*
Flow matching & 40k $\to$ 80k & +7.69 / +0.05 & +7.26 / +0.63 & +5.32 / +0.31 & +6.76 / +0.33 & +0.80 / +0.26 \\*
Noise pred. & 80k $\to$ 40k & +0.05 / -0.32 & -1.17 / -1.22 & -10.47 / -12.09 & -3.86 / -4.54 & -0.43 / -0.20 \\*
Noise pred. & 40k $\to$ 80k & +4.11 / +4.79 & +4.21 / +2.04 & +13.91 / +13.48 & +7.41 / +6.77 & -0.30 / -0.42 \\
\addlinespace[3pt]
\multicolumn{7}{@{}l}{\textit{9.5M U-Net --- confirmation}} \\*
Flow matching & 80k $\to$ 40k & -4.26 / -0.20 & -2.17 / +0.64 & -24.47 / -9.19 & -10.30 / -2.92 & +0.20 / +0.09 \\*
Flow matching & 40k $\to$ 80k & +2.31 / -0.75 & +3.12 / -1.07 & +57.50 / +6.80 & +20.98 / +1.66 & +0.03 / -0.09 \\*
Noise pred. & 80k $\to$ 40k & -2.27 / -2.37 & -0.05 / -0.31 & -1.51 / -2.34 & -1.28 / -1.67 & +0.16 / -0.07 \\*
Noise pred. & 40k $\to$ 80k & +2.29 / +1.96 & +0.31 / +1.04 & +1.24 / +1.62 & +1.28 / +1.54 & +0.06 / +0.08 \\
\addlinespace[3pt]
\multicolumn{7}{@{}l}{\textit{Lower cosine rate --- confirmation}} \\*
Flow matching & 80k $\to$ 40k & -11.04 / -26.62 & -12.13 / -25.17 & +12.31 / +24.74 & -3.62 / -9.02 & -0.32 / +1.44 \\*
Flow matching & 40k $\to$ 80k & +28.07 / +31.32 & +24.46 / +37.43 & +7.65 / +12.05 & +20.06 / +26.93 & +1.82 / +9.25 \\*
Noise pred. & 80k $\to$ 40k & +0.31 / +0.30 & +0.05 / +0.02 & +0.18 / +0.18 & +0.18 / +0.17 & +0.06 / -0.04 \\*
Noise pred. & 40k $\to$ 80k & -0.08 / -0.92 & +0.58 / +1.22 & -0.07 / -1.04 & +0.14 / -0.25 & +0.29 / 0.00 \\
\addlinespace[3pt]
\multicolumn{7}{@{}l}{\textit{Higher cosine rate --- confirmation}} \\*
Flow matching & 80k $\to$ 40k & -4.25 / -0.38 & -6.61 / -0.13 & -8.99 / -2.74 & -6.62 / -1.08 & +4.26 / +6.91 \\*
Flow matching & 40k $\to$ 80k & +57.20 / +11.91 & +28.52 / +0.74 & +35.16 / +4.53 & +40.29 / +5.73 & +2.61 / +3.60 \\*
Noise pred. & 80k $\to$ 40k & +0.02 / -0.01 & +0.06 / +0.28 & +0.24 / -0.08 & +0.11 / +0.06 & +0.10 / -0.11 \\*
Noise pred. & 40k $\to$ 80k & 0.00 / 0.00 & +0.26 / -0.50 & -0.29 / +0.33 & -0.01 / -0.06 & -0.01 / -0.30 \\
\addlinespace[3pt]
\multicolumn{7}{@{}l}{\textit{3D environment --- confirmation}} \\*
Flow matching & 80k $\to$ 40k & -0.21 / -1.90 & -2.27 / -3.93 & -4.82 / -2.83 & -2.43 / -2.89 & +2.22 / +6.38 \\*
Flow matching & 40k $\to$ 80k & +59.40 / +25.87 & +163.26 / +89.56 & +27.51 / +1.15 & +83.39 / +38.86 & +2.10 / +3.54 \\*
Noise pred. & 80k $\to$ 40k & +0.01 / 0.00 & -0.28 / -0.16 & 0.00 / +0.10 & -0.09 / -0.02 & -0.07 / -0.15 \\*
Noise pred. & 40k $\to$ 80k & +0.12 / -0.06 & -0.29 / +0.10 & -0.23 / -0.30 & -0.13 / -0.09 & -0.02 / +0.02 \\
\addlinespace[3pt]
\multicolumn{7}{@{}l}{\textit{156M transformer --- development}} \\*
Flow matching & 80k $\to$ 40k & -2.90 / -1.13 & -0.70 / -0.31 & -0.15 / -0.86 & -1.25 / -0.77 & +0.56 / +1.25 \\*
Flow matching & 40k $\to$ 80k & +15.24 / +1.83 & +11.05 / +1.46 & +5.30 / -0.60 & +10.53 / +0.90 & +1.06 / +0.06 \\*
Noise pred. & 80k $\to$ 40k & -1.23 / -1.90 & -0.79 / -1.37 & -4.04 / -3.88 & -2.02 / -2.38 & -0.13 / -0.39 \\*
Noise pred. & 40k $\to$ 80k & +3.24 / +3.83 & +1.99 / +2.42 & +13.88 / +10.76 & +6.37 / +5.67 & +0.52 / +0.44 \\
\addlinespace[3pt]
\multicolumn{7}{@{}l}{\textit{9.5M U-Net --- development}} \\*
Flow matching & 80k $\to$ 40k & -2.44 / +0.38 & -14.30 / -1.80 & -0.12 / +1.68 & -5.62 / +0.09 & -0.01 / +0.71 \\*
Flow matching & 40k $\to$ 80k & +2.60 / -1.10 & +6.83 / -0.54 & +23.87 / +13.67 & +11.10 / +4.01 & -0.26 / -0.18 \\*
Noise pred. & 80k $\to$ 40k & -1.15 / -1.12 & -0.03 / +0.72 & -0.88 / -1.22 & -0.69 / -0.54 & -0.28 / -0.48 \\*
Noise pred. & 40k $\to$ 80k & +1.33 / +2.11 & +0.67 / +0.66 & +0.73 / +0.45 & +0.91 / +1.07 & -0.09 / -0.11 \\
\addlinespace[3pt]
\multicolumn{7}{@{}l}{\textit{Lower cosine rate --- development}} \\*
Flow matching & 80k $\to$ 40k & -1.10 / -0.06 & -4.57 / -12.73 & +2.07 / +16.51 & -1.20 / +1.24 & -4.86 / -8.52 \\*
Flow matching & 40k $\to$ 80k & +5.84 / +4.21 & +27.16 / +20.26 & -2.44 / -10.18 & +10.19 / +4.76 & -0.21 / -0.63 \\*
Noise pred. & 80k $\to$ 40k & +0.08 / +0.24 & +0.01 / +0.18 & -0.11 / -0.12 & -0.01 / +0.10 & +0.04 / +0.12 \\*
Noise pred. & 40k $\to$ 80k & -0.27 / +0.62 & +0.18 / -0.15 & -0.37 / -1.35 & -0.15 / -0.29 & +0.10 / +0.56 \\
\addlinespace[3pt]
\multicolumn{7}{@{}l}{\textit{Higher cosine rate --- development}} \\*
Flow matching & 80k $\to$ 40k & -3.18 / -1.49 & -8.75 / -3.61 & -29.49 / -14.46 & -13.81 / -6.52 & -1.53 / +8.46 \\*
Flow matching & 40k $\to$ 80k & +78.04 / +16.29 & +36.24 / +3.70 & +42.78 / +9.39 & +52.35 / +9.79 & +4.17 / +4.59 \\*
Noise pred. & 80k $\to$ 40k & -0.03 / -0.02 & +0.04 / -0.10 & +0.01 / -0.26 & +0.01 / -0.12 & -0.01 / -0.11 \\*
Noise pred. & 40k $\to$ 80k & 0.00 / 0.00 & -0.24 / +0.27 & +0.06 / +0.62 & -0.06 / +0.30 & -0.06 / +0.04 \\
\addlinespace[3pt]
\multicolumn{7}{@{}l}{\textit{3D environment --- development}} \\*
Flow matching & 80k $\to$ 40k & -3.66 / -1.11 & -1.95 / -3.12 & -8.55 / -3.08 & -4.72 / -2.44 & +1.60 / +4.88 \\*
Flow matching & 40k $\to$ 80k & +32.72 / +2.89 & +174.08 / +62.87 & +27.51 / +0.16 & +78.10 / +21.97 & +1.57 / +2.68 \\*
Noise pred. & 80k $\to$ 40k & -0.06 / -0.07 & +0.89 / +1.11 & +0.02 / +0.12 & +0.28 / +0.39 & 0.00 / -0.03 \\*
Noise pred. & 40k $\to$ 80k & -0.02 / -0.78 & +0.29 / +0.53 & -0.21 / -0.34 & +0.02 / -0.20 & +0.30 / +0.39 \\
\addlinespace[3pt]
\end{longtable}
}

\subsection{Separating Representation and Decoder Changes}
\label{app:representation-decoder}

We combine layers from the 40k and 80k checkpoints of each training
run. Each backbone retains its original two 48-scene sets and paired
noise draws. We compute RMSE over all 96 scenes within a seed, then
average across six transformer or three U-Net seeds. We use direct
weights and pass hidden tensors unchanged between checkpoints.

\paragraph{Where do we split each model?}
In the 9.9M transformer the source supplies all tokens after block 7,
including observed-frame tokens. The decoder applies final normalization,
timestep modulation and the output projection. In the 9.5M U-Net the
source supplies the output of block 4 and the decoder applies group
normalization, SiLU and the $1\times1$ output convolution. For the earlier transformer split we transfer the output of block 3.
For the earlier U-Net split we transfer the bottleneck (block 2) and
both encoder skip tensors.
Block indices start at zero.

\paragraph{Complete videos.}
Holding each combination fixed throughout sampling yields the
individual results in Table~\ref{tab:representation-decoder-seeds}.
With the earlier decoder, later final features lower both errors in
all six transformer seeds and raise both in all three U-Net seeds.
Moving the split to the U-Net bottleneck reverses the latter result.
Later features now improve both errors in all three seeds, locating
useful changes upstream of the final decoding step. In the transformer,
both exchanges at block 3 worsen accuracy in every seed
(Table~\ref{tab:representation-decoder-controls}).

\paragraph{Identical features, different decoders.}
Once the decoder changes, the next noisy video can also change. To
isolate the immediate effect of decoding, we take the noisy input at
calls 49 and 74 from each native sampling path. We compute a hidden
tensor once and pass it unchanged to both decoders
(Table~\ref{tab:decoder-fixed}). Across both calls and paths, the
later transformer decoder reduces mean position and velocity error
with later features and increases both errors with earlier features.

For the U-Net, the later decoder improves both estimates with the
earlier features at call 49 on the 40k path in all three seeds.
The mean effect reverses on the 80k path, and effects vary at call 74.
The gain from changing the decoder thus depends on both the features
it receives and the stage of sampling.

\begin{table}[!htbp]
\centering\small
\setlength{\tabcolsep}{5pt}
\caption{Changing only the decoder in linear flow matching. Each row passes
one fixed hidden tensor to two decoders. The \emph{path} column identifies the checkpoint
that produced the noisy video. The \emph{features} column identifies
the checkpoint that encoded it. Entries give mean RMSE of the clean-video estimate.
$\Delta$ is the paired change from the 40k to the 80k decoder in the
same units. Negative values indicate improvement.}
\label{tab:decoder-fixed}
\begin{tabular}{@{}cllrrrrrr@{}}
\toprule
& & & \multicolumn{3}{c}{Position (m)} & \multicolumn{3}{c}{Velocity (m/s)} \\
\cmidrule(lr){4-6}\cmidrule(lr){7-9}
Call & Path & Features & 40k & 80k & $\Delta$ & 40k & 80k & $\Delta$ \\
\midrule
\multicolumn{9}{@{}l}{\textit{9.9M transformer (6 seeds)}} \\
49 & 40k & 40k & 0.1280 & 0.1441 & +0.0161 & 1.2660 & 1.8670 & +0.6010 \\
49 & 40k & 80k & 0.0923 & 0.0838 & -0.0085 & 1.1378 & 0.8794 & -0.2584 \\
49 & 80k & 40k & 0.0777 & 0.0871 & +0.0094 & 0.9957 & 1.2744 & +0.2787 \\
49 & 80k & 80k & 0.0678 & 0.0666 & -0.0012 & 0.8981 & 0.8563 & -0.0418 \\
\addlinespace
74 & 40k & 40k & 0.1831 & 0.2038 & +0.0207 & 2.8116 & 3.4678 & +0.6562 \\
74 & 40k & 80k & 0.1695 & 0.1642 & -0.0054 & 2.4392 & 2.2500 & -0.1893 \\
74 & 80k & 40k & 0.0709 & 0.0745 & +0.0035 & 0.9654 & 1.1097 & +0.1443 \\
74 & 80k & 80k & 0.0704 & 0.0697 & -0.0007 & 0.9654 & 0.9352 & -0.0303 \\
\midrule
\multicolumn{9}{@{}l}{\textit{9.5M U-Net (3 seeds)}} \\
49 & 40k & 40k & 0.0715 & 0.0653 & -0.0062 & 1.0646 & 0.9456 & -0.1189 \\
49 & 40k & 80k & 0.0565 & 0.0554 & -0.0011 & 0.8529 & 0.8364 & -0.0165 \\
49 & 80k & 40k & 0.0522 & 0.0534 & +0.0013 & 0.8232 & 0.8482 & +0.0249 \\
49 & 80k & 80k & 0.0502 & 0.0500 & -0.0002 & 0.8230 & 0.8225 & -0.0005 \\
\addlinespace
74 & 40k & 40k & 0.0721 & 0.0774 & +0.0053 & 0.9830 & 1.1300 & +0.1470 \\
74 & 40k & 80k & 0.0926 & 0.0788 & -0.0138 & 1.2467 & 1.3678 & +0.1211 \\
74 & 80k & 40k & 0.0532 & 0.0529 & -0.0003 & 0.8392 & 0.8369 & -0.0022 \\
74 & 80k & 80k & 0.0585 & 0.0529 & -0.0056 & 1.0697 & 0.8452 & -0.2246 \\
\bottomrule
\end{tabular}
\end{table}

\begin{table}[!htbp]
\centering
\small
\setlength{\tabcolsep}{5pt}
\caption{Position / velocity RMSE (m / m/s) for the final split in each
flow-matching run. Columns give the feature and decoder checkpoints in
thousands of updates. Each seed pools 96 scenes. Table~\ref{tab:representation-decoder}
reports the means.}
\label{tab:representation-decoder-seeds}
\begin{tabular}{@{}llrrrr@{}}
\toprule
Backbone & Seed & 40 / 40 & 40 / 80 & 80 / 40 & 80 / 80 \\
\midrule
Transformer & 101 & 0.157 / 1.895 & 0.229 / 3.926 & 0.070 / 1.101 & 0.059 / 0.887 \\
Transformer & 202 & 0.201 / 3.012 & 0.201 / 2.898 & 0.061 / 1.018 & 0.054 / 0.891 \\
Transformer & 303 & 0.205 / 3.698 & 0.189 / 3.261 & 0.119 / 2.246 & 0.083 / 1.071 \\
Transformer & 404 & 0.142 / 1.979 & 0.131 / 1.483 & 0.057 / 0.923 & 0.055 / 0.885 \\
Transformer & 505 & 0.229 / 3.466 & 0.188 / 2.319 & 0.160 / 3.220 & 0.062 / 0.886 \\
Transformer & 606 & 0.194 / 3.248 & 0.206 / 3.384 & 0.115 / 1.227 & 0.109 / 1.072 \\
\midrule
U-Net & 101 & 0.060 / 0.831 & 0.059 / 0.830 & 0.072 / 1.151 & 0.050 / 0.826 \\
U-Net & 202 & 0.072 / 0.904 & 0.063 / 0.846 & 0.141 / 2.851 & 0.054 / 0.826 \\
U-Net & 303 & 0.073 / 0.902 & 0.066 / 0.858 & 0.087 / 1.241 & 0.056 / 0.868 \\
\bottomrule
\end{tabular}\par\smallskip
\begin{minipage}{0.94\linewidth}
\footnotesize
In the same column order, image RMSE is 0.0587, 0.0843, 0.1007 and
0.0376 for the transformer and 0.0304, 0.0407, 0.0420 and 0.0242 for the
U-Net. Both hybrids increase image error even where trajectory error falls.
\end{minipage}
\end{table}

\begin{table*}[t]
\centering
\small
\setlength{\tabcolsep}{5pt}
\caption{Earlier-layer exchanges and noise-prediction controls. Each cell gives mean position / velocity RMSE in m / m/s. Column labels denote representation checkpoint / downstream checkpoint (in thousands of updates). Earlier cuts follow transformer block 3 or the U-Net bottleneck, including both encoder skips. Final cuts match Table~\ref{tab:representation-decoder}.}
\label{tab:representation-decoder-controls}
\begin{tabular}{@{}llrrrr@{}}
\toprule
Interface & Objective & 40 / 40 & 40 / 80 & 80 / 40 & 80 / 80 \\
\midrule
Earlier transformer & Flow matching & 0.188 / 2.883 & 0.523 / 7.406 & 1.962 / 37.893 & 0.070 / 0.948 \\
Earlier U-Net & Flow matching & 0.068 / 0.879 & 0.091 / 1.263 & 0.060 / 0.854 & 0.053 / 0.840 \\
Final transformer & Noise prediction & 2.410 / 45.228 & 1.987 / 21.805 & 2.689 / 50.798 & 2.442 / 45.123 \\
Final U-Net & Noise prediction & 1.879 / 33.640 & 2.089 / 35.905 & 1.525 / 23.582 & 1.706 / 32.055 \\
\bottomrule
\end{tabular}
\end{table*}

\FloatBarrier
\subsection{Attention Selection and Message Construction in the Transformer}
\label{app:attention-development}

We ask how attention changes the information available to later
layers and the motion generated from it. We use the same 96 scenes
and six seeds as in Appendix~\ref{app:representation-decoder}. We hold
the final decoder at 40k throughout and intervene on the output to
future tokens of the head nominated at 80k
(Table~\ref{tab:intervention-heads}).

\paragraph{What changes when the input to attention is fixed?}
We separate \emph{selection} (query and key weights) from \emph{message
construction} (value weights, the corresponding output-projection
columns and the timestep-dependent residual gate). At calls 49 and 74
on both native paths, we independently draw the incoming features,
selection and message weights from the 40k or 80k checkpoint. We
evaluate both recipient networks. Within each comparison we fix the
normalized and modulated inputs, residual stream, other heads, shared
output bias and subsequent layers. We fit final-block ridge readers
for each unmodified checkpoint and stage on the original 384 fitting
and 96 validation scenes and freeze them before the exchanges.

At call 49 on the 40k path, using 80k features in the later network,
updating selection alone lowers position RMSE from 0.195 to 0.152\,m.
Updating message construction alone gives 0.110\,m and updating both
gives 0.092\,m (Table~\ref{tab:attention-fixed}). The joint change
also reduces position and history readout errors in all six seeds.
On the 80k path, position RMSE falls from 0.1356 to 0.0678\,m at call
49 and from 0.0710 to 0.0704\,m at call 74. With 40k features on the
40k path the joint change improves both midway trajectory estimates
in only three seeds.

\begin{table}[!htbp]
\centering
\small
\setlength{\tabcolsep}{5pt}
\caption{\textbf{Identical attention inputs, fixed 40k decoder.}
Mean RMSE across six flow-matching seeds at call 49 on the 40k path.
The 80k network supplies the incoming features. We track objects in the
clean-video estimate and read out the final hidden state using frozen
readers. Position and history are in meters and velocity in m/s.}
\label{tab:attention-fixed}
\begin{tabular}{@{}ccrrrr@{}}
\toprule
Selection & Message & \multicolumn{2}{c}{Trajectory estimate} & \multicolumn{2}{c}{Hidden-state readout} \\
\cmidrule(lr){3-4}\cmidrule(lr){5-6}
checkpoint & checkpoint & Position & Velocity & Position & History \\
\midrule
40k & 40k & 0.195 & 3.416 & 0.464 & 0.484 \\
80k & 40k & 0.152 & 2.553 & 0.393 & 0.413 \\
40k & 80k & 0.110 & 1.550 & 0.317 & 0.335 \\
80k & 80k & 0.092 & 1.138 & 0.222 & 0.243 \\
\bottomrule
\end{tabular}
\end{table}

\paragraph{Do the same operations affect completed videos?}
We now exchange the weights throughout sampling. In the 80k network,
reverting selection, message construction or both increases both
errors in every seed (Table~\ref{tab:attention-rollouts}). Transferring
later operations into the earlier network also increases mean error.
Selection worsens both estimates in four seeds, and message construction
or the joint exchange worsens them in five. The benefit of the later
operations depends on the features and layers that develop alongside them.

\paragraph{Which tokens receive attention?}
We cyclically permute the attention probabilities assigned to earlier frames
within each query, keeping their distribution and total mass fixed.
Relative to exchanging selection alone, this raises position RMSE by
0.237\,m and velocity RMSE by 4.899\,m/s in the later network, with
both increases in all six seeds. In the earlier network the increases
are 0.146\,m and 2.544\,m/s. Thus the allocation of attention among
observed tokens matters even at fixed total attention to history.
Table~\ref{tab:attention-controls} compares nearby components and
different groups of source tokens. Under noise prediction, head
exchanges yield smaller relative changes, while the later same-block
MLP improves both earlier trajectory estimates in every seed.

\begin{table}[!htbp]
\centering
\small
\setlength{\tabcolsep}{5pt}
\caption{\textbf{Complete sampling, fixed 40k decoder.}
Mean object-template RMSE across six flow-matching seeds. The prefix
contains all transformer blocks. We replace the indicated operations
with those from the other checkpoint at every sampling step.}
\label{tab:attention-rollouts}
\begin{tabular}{@{}llrr@{}}
\toprule
Prefix & Intervention & Position (m) & Velocity (m/s) \\
\midrule
40k & Unchanged & 0.188 & 2.883 \\
40k & Selection from other checkpoint & 0.227 & 3.222 \\
40k & Message from other checkpoint & 0.258 & 3.637 \\
40k & Both components & 0.319 & 4.561 \\
\midrule
80k & Unchanged & 0.097 & 1.623 \\
80k & Selection from other checkpoint & 0.279 & 5.399 \\
80k & Message from other checkpoint & 0.472 & 9.717 \\
80k & Both components & 0.739 & 14.921 \\
\bottomrule
\end{tabular}
\end{table}

\begin{table}[!htbp]
\centering\small
\setlength{\tabcolsep}{4pt}
\caption{Attention controls in the 80k flow-matching transformer with
the 40k decoder fixed. Each exchange uses the earlier checkpoint. We report mean RMSE
in completed videos over six seeds. The last three rows exchange
both operations only for the indicated source tokens, using the full
softmax denominator.}
\label{tab:attention-controls}
\begin{tabular}{@{}llrr@{}}
\toprule
Change & Held fixed & Position (m) & Velocity (m/s) \\
\midrule
None & Native attention & 0.097 & 1.623 \\
Earlier selection & Message weights & 0.279 & 5.399 \\
Selection + permutation & Total history attention & 0.516 & 10.298 \\
\midrule
Both operations & Selected head & 0.739 & 14.921 \\
Neighboring head & Block and head width & 0.395 & 7.925 \\
Feedforward layer & Block only & 0.162 & 2.690 \\
Head nominated at 40k & Nomination rule & 0.099 & 1.616 \\
\midrule
Earlier frames only & Other source groups & 0.195 & 3.593 \\
Last observation only & Other source groups & 0.454 & 9.010 \\
Future tokens only & Other source groups & 0.237 & 4.505 \\
\bottomrule
\end{tabular}
\end{table}

\FloatBarrier
\subsection{How Motion History Steers Generated Trajectories}
\label{app:directional-history-interventions}

Consider two histories that end in the same image. In one, a ball
arrives moving left. In the other, it arrives moving right. Can changing the message from earlier frames redirect
the generated motion even though the most recent image is identical?
We construct 96 fresh pairs of constant-velocity scenes by reversing
both objects' horizontal velocities while fixing their final observed
positions, appearance and vertical motion. We generate both continuations
with the same initial noise and transfer in both directions.

\paragraph{Paired comparisons.}
We test both objectives at 40k and 80k using direct weights, with six
seeds for the 9.9M transformer and three for the 9.5M U-Net. For each
transformer we use the head identified at 80k in
Appendix~\ref{app:scene-information-removal} at both checkpoints.
We also evaluate the 40k nominee where it differs. The sites and
transfer strength were fixed before evaluating these pairs.

\paragraph{Within-checkpoint attention transfer.}
At every sampling call, we evaluate the donor history with the
recipient's current noisy future using the same checkpoint. Let
$w_{h,\mathcal H\rightarrow\mathcal F}(z_s,c)$ denote head $h$'s
additive contribution from earlier observed-frame tokens $\mathcal H$
to future-frame tokens $\mathcal F$, given noisy future $z_s$ and
observed context $c$. We add
\begin{equation}
\Delta h_{\mathcal F}
= w_{h,\mathcal H\rightarrow\mathcal F}(z_s,c_D)
- w_{h,\mathcal H\rightarrow\mathcal F}(z_s,c_R)
\label{eq:history-motion-transfer}
\end{equation}
to the recipient's future-token update. Here $c_D$ and $c_R$ are
the donor and recipient histories. We replace this contribution at
unit strength on all 100 Euler calls and the terminal prediction. The
donor supplies only its observed frames. Both passes use the recipient's
noisy future and the same weights.

The message includes query--key selection, value and output projections,
and the timestep gate. We sum contributions from the first four
observed frames using the full softmax denominator. The last observed
frame, other heads, shared bias and observed-token updates retain their
original contributions. Both the queries and the features they select
can depend on the history.

\paragraph{Controls.}
We first change the entire conditioning history to measure the model's
response to the full motion contrast. To test sensitivity to temporal
order, we cyclically permute the donor's earlier frames, preserving
the final image and some motion cues. A second control transfers the
next head in the same block. This matches head width and depth while
allowing the magnitude of the change to vary.

\paragraph{U-Net feature transfer.}
We transfer the component of the final hidden features from which a
linear reader predicts earlier positions. For each of the 101 calls we fit a ridge reader on
384 independent scenes, select its penalty on 96 validation scenes and
freeze it before transfer. We project the standardized
difference between pooled donor and recipient features onto the reader's
row space. The minimum-norm right inverse of the pooling operator maps
this change back to future-frame features, leaving observed frames and
the orthogonal component unchanged. Controls use shuffled histories
or an orthogonal subspace matched in rank and edit norm.

\paragraph{Measurements and aggregation.}
For native and intervened generated trajectories $p_0,p_I$ and recipient
and donor simulator trajectories $g_R,g_D$, the directional response is
\begin{equation}
R = \frac{\sum (g_D-g_R)\cdot(p_I-p_0)}
         {\sum \lVert g_D-g_R\rVert^2}.
\label{eq:history-motion-response}
\end{equation}
We sum over both transfer directions, scenes, future frames, objects
and coordinates within each seed. We report $100R$ averaged across
seeds. A value of 100\% means the projected shift equals the full
difference between the simulated continuations. We assess whether
the trajectory ends up closer to the donor separately, by subtracting
its intervened mean squared distance to the donor from its original
distance. To quantify motion outside the target direction we project
each scene's change onto its simulated contrast and measure the RMS
of the residual.

\begin{figure}[!htbp]
\centering
\includegraphics[width=\linewidth]{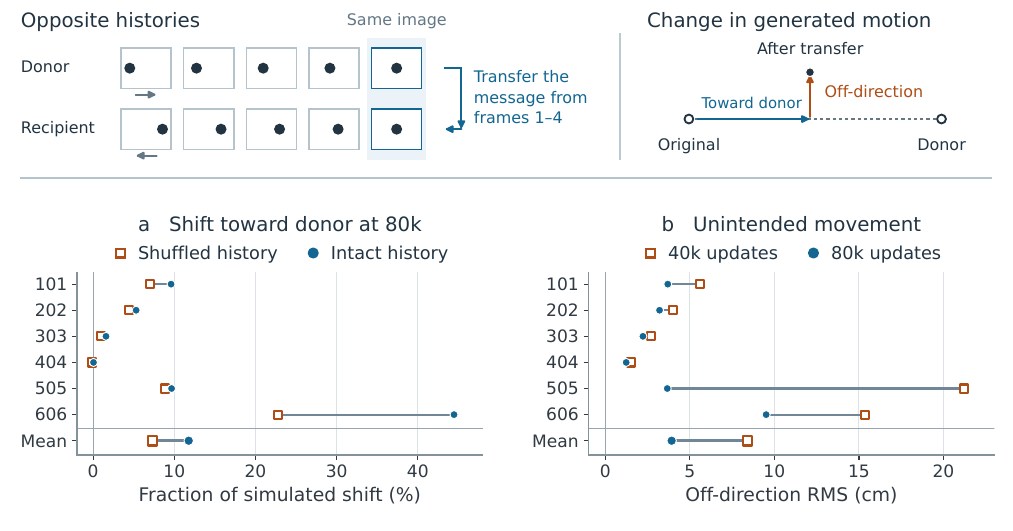}
\caption{Motion induced by a single attention head in the flow-matching
transformer. The schematic shows one object and one transfer direction.
In both plots, each line pairs measurements for the same seed.
\textbf{a} At 80k, preserving the donor's frame order increases the
shift along the simulated trajectory contrast.
\textbf{b} From 40k to 80k the movement outside that direction decreases
in every seed. The last row shows means.}
\label{fig:directional-pairs}
\end{figure}

\paragraph{Direction and precision of the shift.}
At 80k the selected head moves the flow-matching transformer's
trajectory toward the donor in both directions in every seed
(Figure~\ref{fig:directional-pairs}). The mean response is 11.77\%
of the simulated contrast (median 7.44\%, range 0.04--44.45\%).
It exceeds the shuffled response by 4.45 percentage points on average
and is larger in all six pairs. The neighboring head produces a larger
shift in seeds 202 and 505 (Table~\ref{tab:history-motion-transformer}).
The earlier nominees yield near-zero mean responses at both checkpoints.

The mean shift is similar at 40k and 80k (12.05\% and 11.77\%).
Its magnitude increases in three seeds and decreases in three.
What improves consistently is precision. Off-direction movement falls
in every seed, with mean RMS dropping by 53\% from 8.41 to 3.92\,cm.
At 40k the transfer reduces mean squared distance to the donor in
four of six seeds, but the mean across seeds increases by
0.0026\,m$^2$. At 80k distance falls in all six seeds, by
0.0079\,m$^2$ on average. For noise prediction at 80k,
responses have mixed signs and average 0.65\%. One seed moves closer
to the donor by the distance measure.

\begin{table}[!htbp]
\centering\small
\setlength{\tabcolsep}{4pt}
\caption{Transformer responses to opposite histories. The first four
responses are percentages of the simulated contrast. $\Delta_{\rm order}$
gives the selected response minus the shuffled response in percentage
points. We report the earlier site only when its nomination differs.
The last two columns report the reduction in mean squared distance to
the donor (m$^2$) and off-direction RMS (m) for the selected transfer.
Bold rows average the seed results.}
\label{tab:history-motion-transformer}
\begin{tabular}{@{}rrrrrrrrr@{}}
\toprule
Seed & Updates & Selected & Shuffled & Neighbor & Earlier & $\Delta_{\rm order}$ & $\Delta\mathrm{MSE}_D$ & Off-dir. RMS \\
\midrule
\multicolumn{9}{l}{\emph{Linear flow matching}} \\
101 & 40k & 16.362 & 11.066 & 0.927 & 0.015 & 5.295 & 0.014238 & 0.0562 \\
101 & 80k & 9.594 & 7.010 & 0.198 & 0.010 & 2.585 & 0.008344 & 0.0369 \\
202 & 40k & 2.837 & 2.619 & 20.622 & -0.118 & 0.218 & 0.001611 & 0.0402 \\
202 & 80k & 5.290 & 4.384 & 7.877 & 0.028 & 0.907 & 0.004746 & 0.0321 \\
303 & 40k & -0.672 & -1.136 & -5.615 & 0.030 & 0.464 & -0.000791 & 0.0271 \\
303 & 80k & 1.577 & 0.941 & -1.402 & 0.016 & 0.636 & 0.001376 & 0.0223 \\
404 & 40k & 0.249 & -0.113 & 0.192 & 0.013 & 0.362 & 0.000208 & 0.0151 \\
404 & 80k & 0.037 & -0.164 & -0.017 & -0.025 & 0.201 & 0.000036 & 0.0124 \\
505 & 40k & 4.322 & 6.314 & 7.057 & -0.023 & -1.992 & -0.043331 & 0.2121 \\
505 & 80k & 9.658 & 8.895 & 15.946 & -0.022 & 0.763 & 0.008417 & 0.0367 \\
606 & 40k & 49.192 & 24.732 & 0.004 & -0.013 & 24.460 & 0.012296 & 0.1537 \\
606 & 80k & 44.449 & 22.816 & -0.019 & 0.000 & 21.633 & 0.024356 & 0.0951 \\
\addlinespace[2pt]
\textbf{Mean} & \textbf{40k} & \textbf{12.048} & \textbf{7.247} & \textbf{3.865} & \textbf{-0.016} & \textbf{4.801} & \textbf{-0.002628} & \textbf{0.0841} \\
\textbf{Mean} & \textbf{80k} & \textbf{11.768} & \textbf{7.314} & \textbf{3.764} & \textbf{0.001} & \textbf{4.454} & \textbf{0.007879} & \textbf{0.0392} \\
\midrule
\multicolumn{9}{l}{\emph{Noise-prediction diffusion}} \\
101 & 40k & 0.178 & 0.409 & -0.001 & --- & -0.231 & -0.000988 & 0.3042 \\
101 & 80k & 2.166 & 0.060 & -1.242 & --- & 2.107 & 0.015560 & 0.2737 \\
202 & 40k & -0.033 & -0.257 & -0.245 & --- & 0.224 & -0.004168 & 0.2266 \\
202 & 80k & -0.839 & -0.268 & -0.925 & --- & -0.571 & -0.008086 & 0.2933 \\
303 & 40k & 0.292 & 0.543 & -0.820 & -1.154 & -0.251 & -0.022000 & 0.2811 \\
303 & 80k & -0.128 & -0.600 & 0.712 & 0.570 & 0.472 & -0.015044 & 0.2847 \\
404 & 40k & -0.828 & -0.419 & -1.302 & 0.114 & -0.409 & -0.010823 & 0.1798 \\
404 & 80k & 0.260 & -0.201 & -0.783 & -0.801 & 0.462 & -0.008224 & 0.1801 \\
505 & 40k & 1.417 & -0.019 & -0.187 & -0.187 & 1.436 & 0.003883 & 0.2154 \\
505 & 80k & 2.656 & -0.049 & 1.679 & 1.679 & 2.705 & -0.001704 & 0.2769 \\
606 & 40k & 1.047 & 0.274 & 0.230 & 1.194 & 0.773 & -0.011100 & 0.2495 \\
606 & 80k & -0.215 & 0.618 & -2.211 & -1.195 & -0.833 & -0.001543 & 0.2258 \\
\addlinespace[2pt]
\textbf{Mean} & \textbf{40k} & \textbf{0.346} & \textbf{0.088} & \textbf{-0.387} & \textbf{---} & \textbf{0.257} & \textbf{-0.007533} & \textbf{0.2428} \\
\textbf{Mean} & \textbf{80k} & \textbf{0.650} & \textbf{-0.073} & \textbf{-0.462} & \textbf{---} & \textbf{0.724} & \textbf{-0.003174} & \textbf{0.2558} \\
\bottomrule
\end{tabular}
\end{table}

\paragraph{Full histories and selective transfers.}
Replacing the entire history produces responses of 94.17\% and 98.44\%
at 40k and 80k in the flow-matching transformer, and 101.83\% and
99.75\% in the flow-matching U-Net. The noise-prediction responses
are 0.48\% and $-0.34$\% for the transformer and 2.51\% and 7.28\%
for the U-Net. Despite the U-Net's strong response to the full history
under flow matching, transferring its history-reader subspace gives
only 0.0107\% and 0.0061\%, close to the orthogonal control (0.0108\%
and 0.0058\%, Table~\ref{tab:history-motion-unet}). Thus a feature
that supports history readout can offer little control over motion.

\begin{table}[!htbp]
\centering\small
\setlength{\tabcolsep}{4pt}
\caption{U-Net responses to opposite histories. We compare the
history-reader subspace with shuffled donors, an orthogonal subspace
matched in rank and edit norm, and a change of the full history.
Responses are percentages of the simulated contrast.
The last two columns report the reduction in mean squared distance to
the donor (m$^2$) and off-direction RMS (m) for the selected transfer.
Bold rows average the seed results.}
\label{tab:history-motion-unet}
\begin{tabular}{@{}rrrrrrrr@{}}
\toprule
Seed & Updates & Selected & Shuffled & Orthogonal & Full & $\Delta\mathrm{MSE}_D$ & Off-dir. RMS \\
\midrule
\multicolumn{8}{l}{\emph{Linear flow matching}} \\
101 & 40k & 0.0105 & 0.0237 & 0.0187 & 101.8594 & 0.000010 & 0.0025 \\
101 & 80k & 0.0048 & -0.0044 & 0.0005 & 100.4109 & 0.000014 & 0.0035 \\
202 & 40k & 0.0173 & 0.0183 & 0.0081 & 101.9186 & 0.000035 & 0.0035 \\
202 & 80k & 0.0085 & 0.0176 & 0.0169 & 97.4600 & 0.000008 & 0.0030 \\
303 & 40k & 0.0043 & 0.0061 & 0.0057 & 101.6991 & 0.000009 & 0.0023 \\
303 & 80k & 0.0050 & -0.0238 & 0.0000 & 101.3928 & 0.000005 & 0.0020 \\
\addlinespace[2pt]
\textbf{Mean} & \textbf{40k} & \textbf{0.0107} & \textbf{0.0160} & \textbf{0.0108} & \textbf{101.8257} & \textbf{0.000018} & \textbf{0.0028} \\
\textbf{Mean} & \textbf{80k} & \textbf{0.0061} & \textbf{-0.0035} & \textbf{0.0058} & \textbf{99.7546} & \textbf{0.000009} & \textbf{0.0028} \\
\midrule
\multicolumn{8}{l}{\emph{Noise-prediction diffusion}} \\
101 & 40k & -0.1865 & -0.6766 & 0.2946 & -1.1672 & 0.003652 & 0.1724 \\
101 & 80k & -1.0405 & 0.0101 & 0.0251 & 4.2040 & 0.001264 & 0.1694 \\
202 & 40k & -0.0615 & 0.4698 & 0.1190 & 6.2625 & -0.002246 & 0.0689 \\
202 & 80k & 1.6932 & 1.4431 & 1.0696 & 14.7366 & -0.004611 & 0.1457 \\
303 & 40k & -0.9926 & 0.1526 & 0.4704 & 2.4399 & -0.007874 & 0.3162 \\
303 & 80k & 1.0056 & 0.1575 & 1.3333 & 2.8871 & -0.001041 & 0.1612 \\
\addlinespace[2pt]
\textbf{Mean} & \textbf{40k} & \textbf{-0.4135} & \textbf{-0.0180} & \textbf{0.2947} & \textbf{2.5117} & \textbf{-0.002156} & \textbf{0.1858} \\
\textbf{Mean} & \textbf{80k} & \textbf{0.5528} & \textbf{0.5369} & \textbf{0.8093} & \textbf{7.2759} & \textbf{-0.001462} & \textbf{0.1588} \\
\bottomrule
\end{tabular}
\end{table}

\paragraph{Tracker sensitivity and vertical motion.}
The object-template tracker supplies the primary measurements.
At 80k, centroid tracking also detects a positive shift in five of six
flow-matching transformer seeds, but measures a decrease in distance
to the donor in only one (Table~\ref{tab:history-motion-sensitivity}).
Agreement across trackers is stronger for direction than for distance.
With the template tracker, vertical RMSE rises from 0.0463 to
0.0526\,m. Every transferred frame retains nonzero tracked mass for
both objects.

\begin{table}[htbp]
\centering\small
\setlength{\tabcolsep}{5pt}
\caption{Direction and tracker checks at 80k under flow matching.
The first two columns after the seed give template responses for each
recipient direction. Centroid tracking supplies the next two measures.
Responses are percentages and donor MSE reductions are in m$^2$.
The final columns compare the RMS change to the hidden state for
the two heads, averaged over scenes, calls and directions.}
\label{tab:history-motion-sensitivity}
\begin{tabular}{@{}rrrrrrr@{}}
\toprule
Seed & $R_{\rm left}$ & $R_{\rm right}$ & $R_{\rm centroid}$ & $\Delta\mathrm{MSE}_{D,\rm centroid}$ & Write RMS & Neighbor RMS \\
\midrule
101 & 10.092 & 9.097 & 4.139 & -0.003713 & 0.018565 & 0.004503 \\
202 & 5.070 & 5.511 & 2.488 & -0.001168 & 0.102469 & 0.175545 \\
303 & 1.225 & 1.929 & 0.881 & 0.001814 & 0.038549 & 0.038959 \\
404 & 0.028 & 0.046 & -0.144 & -0.000546 & 0.007662 & 0.003753 \\
505 & 10.442 & 8.874 & 4.728 & -0.023144 & 0.057750 & 0.070560 \\
606 & 46.177 & 42.722 & 21.410 & -0.094707 & 0.129516 & 0.004767 \\
\bottomrule
\end{tabular}
\end{table}

\clearpage
\subsection{From Motion Readouts to Generated Trajectories}
\label{app:ingredient-history}

\begin{figure}[!htbp]
\centering
\includegraphics[width=\linewidth]{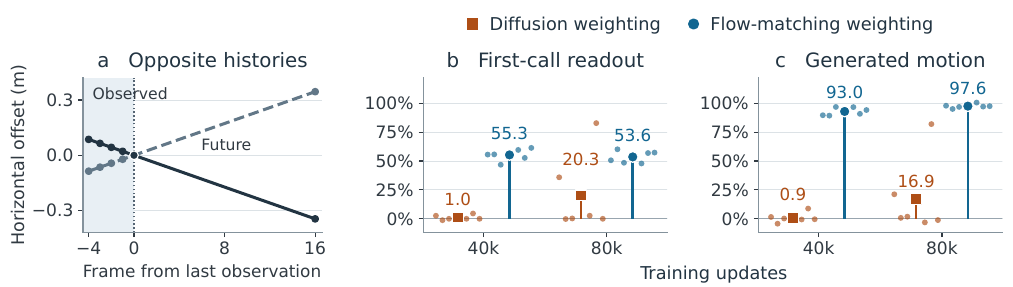}
\caption{\textbf{How much of the change in motion reaches the video?}
(a) The paths of one object coincide in the last observed frame.
(b--c) With transport prediction and diffusion input scaling fixed,
we vary the loss weighting. A response of 100\% matches the simulated change along its direction. Large marks
show means over six paired seeds and small marks show individual seeds.}
\label{fig:ingredient-history}
\end{figure}

\paragraph{What changes when the last image stays fixed?}
We reevaluate the frozen 9.9M transformers from the 2D factorial study in
Appendix~\ref{app:ingredient-formulations}. For each of 64 constant-velocity
and 64 gravity scenes we reverse both objects' horizontal velocities.
Their colors, last observed positions, vertical velocities, acceleration
and initial sampling noise stay fixed. Only the earlier four observations
distinguish the inputs. We use all 128 pairs for every formulation and
checkpoint. The pairs are distinct from the 96 used for single-head
transfers in Appendix~\ref{app:directional-history-interventions}.
Figure~\ref{fig:ingredient-history} illustrates one pair and shows the
individual seed results behind Table~\ref{tab:ingredient-history-summary}.

\paragraph{Two measurements on the same pairs.}
We read future positions from the final block before the first sampling
update. The ridge reader for each model uses 384 development scenes
and 96 validation scenes separate from the test pairs. As in
Section~\ref{sec:generation-training-budgets}, we use direct model weights
and track objects with the fixed template after 100 Euler updates and
the terminal clean-video prediction (Appendix~\ref{app:generation-details}).

For each pair let $\Delta g$ denote the difference between simulated
trajectories and $\Delta p$ the corresponding difference between
readouts or between tracked trajectories. We apply
Equation~\ref{eq:history-motion-response} to the two full histories,
summing over pairs, objects, coordinates and all sixteen future frames
before taking the ratio within each seed. A response of 100\% matches
the simulated change along its direction. We also measure the RMSE of
$\Delta p-\Delta g$, which penalizes errors in any direction. A model
that produces identical trajectories for each pair scores 0\% with
an error of 0.2862\,m. Tracking the simulated videos gives a response
of 100.03\% and an error of 0.0372\,m.

\newcommand{\dataingredienthistoryrows}{%
Noise prediction & 0.00 & 0.73 & 0.00 & -0.25 & 0.2862 & 0.3887 & 0.2586 & 0.3056 \\
Target only & 1.00 & 0.90 & 20.25 & 16.94 & 0.2483 & 0.4339 & 0.3404 & 0.0883 \\
Weighting only & 0.00 & -0.16 & -0.11 & -0.01 & 0.3059 & 0.3047 & 0.0756 & 113.0065 \\
Target + weighting & 55.33 & 92.96 & 53.60 & 97.56 & 0.1559 & 0.0620 & 0.0603 & 0.0309 \\
Linear flow matching & 64.50 & 92.39 & 56.96 & 97.44 & 0.1569 & 0.0697 & 0.0665 & 0.0324 \\%
}

\begin{table}[!htbp]
\centering\small
\setlength{\tabcolsep}{4.5pt}
\caption{Response to reversing earlier motion. Readout and video
responses are percentages of the simulated change. We report mean
errors over six training seeds at the original learning rate. The
last two columns show movement outside the simulated direction
(defined in Appendix~\ref{app:directional-history-interventions})
and unclipped image RMSE. The first four rows use diffusion input scaling.}
\label{tab:ingredient-history-contrast}
\begin{tabular}{@{}lrrrrrrrr@{}}
\toprule
& \multicolumn{2}{c}{40k response (\%)} & \multicolumn{2}{c}{80k response (\%)}
& \multicolumn{2}{c}{80k RMSE (m)} & \multicolumn{2}{c}{80k diagnostics} \\
\cmidrule(lr){2-3}\cmidrule(lr){4-5}\cmidrule(lr){6-7}\cmidrule(lr){8-9}
Formulation & Readout & Video & Readout & Video & Readout & Video & Off-dir. (m) & RGB \\
\midrule
\dataingredienthistoryrows
\bottomrule
\end{tabular}
\end{table}

\paragraph{What does weighting change?}
Under transport prediction, flow-matching weighting increases the
mean video response by 92.06 percentage points at 40k and 80.62 points
at 80k. At 80k it reduces error in the full trajectory change by
85.7\%, from 0.4339 to 0.0620\,m. Video error falls in all six seed
pairs and readout error falls in five, with seed 505 the exception
(Tables~\ref{tab:ingredient-history-contrast}
and~\ref{tab:ingredient-history-pairs}). With nonlinear readers, the
mean 80k readout response increases from 23.86\% to 59.58\%.

Under noise prediction the same weighting change shifts the mean 80k
video response by $+0.24$ points. The resulting interaction is
$+80.38$ points and is positive in all six seeds. The weighting-only
model produces extreme pixel errors. We therefore use the transport
comparison to interpret motion and check the generated pixels independently.

\paragraph{How does the response develop?}
With both ingredients, the generated trajectories already reproduce
92.96\% of the simulated change at 40k. By 80k this rises to 97.56\%.
The response also becomes more precise. RMSE in the trajectory change
falls from 0.1511 to 0.0620\,m, and movement outside the simulated
direction falls from 0.1441 to 0.0603\,m RMS. Both errors fall in
all six seeds.

\paragraph{Consistency across scene families and training schedules.}
The transport comparison at 80k gives the same ordering for
constant velocity (15.43\% to 97.46\%) and gravity (17.59\% to 97.60\%).
Halving the learning rate after 40k gives 3.63\% and 97.75\% at 80k
on the pooled pairs. Both continuations share the first 40k updates.

\newcommand{\dataingredienthistoryseedrows}{%
101 & $+52.96$ & $+88.12$ & $+14.72$ & $+76.72$ & $-0.0749$ & $-0.5556$ & $+77.1$ \\
202 & $+56.99$ & $+93.59$ & $+60.41$ & $+94.32$ & $-0.1523$ & $-0.3129$ & $+91.4$ \\
303 & $+46.81$ & $+96.63$ & $+48.23$ & $+95.08$ & $-0.1202$ & $-0.4124$ & $+90.5$ \\
404 & $+59.64$ & $+97.36$ & $+45.26$ & $+103.79$ & $-0.0937$ & $-0.3494$ & $+93.4$ \\
505 & $+48.15$ & $+82.05$ & $-25.92$ & $+15.15$ & $+0.0319$ & $-0.1857$ & $+32.9$ \\
606 & $+61.40$ & $+94.59$ & $+57.35$ & $+98.68$ & $-0.1452$ & $-0.4155$ & $+90.8$ \\
\midrule
Mean & $+54.32$ & $+92.06$ & $+33.34$ & $+80.62$ & $-0.0924$ & $-0.3719$ & $+79.4$ \\%
}

\begin{table}[!htbp]
\centering\small
\setlength{\tabcolsep}{5pt}
\caption{Paired effects of switching to flow-matching weighting under
transport prediction. Positive changes in response (percentage points)
indicate more movement in the simulated direction. Negative changes in
RMSE indicate more accurate estimates of the full change. The final
column gives the change in the completed videos' RGB response in
percentage points.}
\label{tab:ingredient-history-pairs}
\begin{tabular}{@{}rrrrrrrr@{}}
\toprule
& \multicolumn{2}{c}{40k $\Delta$ response} & \multicolumn{2}{c}{80k $\Delta$ response}
& \multicolumn{2}{c}{80k $\Delta$ RMSE (m)} & 80k $\Delta$ response \\
\cmidrule(lr){2-3}\cmidrule(lr){4-5}\cmidrule(lr){6-7}
Seed & Readout & Video & Readout & Video & Readout & Video & RGB\\
\midrule
\dataingredienthistoryseedrows
\bottomrule
\end{tabular}
\end{table}

\paragraph{Can the reader distinguish the histories before sampling?}
Both histories start from the same Gaussian draw, so the noisy future
cannot reveal which way the objects were moving. At 80k, switching to
flow-matching weighting under transport prediction reduces RMSE in the
decoded change in future positions from 0.1922 to 0.1336\,m at constant
velocity and from 0.2934 to 0.1753\,m under gravity. Both improvements
hold in five of six seed pairs. This extends the reversal test in
Appendix~\ref{app:physical-responses} to the first call, before the
model has generated any frames.

\paragraph{How sensitive is the comparison to object visibility?}
We independently fit two disks to each frame using the known colors
and radii. We try both orders of placement and refine the centers in
seven steps down to $1/64$ pixel, without using the template tracks.
At 80k, adding flow-matching weighting to transport prediction raises
the fitted motion response from 20.57\% to 97.75\% and reduces its
RMSE from 0.9605 to 0.0737\,m. Both improvements hold in all six
seeds. The image RMSE remaining after fitting falls from 0.0351 to
0.0195, compared with 0.0004 on simulated frames.

\paragraph{Can the generated pixels distinguish the histories?}
We subtract the two videos in each pair and compare the resulting
change in RGB values with the simulated change across all sixteen
future frames (Equation~\ref{eq:history-motion-response}). Subtraction
cancels any rendering error shared by the two videos. At 80k, adding
flow-matching weighting to transport prediction raises the response
from 10.28\% to 89.64\% in completed videos and reduces RMSE in the
RGB change from 0.0879 to 0.0347. Both improvements hold in every
seed without tracking or fitting objects.

The difference is already visible in the first clean-video prediction
(5.94\% versus 87.83\%). At call 49, we also give both histories
the same noisy future, taking each simulated continuation in turn
as its source and averaging the two responses equally. The RGB response
rises from 1.53\% to 80.89\% under this shared input. We evaluate these
predictions separately from the sampling runs.

\paragraph{Consistency across matched scenes.}
At 80k, we compare the two weighting schemes under transport prediction
on the same 128 scene pairs for each of six paired training seeds.
We retain all 768 comparisons regardless of rendering quality.
Flow-matching weighting reduces the squared error in the trajectory
change in 744 comparisons with template tracking and 764 with
independent disk fitting. It reduces the squared error in the RGB
change in 761 completed-video comparisons and in all 768 comparisons
at call 49, averaging the two sources of the noisy future within each pair.
Rendering fidelity also improves (lower residual error after disk
fitting in 764 comparisons). The pixel results establish that the
response to earlier motion improves even when measured without a tracker.
\FloatBarrier

\end{document}